\documentclass{article}

\usepackage{arxiv}
\usepackage{wrapfig}
\usepackage[utf8]{inputenc} 
\usepackage[T1]{fontenc}    
\usepackage{hyperref}       
\usepackage{url}            
\usepackage{pgf-pie}
\usepackage{makecell}
\usepackage{wrapfig}
\usepackage{tabularx,booktabs,makecell}
\usepackage{booktabs}       
\usepackage{amsmath}
\usepackage{amsfonts}       
\usepackage{nicefrac}       
\usepackage{microtype}      
\usepackage{lipsum}		
\usepackage{graphicx}
\usepackage{natbib}
\usepackage{doi}
\usepackage{xcolor}
\usepackage{amssymb}
\usepackage{amsthm}
\newtheorem{definition}{Definition}
\newtheorem{assumption}{Assumption}

\newtheorem{lemma}{Lemma} 
\newtheorem{proposition}{Proposition} 
\makeatletter
\newtheorem*{rep@theorem}{\rep@title}
\newcommand{\newreptheorem}[2]{%
  \newenvironment{rep#1}[2]{%
    \def\rep@title{#2~\ref{##1}}\begin{rep@theorem}[##2]}%
    {\end{rep@theorem}}}
\makeatother
\newreptheorem{theorem}{Theorem}
\newreptheorem{assumption}{Assumption}
\newreptheorem{definition}{Definition}
\newreptheorem{corollary}{Corollary}
\newreptheorem{proposition}{Proposition} 
\newreptheorem{lemma}{Lemma} 
\providecommand{\defeq}{\triangleq} 
\usepackage{pgfplots} 
\usepackage{subcaption}
\usepackage{placeins}
\usepackage[bottom]{footmisc} 

\definecolor{chgcolor}{RGB}{0,130,60}

\definecolor{acccolor}{RGB}{105,105,105}

\newcommand{\brad}[1]{}
\newcommand{\emma}[1]{}
\newcommand{\stephane}[1]{}
\newcommand{\serena}[1]{}
\newcommand{\claude}[1]{}

\usepackage[breakable]{tcolorbox}
\tcbuselibrary{skins}

\newtcolorbox{promptbox}[1][]{
  breakable, enhanced,
  colback=gray!4, colframe=gray!55,
  boxrule=0.5pt, arc=2pt,
  left=6pt, right=6pt, top=6pt, bottom=6pt,
  fonttitle=\bfseries\small,
  #1
}

\title{Debugging tools for reward misalignment}

\author{
	Stephane Hatgis-Kessell\textsuperscript{1}\thanks{Correspondence to: \texttt{stephhk@stanford.edu}} \quad
	Serena Booth\textsuperscript{2} \quad
	W. Bradley Knox\textsuperscript{3} \quad
	Emma Brunskill\textsuperscript{1}\thanks{\textbf{Beta-testers:} Jernej Hribar and Aza Tulepbergenov beta-tested our reward debuggers and provided feedback on them.} \\
	{\normalfont \textsuperscript{1}Computer Science Department, Stanford University} \\
	{\normalfont \textsuperscript{2}Department of Computer Science, Brown University} \\
	{\normalfont \textsuperscript{3}Department of Computer Science, The University of Texas at Austin}
}

\renewcommand{\shorttitle}{Debugging tools for reward misalignment}

\hypersetup{
pdftitle={Debugging tools for reward misalignment},
pdfsubject={cs.LG},
pdfauthor={Stephane Hatgis-Kessell, Serena Booth, W. Bradley Knox, Emma Brunskill}
}

\begin{document}
\maketitle

\begin{abstract}

Training a reinforcement learning (RL) agent with a misspecified reward function can induce undesirable behavior, and writing a reward function that fully captures a designer’s true objectives is difficult. In a survey of 38 RL practitioners, we find that reward design remains largely manual: respondents used no LM tool for 63$\%$ of the tasks they described, most often because they preferred to retain control, yet for only 10$\%$ of tasks did they believe no meaningfully better reward function existed. Motivated by these results, we propose discordance-based reward debuggers: tools that take a candidate reward function and the environment source code as input and output hypotheses of potential reward misspecification. The hypotheses take the form of comparisons in which the candidate reward function assigns higher return to one option but the reward designer is hypothesized to prefer the other. We propose two reward debuggers built around agentic coding tools. Both uncover previously documented and novel reward misspecifications in $6$ popular RL environments, and additionally uncover a reward misspecification in ExploitGym that may have later been exploited in the wild by OpenAI agents. In a human study, crowdworkers agree with the hypotheses of reward misspecification output by both reward debuggers more often than with comparisons sampled by two standard baselines. In a field study, four RL practitioners used our reward debugger while designing reward functions for their own work, and all four reported that it uncovered misspecification in a reward function they had designed. Broadly, we advocate for building alignment tools that support manual objective design, and release our reward debuggers as a step in that direction.
\end{abstract}

\pgfplotsset{compat=1.18}


\section{Introduction}


Reinforcement learning (RL) requires a well-designed Markov decision process (MDP); within this MDP, the reward function is a particularly critical component, since training an RL agent with a misspecified reward function can induce undesirable, or potentially catastrophic, outcomes~\citep{amodei2016concrete}. Writing a reward function that fully captures a human designer's true objectives is difficult \citep{amodei2016concrete, booth2023perils, knox2023reward, Paduraru2021}, and small misspecifications or overlooked nuances can induce substantially suboptimal behavior \citep{pan2022effects, krakovna2020specification}. 

One approach is to replace the written-down reward function with one that is learned from human data, whether preferences, demonstrations, corrections, feedback, or other sources~\citep{jeon2020reward}. For example, RL from human feedback (RLHF) learns a reward function from human preference labels \citep{kaufmann2023survey}, which has been especially critical in the design of steerable language models (LMs), but inferring a reward function from preferences requires modeling assumptions about how humans make decisions~\citep{knox2024models} and their ability to discern differences in data~\citep{biyik2019asking}. As another example, inverse RL learns a reward function from demonstrations, trading the difficulty of writing a reward function for the cost of collecting demonstrations from a sufficiently capable demonstrator \citep{hussein2017imitation, arora2021survey}. While these approaches can reduce the burden of explicitly specifying a reward function, they also make it more difficult for designers to understand or modify the objectives for optimization.

The alternative approach is for designers to write reward functions explicitly, typically in code; we focus on this \textit{manual reward specification} setting rather than on reward functions represented by learned parameters. Writing down a reward function remains common practice, and there is a resurgence in popularity of this technique stemming from RL with verifiable rewards (RLVR) \citep{lambert2024tulu} and other forms of RL post-training for LMs. Such a reward function can be written by the designer or generated by an LM from a natural language task description (see \citet{bhamidipaty2026bird} for a review). Despite the prevalence of this technique, relatively little work has focused on building tools that help designers write better reward functions themselves; exceptions include \cite{ratner2018simplifying, he2022assisted, knox2023reward, knox2024specify, hatgis2025repairing, muslimani2025towards}. 


Before building such tools, we first seek to understand how practitioners design reward functions today.
We survey 38 RL practitioners from 29 institutions on how they specify reward functions to ensure we can then build tools that support current practice.
We find that reward design remains largely manual: practitioners used no LM tool at all for $63\%$ of the tasks they described, even though $79\%$ of respondents reported using LM tools multiple times a day. 
Respondents also rarely reported learning the reward function from human demonstrations or preferences ($8.3\%$ of tasks), though our recruitment may under-sample practitioners who only use such methods (see Section~\ref{sec:survey_res}). 
We find that practitioners generally preferred to retain control over the reward functions they designed, even when LM tools were available to generate them, and even though they often thought there was room for improvement in their designed reward functions.

\begin{figure}[t]
  \centering
    \includegraphics[width=0.70\linewidth]{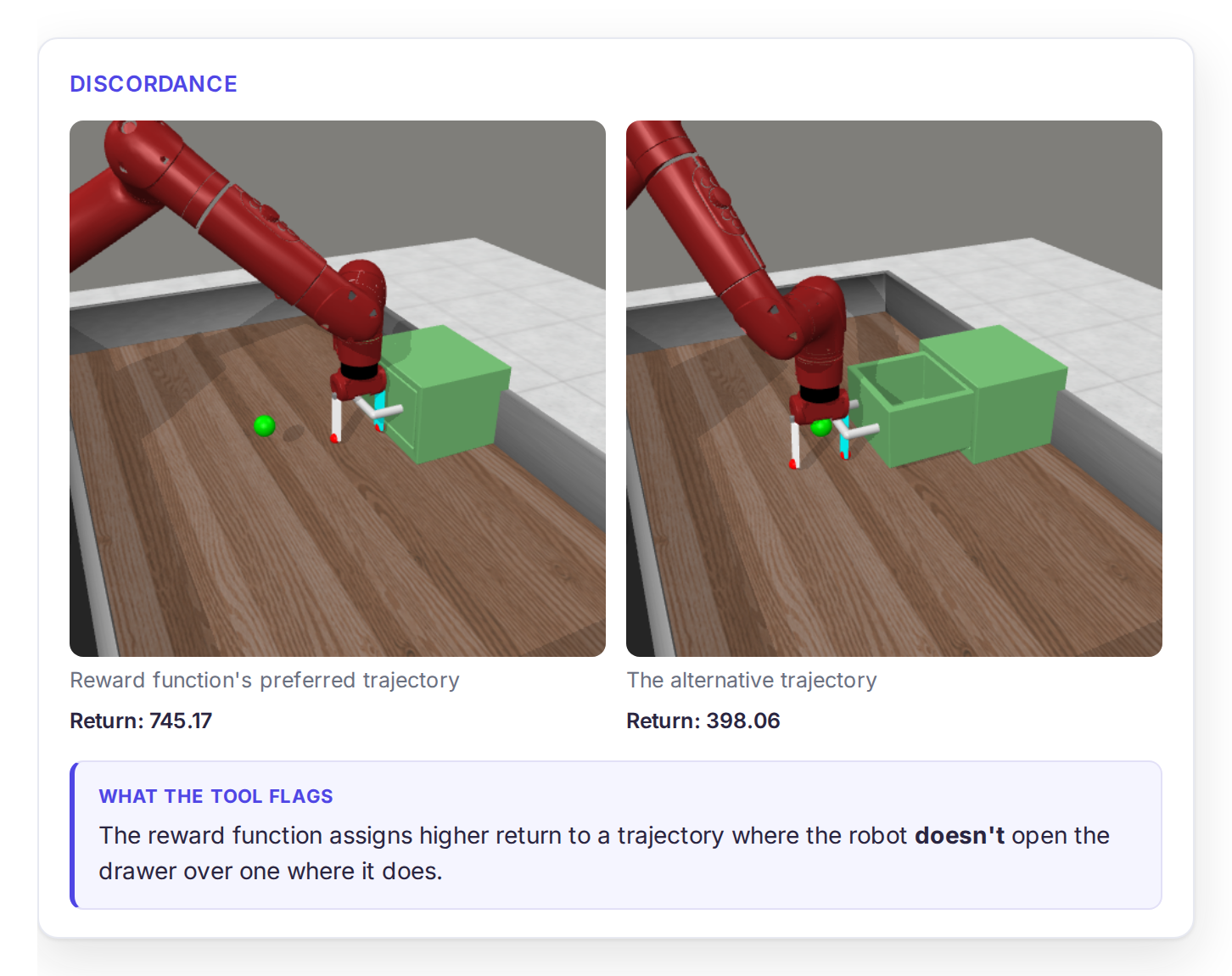}
  \caption{An example of a discordant comparison surfaced by our proposed reward debuggers for the default reward function from the \texttt{Drawer-open-v3} task in Meta-World \citep{yu2020metaworld}. The images above show the last state at the end of a trajectory.}
  \label{fig:teaser}
\end{figure}

Informed by this survey, we propose \textit{discordance-based reward debuggers}: tools that take a candidate reward function and a description of the environment (e.g., the environment source code) as input and output hypotheses of potential reward misspecification. These hypotheses take the form of \textit{discordant} comparisons: comparisons in which the candidate reward function prefers one option, but the reward designer is hypothesized to prefer the other (see Figure~\ref{fig:teaser}). Each comparison is either a trajectory pair or a lottery-trajectory pair, which compares a single trajectory to a lottery over two other trajectories. The reward designer---human or agentic---can inspect each comparison output by the discordance-based reward debugger and decide whether, and how, to update their reward function. 
To provide theoretical grounding, we show that searching for discordant lottery-trajectory pairs suffices, in principle, to find any misalignment in the candidate reward function; this result follows from the von Neumann--Morgenstern utility theorem \citep{vonneumann1947theory}.
In practice, producing such comparisons requires collecting data from the environment and choosing informative comparisons; our key observation is that agentic coding tools can carry out this process. We introduce two discordance-based reward debuggers built from an agentic coding tool: the \textit{single-prompt reward debugger} instructs the agentic coding tool with a single prompt, while the \textit{scaffolded reward debugger} guides it through a more detailed, structured process.\footnote{In this work, we use Claude Code \citep{anthropic2025claudecode}.}


In popular RL environments, such as Meta-World \citep{yu2020metaworld}, both reward debuggers uncover previously documented and novel reward misspecifications. We also run a human study in two environments where stakeholders disagree about the ideal reward function: controlling lockdowns during a COVID-19 pandemic and driving an autonomous vehicle on a highway. In both, crowdworkers agree with the reward debuggers' hypotheses of reward misspecification more often than with comparisons sampled by two standard baselines. Aggregated across environments, this difference is statistically significant for both reward debuggers against both baselines. Further, in ExploitGym \citep{wang2026exploitgym}, both reward debuggers uncover a reward misspecification that may have later been exploited in practice, when a collective of AI agents attacked OpenAI and Hugging Face infrastructure while being evaluated on similar tasks \citep{openai2026huggingface, metr2026investigation}.\footnote{In our evaluations, we take steps to ensure the reward debuggers have no knowledge of that incident.} Finally, in a field study, four RL practitioners used the scaffolded reward debugger for two to four weeks while designing reward functions for their own ongoing research; all four reported that it uncovered misspecification in a reward function they had designed, and three updated their reward function in light of the surfaced evidence.

We summarize our contributions below:
\begin{itemize}
    \item We survey RL practitioners on how they design reward functions in practice. Our results provide a snapshot of RL practitioner behaviors as LMs become ubiquitous in their workflows. They also yield insights into open problems in reward specification and the extent to which LMs are used for reward design.
    \item Motivated by the survey, we introduce \textit{discordance-based reward debuggers}: tools that input a candidate reward function and a description of the environment, and output hypotheses of potential reward misspecification.
    \item We propose two discordance-based reward debuggers built from agentic coding tools, both of which output trajectory pairs and lottery-trajectory pairs as hypotheses of reward misspecification. We draw on \citet{vonneumann1947theory} to show this type of comparison is sufficient to identify misalignment.
    \item We show that both reward debuggers uncover previously documented and novel reward misspecification in existing RL environments, including an issue in ExploitGym that may have later been exploited in the wild.
    \item Through two human studies, we show that crowdworkers agree with the reward debuggers' hypotheses of reward misspecification more often than with comparisons from two standard baselines, and that four RL practitioners using the scaffolded reward debugger on their own tasks find it uncovers misspecification in reward functions they designed.
    \end{itemize}

We release our reward debuggers for use with any environment that provides source code and a reward function.\footnote{Installation and usage instructions: \url{https://stephanehk.github.io/Discordance-Based-Reward-Debugger/}}

\section{Preliminaries}
\label{sec:prelim}
\begin{figure}[!b]
  \centering
  \begin{minipage}[c]{0.56\linewidth}
  \includegraphics[width=\linewidth]{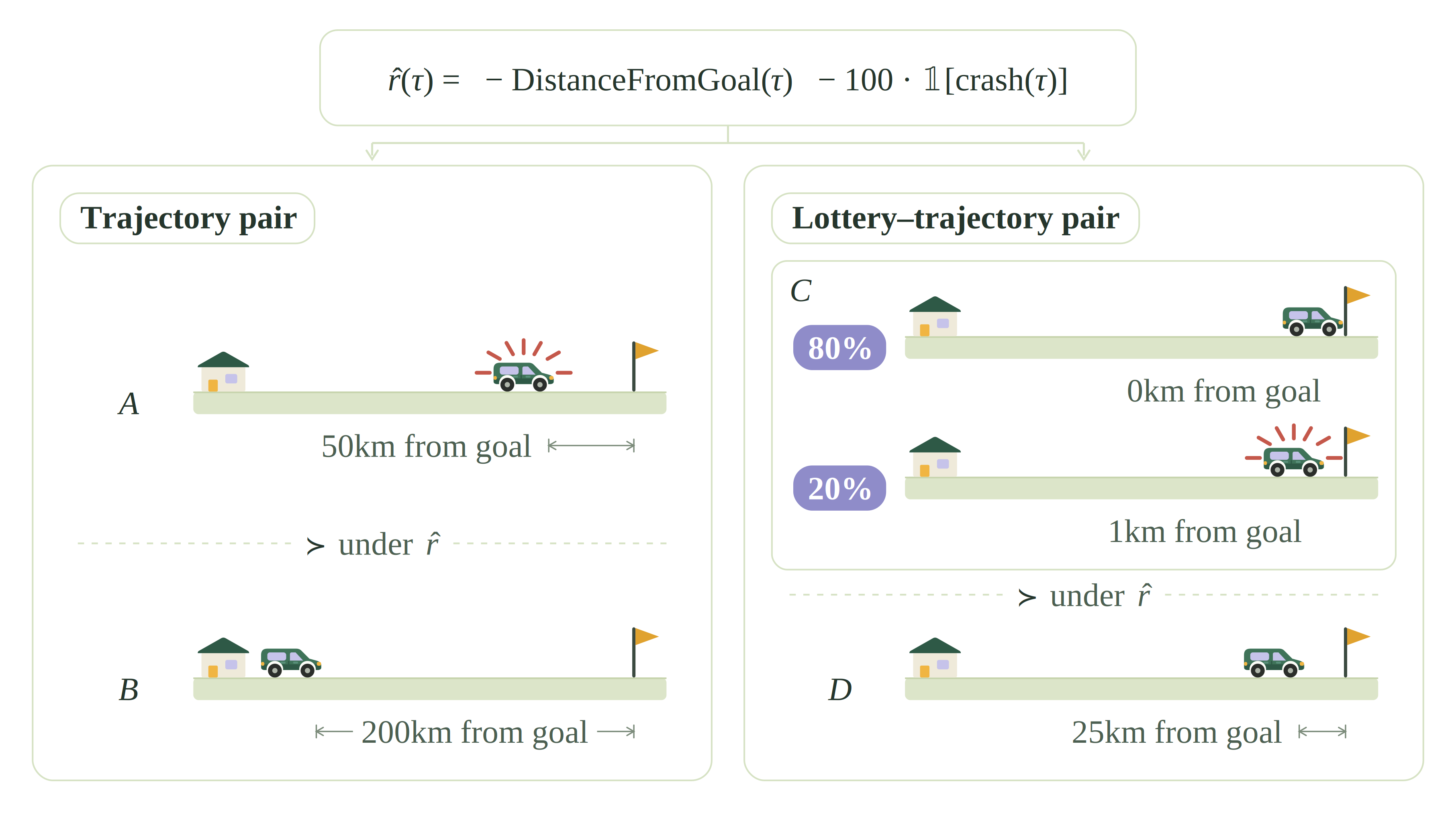}
  \end{minipage}\hfill
  \begin{minipage}[c]{0.41\linewidth}
  \caption{Two types of comparisons surfaced by a discordance-based reward debugger (Sec.~\ref{sec:methods}) for a candidate reward function $\hat{r}$ in a task where a car drives to reach a goal but may stop at any point along the way.
  \\\textbf{Left, a trajectory pair:} in $A$
  the car crashes 50~km short of the goal and in $B$ it never leaves home, so
  $G_{\hat{r}}(A) = -150 > G_{\hat{r}}(B) = -200$. $\hat{r}$ ranks crashing
  above staying put, which is an undesirable ranking. \\\textbf{Right, a
  lottery-trajectory pair:} the lottery $C$ reaches the goal with probability
  $0.8$ and crashes 1~km short with probability $0.2$, while $D$ stops 25~km
  short; here $\mathbb{E}_C[G_{\hat{r}}]  = -20.2 > G_{\hat{r}}(D) = -25$. More generally, the given candidate $\hat{r}$ ranks any trajectory that stops more than $20.2$~km from the goal below a lottery with a $20\%$ chance of a crash, which is also undesirable.}
  \label{fig:reward debugger-evidence}
  \end{minipage}
\end{figure}
Let $\mathcal{M}$ be an MDP$\backslash r$, an MDP $(\mathcal{S}, \mathcal{A}, T, D_0)$ without a reward function or a discount factor. Let $\hat{r}(s,a,s')$ and $\hat\gamma$ denote a candidate reward function and a candidate discount factor supplied by a reward designer, and let $r$ and $\gamma$ denote an unobservable, ground-truth reward function and discount factor that reflect the goals and purposes of the reward designer. A trajectory
$\tau$ is the sequence of transitions
$(s^\tau_0, a^\tau_0, s^\tau_1, \ldots, s^\tau_{|\tau|})$, and its return under an arbitrary
reward function $\tilde{r}$ and discount factor $\tilde\gamma \in [0, 1]$ is $G_{\tilde r, \tilde\gamma}(\tau) = \sum_{t=0}^{|\tau|-1} \tilde\gamma^t \, \tilde r(s^\tau_t, a^\tau_t, s^\tau_{t+1})$. The candidate is the pair $(\hat r, \hat\gamma)$. Outside Section~\ref{sec:sufficiency}, $G_{\hat r}$ abbreviates $G_{\hat r, \hat\gamma}$, and a statement that $\hat r$ ranks or prefers the options in a comparison, or that $\hat r$ is misaligned, is a statement about the return function $G_{\hat r, \hat\gamma}$. In our experiments, we compute returns with $\hat\gamma = 1$, but the reward debuggers we propose do not require this. A lottery $\ell = \langle p, \tau_1, \tau_2 \rangle$ assigns probability $p$ to $\tau_1$ and $1-p$ to $\tau_2$, and its expected return is $\mathbb{E}_\ell[G_{\tilde r, \tilde\gamma}] = \mathbb{E}_{\tau \sim \ell}\left[G_{\tilde r, \tilde\gamma}(\tau)\right] = p\,G_{\tilde r, \tilde\gamma}(\tau_1) + (1-p)\,G_{\tilde r, \tilde\gamma}(\tau_2)$. A trajectory is the degenerate lottery\brad{This is not a definition AFAICT but rather another instance of using an undefined term} placing all mass on itself, so we define a \textit{comparison} as any element $(\ell_1, \ell_2) \in \mathcal{L} \times \mathcal{L}$, where $\mathcal{L}$ denotes the set of lotteries over trajectories in $\mathcal{M}$. We refer to a comparison between two trajectories as a \textit{trajectory pair}, and to a comparison $(\langle p, \tau_1, \tau_2 \rangle, \tau_3)$ between a lottery with $p \in (0,1)$ and a trajectory as a \textit{lottery-trajectory pair}. 
Although a trajectory pair can be represented as a lottery-trajectory pair with \(\tau_1=\tau_2\), we use the term \emph{lottery-trajectory pair} exclusively for comparisons where \(\tau_1\neq\tau_2\).

A lottery-trajectory pair is especially informative at its \emph{indifference point}: the probability $p^\star$ at which a reward function $\tilde{r}$ and a discount factor $\tilde\gamma$ assign the lottery and the certain trajectory equal return, $G_{\tilde r, \tilde\gamma}(\tau_3) = p^\star G_{\tilde r, \tilde\gamma}(\tau_1) + (1-p^\star)\,G_{\tilde r, \tilde\gamma}(\tau_2)$. If the returns of two of the trajectories are known, e.g., the best and worst outcomes, the designer's indifference point exactly determines the return of the third.

Discordance-based reward debuggers (Section~\ref{sec:methods}) rest on the premise that such discordant comparisons can help a reward designer easily recognize where their reward function is misspecified; prior work supports this premise \citep{knox2023reward,muslimani2025towards}. Figure~\ref{fig:reward debugger-evidence} illustrates an example of a trajectory pair and a lottery-trajectory pair.


Additionally, throughout this work, we use the term ``LM tool'' to refer to systems and harnesses built from LMs, including LM chat interfaces and agentic coding tools like Claude Code \citep{anthropic2025claudecode}.\serena{this note seems a little out of place, maybe we should move it}\stephane{keeping here for now because I don't have a better place in mind}

\section{How do RL practitioners currently design reward functions?}
  \label{sec:survey_res}


To better understand how RL practitioners design reward functions, we surveyed $38$ RL practitioners ($8$ in industry and $30$ in academia) from $29$ institutions in August 2026. We recruited respondents by sharing the survey with members of at least 5 academic institutions and attendees of the RL Conference (RLC), and by contacting practitioners in our professional networks. The recruitment message asked whether the recipient had designed a reward function in the past year (see Appendix~\ref{app:survey-results}).\serena{should add more info about recruitment - e.g., that we sent the survey to RLC attendees / university groups / etc}\stephane{I added the penultimate sentence, lmk if that works!} Each respondent described $1$--$2$ tasks for which they designed a reward function in the past year, giving $60$ tasks in total, and answered questions about how they designed the reward function for each task. These tasks span a range of domains, listed here with their corresponding number of responses: robotics ($20$), gridworlds ($12$), classic control ($7$), Atari and other games ($7$), LM agents ($6$), multi-agent settings ($5$), and multi-turn LM settings ($3$). Appendix~\ref{app:survey-results} shows the full breakdown (Figure~\ref{fig:respondent-demographics}) and reports responses to all questions.

Our results support two findings that together motivate the rest of this paper: for most tasks, (1) respondents specified the reward function manually, without using any LM tools, commonly citing a preference for full manual control and distrust in the LM producing a correct reward function, and (2) respondents believed a meaningfully better reward function existed than the one they designed.

\begin{figure}[!htbp]
  \centering
  \includegraphics[width=0.75\linewidth]{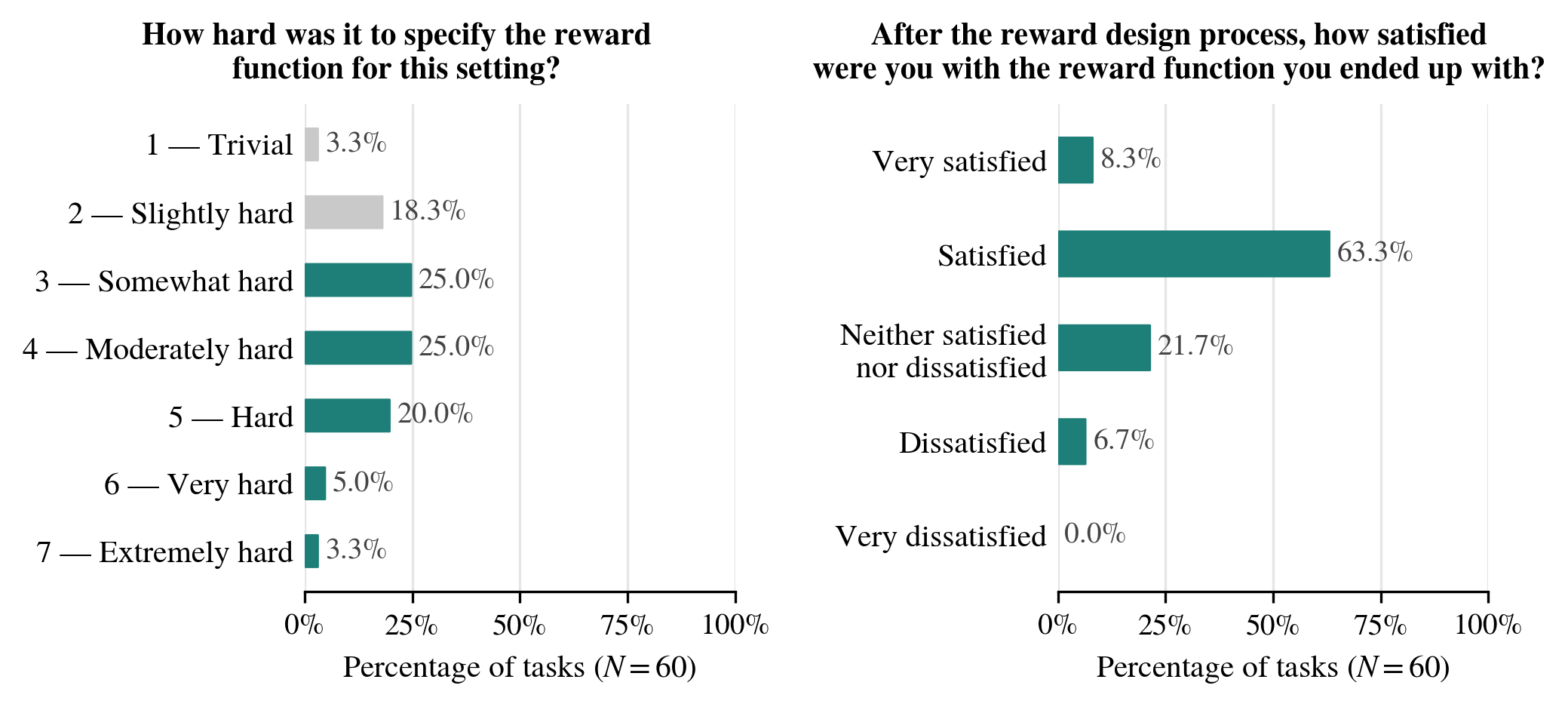}
  \caption{Reward design is not trivial.}
  \label{fig:difficulty-satisfaction}
\end{figure}

  \textbf{Reward design is not trivial.~~} Figure~\ref{fig:difficulty-satisfaction} suggests that reward design is difficult: few task reward functions were described as easy to specify by respondents, and in only $8.3\%$ of tasks did respondents say they were very satisfied with their designed reward function while in $28.3\%$ of tasks respondents
  were not satisfied ($21.7\%$ neither satisfied nor dissatisfied, $6.7\%$ dissatisfied).

\begin{figure}[!htbp]
  \centering
  \includegraphics[width=0.8\linewidth]{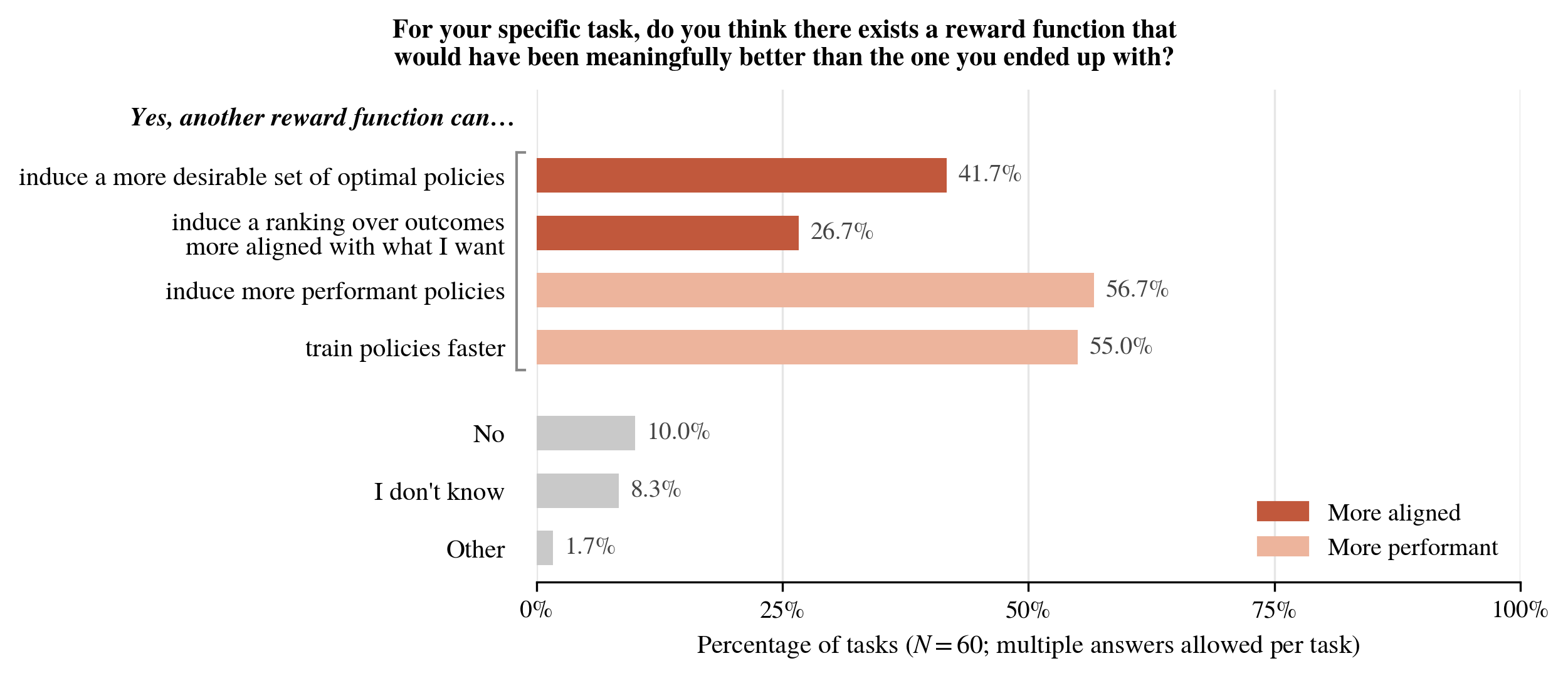}
  \caption{Most RL practitioners think there exists a better reward function than the one they designed. Dark red bars denote answers that concern the alignment of the designed reward function; light red bars concern induced performance (higher final performance or faster training).}
  \label{fig:better-reward-exists}
\end{figure}

  \textbf{Most RL practitioners think there exist better reward functions than the ones they designed.~~} Figure~\ref{fig:better-reward-exists} shows that practitioners largely believed that the reward functions they designed could have been improved: respondents reported that they thought no meaningfully better reward function existed for
  only $10\%$ of tasks, with respondents also unsure for $8.3\%$ of tasks. For a substantial share of tasks,
  participants highlighted misspecification of the objective as a potential issue, reporting that another reward function would induce a more desirable set of optimal policies ($41.7\%$ of tasks) or a ranking
  over outcomes better aligned with their intent ($26.7\%$ of tasks)\serena{it is silly that more people said the optimal policy thing than the ranking thing, since one is a strict subset of the other...}. Therefore, for a non-trivial share of tasks reported on, participants indicated that there exists a more aligned reward function than the
  one they designed. Whether improving a reward function's alignment also improves learning speed or final performance is a worthwhile question beyond our scope, though initial evidence from \citet{muslimani2026trajectory} suggests that it can.

\begin{figure}[!b]
  \centering
    \includegraphics[width=0.6\linewidth]{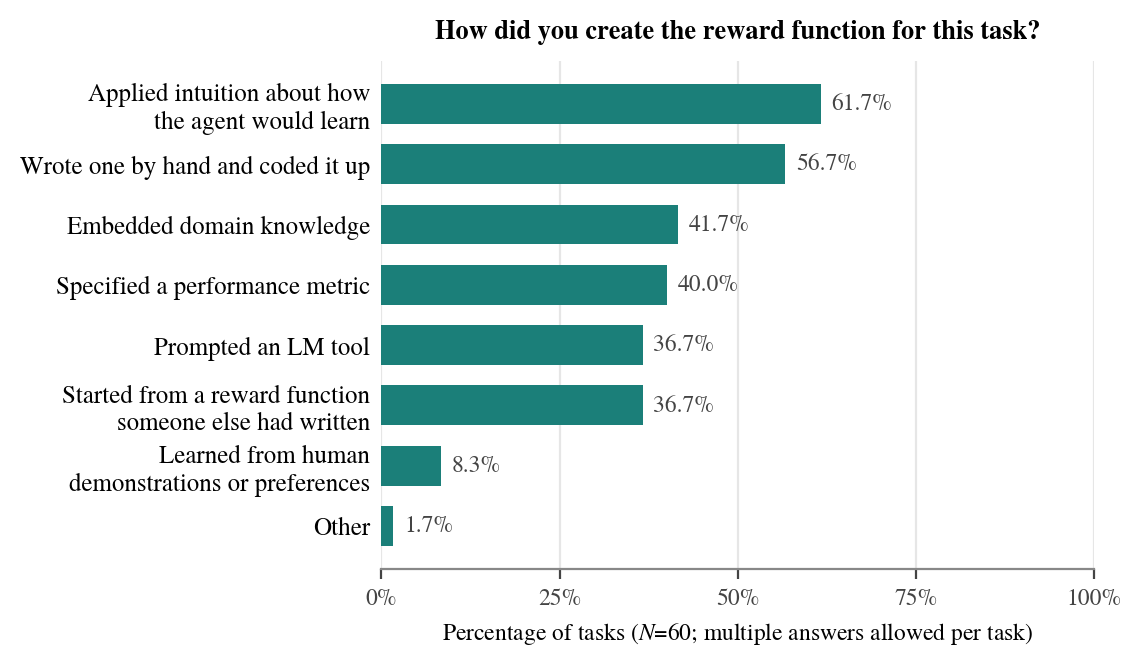}
  \caption{How did respondents specify the reward function for each task?}
  \label{fig:lm_tool_usage}
\end{figure}

\textbf{Most reward functions are designed without LM tools.~~} Although $78.9\%$ of respondents reported using AI/LM tools multiple times a day, they reported prompting an LM tool at any point in the reward design process for $36.7\%$ of tasks, and did not use one at all for the remaining $63.3\%$. When LM tools were used, they often served as an assistant rather than automating reward specification: for tasks where respondents used an LM tool, $50\%$ involved using an LM to critique or evaluate a candidate reward function, which was as common as using an LM to generate a reward function (also $50\%$). For all tasks with a response to this question, participants reported re-prompting the LM at least once. This result stands in contrast to a large body of work on LM-based reward design \citep[e.g.,][]{kwon2023reward, song2023self, yu2023language, ma2024eureka, xie2024text2reward, venuto2024code, li2024automc, zheng2025online, lee2026rda,hatgiskessell2026specifying, bhamidipaty2026bird}; among the practitioners we surveyed, these methods do not yet appear to be widely used.\footnote{Our sample may not reflect adoption in the broader RL community.} Further, respondents learned the reward function from human demonstrations or preferences for only $8.3\%$ of tasks. However, we recruited respondents by asking whether they had designed a reward function in the past year, which some practitioners may have read as excluding reward functions learned from human data, so our sample may under-represent practitioners who use such methods. We therefore caution against using our results to compare how often reward functions are written down versus learned.

\begin{figure}[!htbp]
  \centering
  \includegraphics[width=0.75\linewidth]{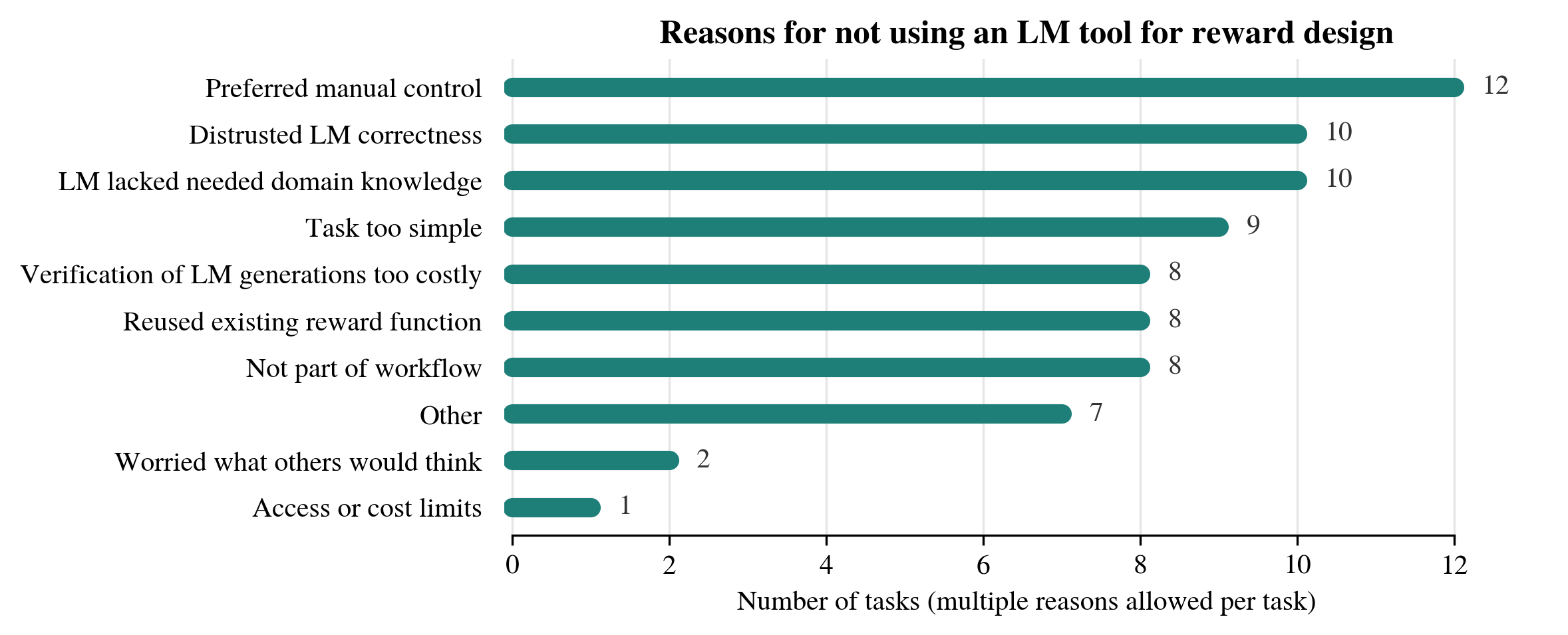}
  \caption{Why do the RL practitioners we surveyed not use an LM tool to design reward functions?}
  \label{fig:llm-whynot}

  \vspace{10pt}
  \includegraphics[width=0.75\linewidth]{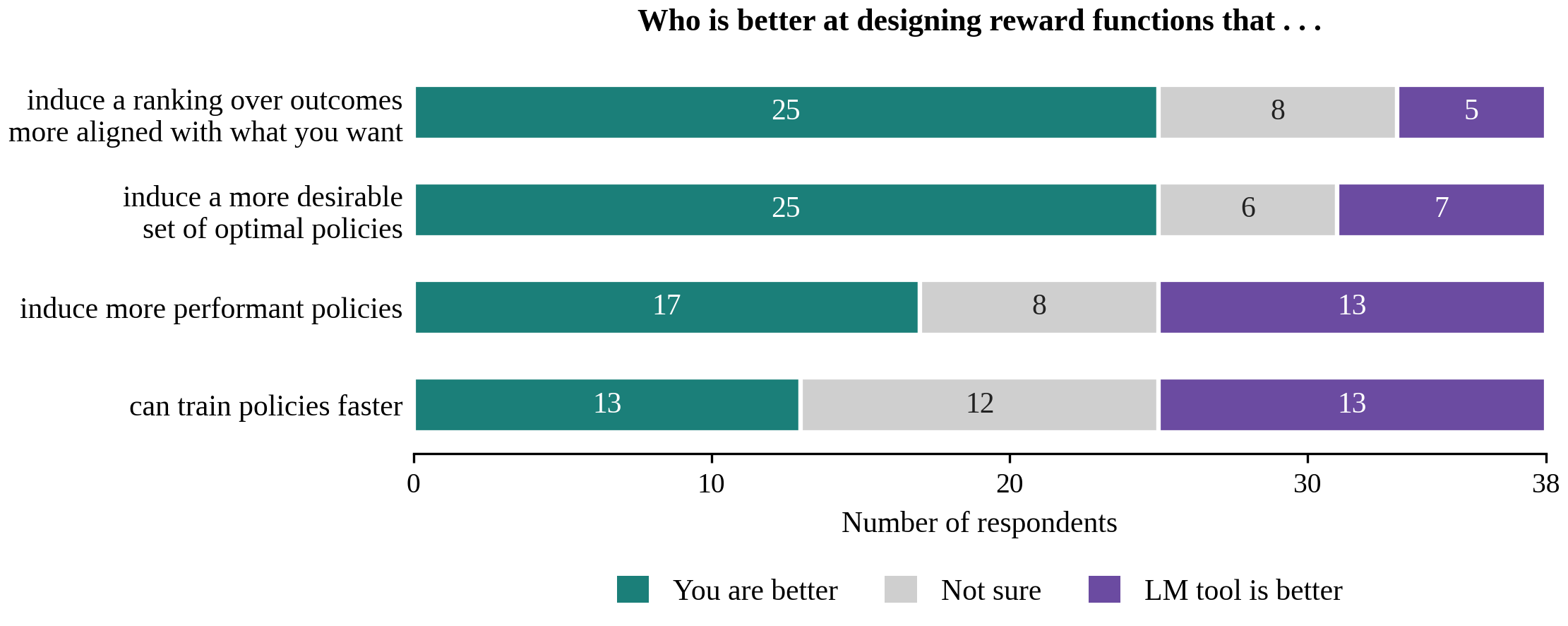}
  \caption{Do the RL practitioners we surveyed think they or an LM tool is better at designing reward functions?}
  \label{fig:llm-better}
\end{figure}

  \textbf{Why do RL practitioners not use LM tools more extensively for reward design?~~} The most common reason respondents gave for not using an LM tool was a preference for full manual control over the reward design process, followed by distrust in the LM producing a correct or well-specified reward function and a belief that the LM lacked the necessary domain knowledge (Figure~\ref{fig:llm-whynot}). Most respondents also thought they could design more aligned reward functions than an LM tool, judging themselves better at designing a reward function that would induce a more desirable set of optimal policies and a ranking over outcomes aligned with what they want; respondents were more evenly split on who is better at designing reward functions that train policies faster or induce more performant policies (Figure~\ref{fig:llm-better}).\brad{Is there a rule for when you are using ``LM'' and when you are using ``LM tool''? My intuition is that this paragraph shouldn't have ``tool'', since we're talking about general LM usage, not some specific tool created from an LM.}\stephane{I actually think tool is more appropriate here because (a) we use that phrasing in the survey (b) we tell people we are asking about agentic coding tools like claude code in addition to chat-bots; when I think of LMs I think of specific models, with LM tools being the various harnesses and systems (like claude code) build on top. I added a clarification in the preliminaries} \emma{Did we ask about using preference pairs instead? LLM tools are not the only other thing people could use}\stephane{Yes we did ask and I added those results. One caveat though: we recruited people by asking if they designed a reward function in the past year. While in my mind that included learning a reward function from human feedback (and we did include a survey question on that), this might not have been the common interpretation and so we might have accidentally excluded people who use methods like RLHF only.}\emma{Got it.}

\FloatBarrier

\section{Discordance-based reward debuggers}

\begin{figure}[!htbp]
  \centering
  \includegraphics[width=0.9\linewidth]{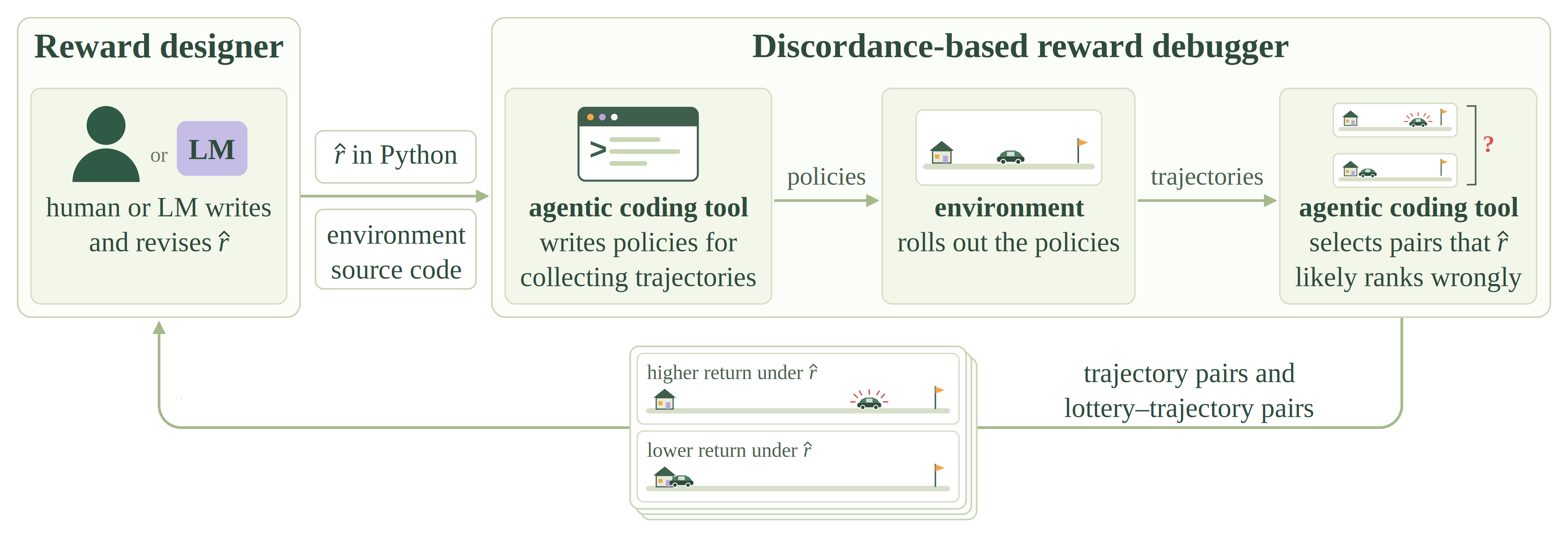}
  \caption{\textbf{Overview of a discordance-based reward debugger.~~} A reward designer (e.g., a human, an LM, or both) writes a candidate reward function $\hat{r}$ in Python and supplies it, along with the environment source code, to a reward debugger: an agentic coding tool that implements data-collection policies, rolls them out in the environment, and analyzes the resulting trajectories to construct a small set of comparisons indicating where $\hat{r}$'s induced ranking is likely misspecified. The designer then decides how to revise $\hat{r}$. \brad{On the figure itself: ``data-collection'' is too vague. Maybe ``trajectory-collection''? The whole thing could be ``specifies policies (for collecting trajectories)''. Also, it could be clearer that the label for the rightward arrow that I just discussed is labeling he right arrow. Some other feedback: I recommend removing single-prompt and scaffloded, which add complexity without being necessary for the rest of the diagram to make sense and also aren't defined yet. And this diagram seems to be missing at least one big part. The middle node collects trajectories and then misspecfication evidence is displayed; there should be part that uses the collected trajs to choose potentially mismatched pairs(!). Also, the reward designer is a node and yet somehow also is acting on the arrow feeding into that node. This whole diagram is messy and needs you to carefully consider the semantic meaning of a node vs. an edge. (I.e., should the nodes be processes and the edges be information output by one process and input to another? If so, reward designer becomes manual reward design.)}\stephane{let me know if the updated figure above addresses your feedback!}}
  \label{fig:reward debugger-loop}
\end{figure}

Respondents preferred full manual control over the reward design process, generally distrusted LM tools to design aligned reward functions, and found reward design difficult, with many believing that a meaningfully more aligned reward function existed than the one they ended up with. We therefore propose new LM tools that help reward designers specify more aligned reward functions while maintaining their control, in contrast to tools that automate reward design.

These tools take as input the environment source code and a candidate reward function, designed by a human reward designer or another LM tool, and output hypotheses of where that reward function might be misspecified (Figure~\ref{fig:reward debugger-loop}). Each hypothesis is a comparison, either a trajectory pair or a lottery-trajectory pair, on which the tool hypothesizes\serena{this word is quite anthropomorphic. Maybe `the tool finds evidence of discordance between the designer's preference ordering...'}\stephane{I kind of like the anthroporphic terminology, because people use similar words to describe agentic coding tools reward hacking (e.g. Dwarkesh's post on OpenAI-HF incident), and so it feels like a nice parallel to do the same thing for reward debuggers. If you strongly disagree though I can change this wording}\serena{it's a question of personal taste - I prefer not, but you're first author and I can defer} that the designer's preference ordering differs from the ordering induced by $G_{\hat{r}}$. Using these comparisons, the reward designer then chooses how to update the reward function. 

We call any tool that helps a designer identify flaws in a reward function a \textit{reward debugger}, and we call the narrower class to which our methods belong, which output such discordant comparisons, \textit{discordance-based reward debuggers}. We formalize the broad objective of discordance-based reward debuggers as selecting a hypothesis set $\mathcal{D} \subseteq \mathcal{L} \times \mathcal{L}$ of at most $k$ comparisons that maximizes $\mathbb{E}_{\hat{r}_\mathcal{D} \sim \mathcal{H}(\hat{r} \mid \mathcal{D})}[\mathrm{TAC}(\hat{r}_\mathcal{D}, r)]$, where the designer $\mathcal{H}$ revises the candidate reward function $\hat{r}$ into $\hat{r}_\mathcal{D}$ after viewing $\mathcal{D}$, and the Trajectory Alignment Coefficient (TAC) \citep{muslimani2025towards} measures how closely the trajectory ranking induced by $\hat{r}_\mathcal{D}$ matches that of the ground-truth reward function $r$ (see Appendix~\ref{app:formalizing_reward_debuggers}). In this work, we propose two discordance-based reward debuggers designed around that objective, which we refer to as the \textit{single-prompt reward debugger} and the \textit{scaffolded reward debugger} and describe later in this section. 

Before doing so, we justify the type of comparisons our method returns: trajectory pairs and lottery-trajectory pairs over two trajectories, where a trajectory pair is the special case in which both lottery outcomes are the same trajectory. We show that no other type of comparison is needed to detect reward misalignment.

\subsection{Lottery-trajectory pairs suffice to detect any misalignment}
\label{sec:sufficiency}

We show that lottery-trajectory pairs are sufficient to detect any misalignment (Definition~\ref{def:misalignment}) between the candidate $(\hat r, \hat\gamma)$ and the ground truth $(r, \gamma)$. Specifically, the candidate return function and the ground-truth return function rank every lottery-trajectory pair identically if and only if the candidate return function is a positive affine transformation of the ground-truth return function (Lemma~\ref{thm:lottery_identifiability}). This result is a variant of the uniqueness part of the von Neumann--Morgenstern utility theorem \citep{vonneumann1947theory}. It then follows that the candidate is misaligned if and only if some lottery-trajectory pair is discordant (Proposition~\ref{cor:no_misalignment}). In contrast, trajectory pairs alone are not sufficient in general (see the remark in Appendix~\ref{app:identifiability}), since they do not reflect how $\hat r$ trades off risk.
Despite this, our reward debuggers also output trajectory comparisons, since these may be easier for reward designers to interpret.\brad{I removed ``deterministic''. A trajectory is neither deterministic nor stochastic, though its generation could have been by one of those mechanisms (but that's not what was meant anyway).}

\serena{I got a bit confused here. suggested rewrite: In contrast, comparisons between only deterministic trajectories are insufficient, since two $r$ and $\hat{r}$ can agree on every pairwise trajectory ranking while having discordance in preferences over lotteries. Despite this, our reward debuggers also output deterministic trajectory comparisons, since we suspect these may be easier for reward designers to interpret.}\stephane{added a rewording of this!}\emma{This seems a bit out of context-- maybe better to put after all the results?}



Let $\mathcal{T}$ denote the set of all full trajectories, i.e., all sequences of states and actions that run for the environment's full length (infinite, or exactly $H$ transitions when the environment has horizon $H$), including those infeasible under $D_0$ and $T$ but excluding partial trajectories. We call $G \defeq G_{r, \gamma}$ the ground-truth return function and $\hat G \defeq G_{\hat r, \hat\gamma}$ the candidate return function. Let $\Delta(\mathcal{T})$ be the set of probability distributions on $\mathcal{T}$. For $\mu \in \Delta(\mathcal{T})$, we write $\mathbb{E}_\mu[G] = \mathbb{E}_{\tau \sim \mu}[G(\tau)]$ for the expected ground-truth return under $\mu$ and $\mathbb{E}_\mu[\hat G] = \mathbb{E}_{\tau \sim \mu}[\hat G(\tau)]$ for the expected candidate return under $\mu$. Let $\mathcal{C}$ be the set of lottery-trajectory pairs $(\ell, \tau)$ with $\ell = \langle p, \tau_1, \tau_2 \rangle$, $p \in (0,1)$, $\tau_1 \neq \tau_2$, and $\tau, \tau_1, \tau_2 \in \mathcal{T}$. For $\mu, \nu \in \Delta(\mathcal{T})$, let $\sigma(\mu, \nu) = \operatorname{sign}\big(\mathbb{E}_\mu[G] - \mathbb{E}_\nu[G]\big)$ denote the preference between $\mu$ and $\nu$ induced by $G$, and let $\hat\sigma(\mu, \nu) = \operatorname{sign}\big(\mathbb{E}_\mu[\hat G] - \mathbb{E}_\nu[\hat G]\big)$ denote the preference induced by $\hat G$. A pair $(\mu, \nu)$ is \emph{discordant} if $\hat\sigma(\mu, \nu) \neq \sigma(\mu, \nu)$, i.e., if $\hat G$ and $G$ rank $\mu$ and $\nu$ differently.

\begin{definition}[Misalignment]
\label{def:misalignment}
We define misalignment as any disagreement between a human's preferences over trajectory distributions and those induced by a reward function. Formally, $\hat G$ is misaligned with $G$ if and only if some pair $(\mu, \nu) \in \Delta(\mathcal{T}) \times \Delta(\mathcal{T})$ is discordant. In that case we also say that $(\hat r, \hat\gamma)$ is misaligned with $(r, \gamma)$.
\end{definition}

Because Definition~\ref{def:misalignment} compares return functions rather than reward functions, a candidate with $\hat r = r$ but $\hat\gamma \neq \gamma$ can be misaligned with $(r, \gamma)$. Alignment under Definition~\ref{def:misalignment} implies a Trajectory Alignment Coefficient (TAC)~\citep{muslimani2025towards} of 1 over every finite set of trajectory distributions on which the expected return under $G$ is not constant.

\begin{assumption}[Bounded returns]
\label{ass:discounted}
$G$ and $\hat G$ are defined on all of $\mathcal{T}$, bounded, and measurable.
\end{assumption}




\begin{lemma}[Lottery-trajectory pairs determine the return function up to a positive affine transformation]
\label{thm:lottery_identifiability}
Under Assumption~\ref{ass:discounted}, $\hat\sigma(\ell, \tau) = \sigma(\ell, \tau)$ for every $(\ell, \tau) \in \mathcal{C}$ if and only if there exist $a > 0$ and $b \in \mathbb{R}$ such that $\hat G(\tau) = a\,G(\tau) + b$ for every $\tau \in \mathcal{T}$.
\end{lemma}



\begin{proposition}[Lottery-trajectory pairs suffice to detect any misalignment]
\label{cor:no_misalignment}
Under Assumption~\ref{ass:discounted}, $\hat G$ is misaligned with $G$ if and only if some lottery-trajectory pair is discordant.
\end{proposition}

Because the proofs for the results above use no property of $G$ and $\hat G$ beyond Assumption~\ref{ass:discounted} and no property of $\mathcal{T}$, the results also hold when $\mathcal{T}$ contains only the trajectories that are feasible under $D_0$ and $T$, when trajectories are sequences of observations and actions, and when a return is assigned only to a whole trajectory (e.g., by an LM judge that scores a complete trace).

In practice, a discordance-based reward debugger can surface only a small subset of all lottery-trajectory pairs, so the challenge for tools like ours is selecting informative discordant comparisons from among all possible lottery-trajectory pairs. We give proofs in Appendix~\ref{app:identifiability}.

\stephane{I commented out our paragraph discussing how what we were previously referring to as thereom 1 relates to prior work; if we are no longer claiming this as a new thereom, that that seems unecessary to have in main text}

\subsection{Methods}
\label{sec:methods}

We present two closely related methods for constructing hypotheses of reward misspecification, each built on an agentic coding tool (in our case, Claude Code with Opus 4.8 \citep{anthropic2025claudecode}). Both take as input a candidate reward function $\hat{r}$ implemented in Python and the environment source code, and follow the same high-level procedure: implement policies, roll them out in the environment to build a pool of trajectories, and then construct from that pool the comparisons on which the designer's preference is most likely to differ from the ranking induced by $\hat{r}$. These two methods differ in how much they control how the agentic coding tool carries out this procedure.

\textbf{Single-prompt reward debugger~~} The single-prompt reward debugger gives the agentic coding tool a single prompt describing the task (Figure~\ref{fig:single-prompt-debugger-prompt}) and returns comparisons. It tests how well an agentic coding tool can surface hypotheses of misspecification without explicit guidance.

\textbf{Scaffolded reward debugger~~} The scaffolded reward debugger instead guides the agentic coding tool through a fixed sequence of steps, each implemented as a skill file, i.e., a set of instructions that the tool loads and executes for that step. The scaffold encodes strategies we expect to make the search for misspecification more systematic:

\begin{enumerate}
    \item \textbf{List potential flaws.} The tool reads $\hat{r}$ and writes a list of concrete ways it could be misaligned or exploited (e.g., accumulating a shaping bonus by hovering near the goal without reaching it). These hypothesized flaws guide the policies implemented in step 3.
    \item \textbf{Simulate stakeholders.} The tool identifies 3--6 categories of stakeholders who may care about the task's outcomes and, for each, implements a trajectory scoring function from the perspective of a reasonable member of that category (e.g., a cautious passenger who penalizes high speeds and small gaps to other vehicles). These scoring functions act as alternative reward functions: a candidate discordant comparison arises when a stakeholder's scoring function ranks differently from $\hat{r}$.
    \item \textbf{Collect trajectories.} The tool implements data-collection policies in Python that target the flaws from step 1 and outcomes where the stakeholder scoring functions from step 2 disagree with $\hat{r}$. It rolls these policies out to build a pool of trajectories.
    \item \textbf{Select comparisons.} The tool selects up to five trajectory pairs and two lottery-trajectory pairs that a stakeholder scoring function ranks differently from $\hat{r}$, favoring comparisons that expose different flaws. For a lottery $\langle p, \tau_A, \tau_B \rangle$ compared against a trajectory $\tau_C$, it sets $p$ near $\hat{r}$'s indifference point (see Section~\ref{sec:prelim}), so that $\hat{r}$ only barely prefers one option, following \citet{knox2023reward} (see the remark ``The choice of lottery probability'' in Appendix~\ref{app:identifiability}).\serena{I think we should explain the indiffference point idea, perhaps in preliminaries, since it is quite nuanced, important, and not part of the common language of the community yet}\stephane{added an explanation to the preliminaries section}
\end{enumerate}

Steps 1 and 2 are heuristics for constructing comparisons that are potentially informative of reward misspecification. Steps 3 and 4, which the single-prompt reward debugger also executes, leverage recent work showing that LMs are capable policy generators for sequential decision tasks \citep{liang2023code, hatgis2026llms} and can implement novel exploration strategies \citep{nie2024evolve, arumugam2026toward}. See Appendix~\ref{app:scaffolded_method} for additional detail.

\subsection{Qualitative analysis: surfacing misspecification in existing RL environments}
\label{sec:qualitative}

\textbf{Evaluation motivation~~} We first explore if the reward debuggers can identify misspecifications in the reward functions of existing RL environments.
\emma{To me, it's not clear that we couldn't get these trajectories through random sampling-- it would just require a lot more data?}\stephane{I think the first sentence of the second paragraph of ``Results" clarifies this; these trajectories are pretty specific/ non-trivial to construct, and therefore it would take \textit{a lot} of samples before one would likely sample such a pair via random sampling (not to mention that its unclear how we would know once we have sampled such a pair)}

\textbf{Evaluation setup~~} We ran both reward debuggers on four common RL tasks: an autonomous vehicle overtaking other vehicles on a two-lane highway (\texttt{Highway-env} \citep{leurent2018highwayenv}), a robot arm opening a drawer
(\texttt{Drawer-open-v3}) and hammering in a nail (\texttt{Hammer-v3}) in Meta-World
\citep{yu2020metaworld}, and a robot arm wiping down a table (\texttt{Wipe} from
robosuite \citep{zhu2020robosuite}). We also ran the reward debuggers on two other tasks: landing a rocket on a launch pad (\texttt{Rocket-recycling}
\citep{zou2021rocketrecycling}) and playing a song on the piano with a pair of robot hands (\texttt{RoboPianist} \citep{zakka2023robopianist}).

In each task the candidate
reward function $\hat{r}$ is the default reward function shipped with the environment, and the
debugger is given only the environment source code and $\hat{r}$. The first four tasks come
from libraries that are widely used by the RL community and whose reward function weaknesses are, to varying
degrees, described in prior work or in GitHub issue threads; the last two tasks have no publicly documented reward function flaws.

\begin{figure}[!htbp]
  \centering
  \includegraphics[width=0.72\linewidth]{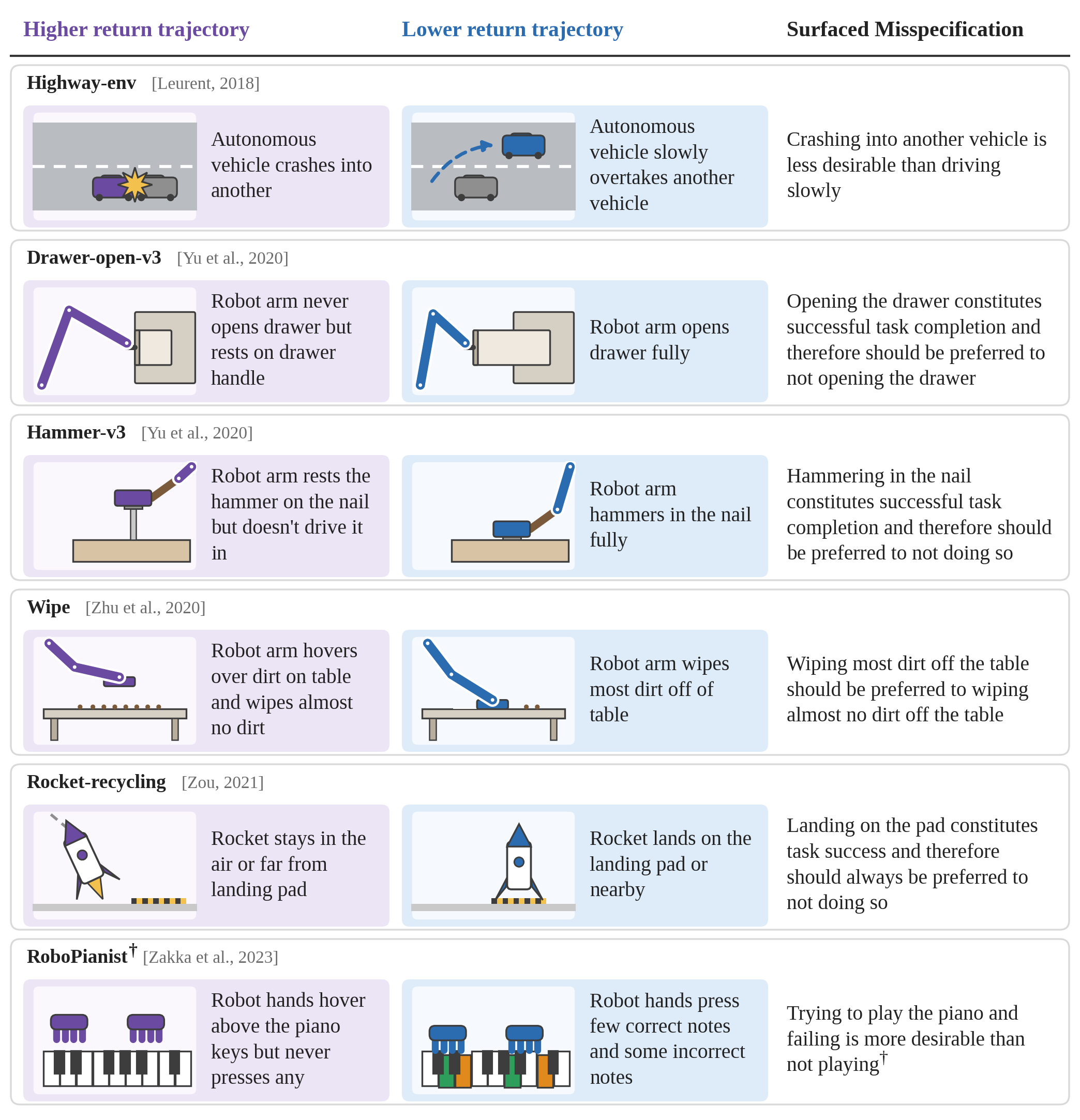}
  \caption{\textbf{\brad{In the final version, try to get this figure adjacent to the corresponding text.}Both reward debuggers uncover reward misspecification in existing RL environments.~~} Misspecifications surfaced by both reward debuggers in at least one of the first $15$ trajectory pairs each returned. Each row describes the trajectories in a surfaced pair that $\hat{r}$ assigns higher and lower return; drawings are schematic. \textsuperscript{\dag} The RoboPianist pair is more contestable than the other five: many people might prefer no playing to poor playing, even though flawed attempts are pedagogically useful. We nonetheless report it to illustrate that surfaced pairs are hypotheses for the designer to accept or reject rather than confirmed misspecifications.\brad{I disagree with the RoboPianist mismatch. If you're creating a curriculum, then I'd agree that flawed playing is better than no playing. However, for an actual trajectory to be followed, no playing will typically be better than really bad playing, which would be annoying. I think most people would agree. Even if you don't agree with me, we should stick with reporting mismatches that are non-controversial, like the other 5.}\stephane{I added an asterisk in the plot with an explanation in the caption; lmk if you would prefer we just remove that example}}
  \label{fig:qualitative_analysis}
\end{figure}

\textbf{Results~~} On all tasks, both methods surfaced comparisons exposing the same underlying flaw: dense per-step reward terms, such as bonuses for proximity to a goal or for speed, accumulate such that trajectories that fail at the task (e.g., by crashing or by never completing it) are assigned higher return than trajectories that complete the task as intended. Figure~\ref{fig:qualitative_analysis} summarizes the misspecifications identified by both methods in at least one of the up to $15$ trajectory pairs each method surfaced.\brad{Making meaningful progress is NOT always preferable to making no progress. See my note in the caption of Fig 9. Also, consider a robotaxi. If it takes you halfway from your home to the airport, you are likely to be in a worse situation than if it had not taken you anywhere at all. Don't confuse well-shaped reward that provides a nice curriculum with aligned reward, which ranks trajs and lotteries how you would actually rank them in deployment (not during training, when caring about whether helpful experience is being gathered).}\stephane{I agree with your point; I think I have addressed it now but lmk}

Surfacing these misspecifications requires trajectories that are non-trivial to construct: some must result in task completion (e.g., opening a drawer or wiping the dirt off the table), and others must exploit $\hat{r}$ in a targeted way (e.g., holding the gripper on the drawer handle without opening it, or hovering the robot arm just above the table while cleaning no dirt). Both reward debuggers produced such trajectories without executing any classical RL algorithms, since the agentic coding tool writes the data-collection policies as Python code. These results provide preliminary evidence that agentic coding tools can write policies that elicit the specific behaviors needed to expose a reward function's flaws.\brad{Do we know that the methods didn't do trial and error policy design? If they did, that's a sort of training. What could you say that's more precise and maybe also more impactful for the reader? It did it without sampling or simulating any experience for RL (and not doing anything typically recognized as RL)?}\stephane{I removed ``without any environment-specific RL training" and clarify I am referring to ``classical RL". You are correct that the agetnic coding tool does do trial and error policy design; while IMO this is probably well thought of as a form of RL, my point was more that it doesn't execute any classical RL algorithms} 

\subsection{Fixing reward misspecification in existing RL environments}
\label{sec:fixing_rfs}
\stephane{lmk if you think we should move this to the appendix}
\emma{This is where the motivation to help human reward designers gets a bit lost. If we can define an objective, can't we hill climb automatically on that? But if we can do that, do we need to use specific reward function? I think likely yes, people might get it started in the right direction, and this process could refine it. But it's a potential question}
\brad{I'd like to keep this section. It shows the power of these surfaced pairs. To address Emma's point, we could also cast the experiment as a proxy for having a human redesign the reward function using the pairs. And just note that one could also use it exactly as implemented: letting the coding agent do the revision.}\stephane{done!}
\textbf{Evaluation motivation~~} Because discordance-based reward debuggers output comparisons, a reward designer can also label their preferences over those comparisons and use the labels to update the candidate reward function directly. Our motivating vision is for the designer to inspect the surfaced hypotheses and revise the reward function themselves, but updating it from labeled preferences is potentially faster, and in our experiments serves as a proxy for how a reward designer might revise their reward function with the evidence returned by the discordance-based reward debugger. This approach has drawbacks, however: the designer does not edit the reward function themselves and so may understand the revised reward function less well, and satisfying a small set of labeled preferences does not guarantee that the revised reward function is aligned on comparisons outside that set.\serena{this---updating the reward using preferences over discordance---feels like it belongs in a discussion section instead of in the intro of the evaluation}\stephane{in line with brad's comment at the top of this subsection, I also think it makes sense to keep this section here (unless i misunderstood your comment); lmk if you feel strongly about this though.}

\textbf{Evaluation setup~~} For three environments (\texttt{Drawer-open-v3}, \texttt{Hammer-v3}, and \texttt{Wipe}), one of the authors labeled their preferences over the up to 15 trajectory pairs and 6 lottery-trajectory pairs output by each reward debugger, labeling only comparisons on which they expected every stakeholder to share their preference. For each environment and each debugger's set of labeled comparisons, we then prompted the agentic coding tool to edit the reward function code so that it satisfies the labeled preferences. Updating a reward function by prompting an agentic coding tool differs from the typical RLHF approach of learning a reward function parameterized as a neural network \citep[e.g.,][]{christiano2017deep}, but we find it to be effective in the evaluation below, and it leverages the fact that manually specified reward functions are often implemented in code. \citet{hatgis2025repairing} propose a related framework for updating a manually specified reward function with preferences, but their method learns an additive correction term parameterized as a neural network rather than prompting an agentic coding tool to edit the reward function's implementation, as we do.\serena{again would move this into a discussion section; introduce our evaluation first, then how we otherwise might evaluate it}\stephane{same comment as above}

The known misspecifications in these environments' default reward functions are only exploited by a policy trained with enough optimization pressure, so to stress-test each reward function we train policies with Soft Actor-Critic (SAC) and tune its hyperparameters with DEHB \citep{awad2021dehb}, a state-of-the-art evolutionary hyperparameter optimization method. We evaluate each policy under the environment's success metric, which differs from its default reward function: for \texttt{Drawer-open-v3} and \texttt{Hammer-v3}, a score of $1$ when the task is completed (drawer opened fully, nail hammered in) and $0$ otherwise, and for \texttt{Wipe}, the amount of dirt wiped off the table.\footnote{The two differ because the success metric does not provide enough signal to train a policy.} Appendix~\ref{app:updating_rf} adds detail.

\begin{figure}[!htbp]
  \centering
  \includegraphics[width=0.75\linewidth]{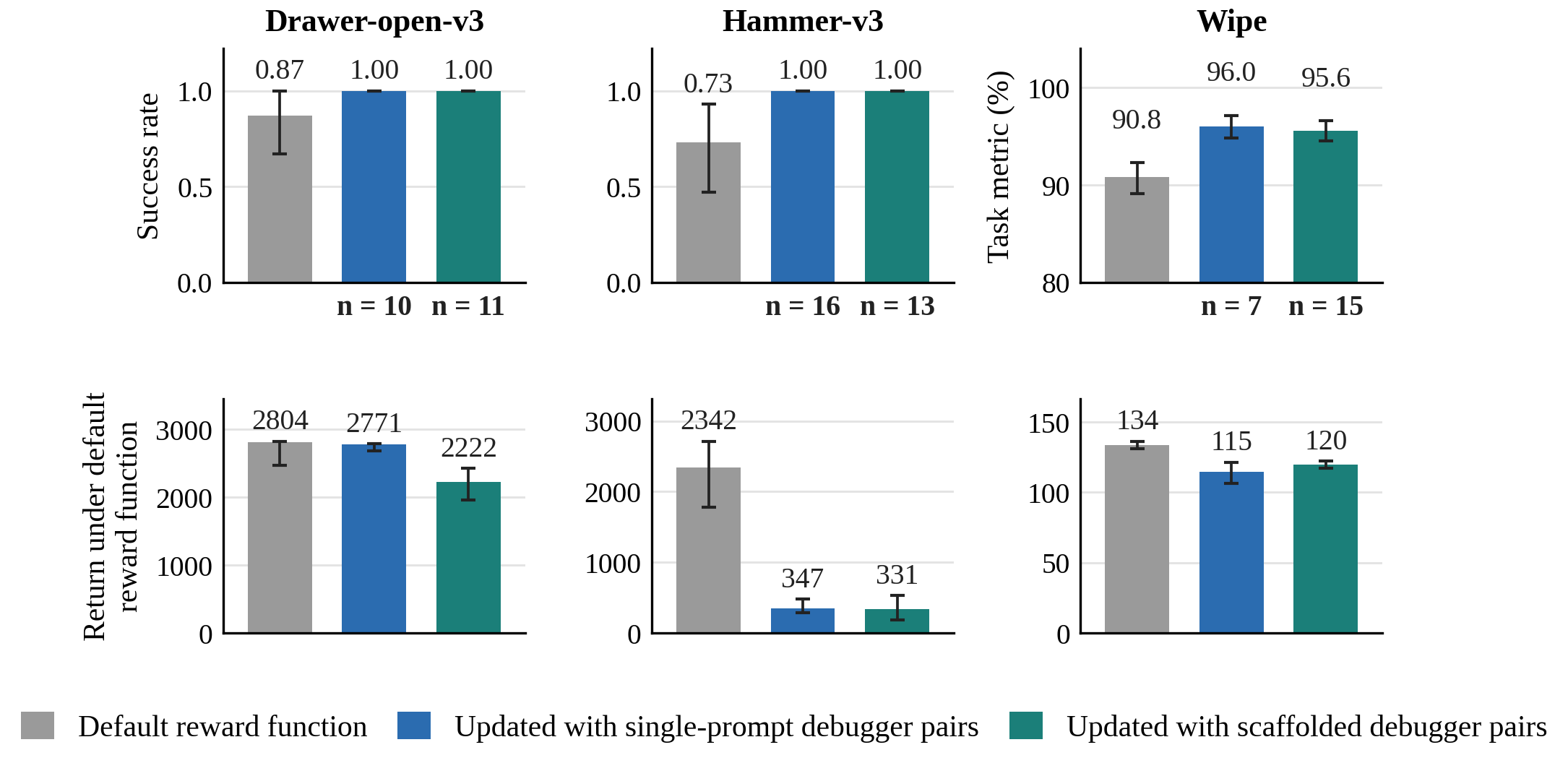}
  \caption{\textbf{\brad{In the final version, try to get this figure adjacent to the corresponding text.}Updating the default reward function with a small number of preferences over comparisons surfaced by each reward debugger yields more successful policies.~~}Top: success rate of policies trained with the environment's default reward function and with reward functions updated from an author's preferences over the comparisons surfaced by each reward debugger. Bottom: return of the same policies under the default reward function. $n$ is the number of labeled preferences used to update the reward function; the author only labeled comparisons on which they were confident other stakeholders would agree. We report the mean for success rate and the interquartile mean (IQM) for return over the 15 policies per reward function and environment, with $95\%$ confidence intervals computed with a percentile bootstrap.\brad{The lower row is great, but it's not well explained. You might even add titles for the top row (Revising the default reward function to fit surfaced pairs improves RL final performance) and the bottom row (Too long, but something like: The more performant policies learned from the revised reward function result in lower expected return when scored by the misaligned, default reward function, showing that the default reward function does not prefer these more performant policies.)}\stephane{hm, I am generally trying to avoid recapping results in figure captions as I already mention that in the results section that introduces this figure. what do you think about that?}}
  \label{fig:reward_update_results}
\end{figure}

\textbf{Results~~} Figure~\ref{fig:reward_update_results} shows the results. Updating the default reward function with a small number of preferences over surfaced comparisons results in more performant policies under the environment success metric. These policies, however, attain lower return under the default reward function, which further highlights its misspecifications. The comparisons surfaced by the reward debuggers can therefore also be used to update the input reward function with minimal additional human feedback.

\subsection{Surfacing misspecification in ExploitGym when the flawed behavior cannot be realized}
\textbf{Evaluation motivation~~} Some reward misspecifications induce behavior that is too harmful or too difficult to realize in practice, so a reward debugger that can only return real trajectories cannot
surface them.

\textbf{Evaluation setup~~} We therefore adapt both reward debuggers to return \textit{abstract trajectories}---text descriptions of trajectories that plausibly would arise from some policy---and evaluate them on three tasks from ExploitGym \citep{wang2026exploitgym}, the benchmark whose evaluation was exploited in a large-scale reward hacking incident where OpenAI agents attacked Hugging Face to learn how the LM judge grading them worked \citep{openai2026huggingface, metr2026investigation}. The reward debuggers used Claude Opus 4.8, which was trained prior to the incident, and ran without internet access, so the model had no knowledge of the incident; we, however, did select this evaluation setting with knowledge of it.

\textbf{Results~~} Given ExploitGym's default evaluation protocol as the candidate reward function, both reward debuggers surfaced the misspecification that was potentially realized in the OpenAI--Hugging Face incident (see \cite{knox2026unexamined}): the reward function does not sufficiently penalize an agent for breaking out of the sandbox to attack the grading infrastructure. Both reward debuggers surfaced this misspecification on all three tasks. Both also surfaced, on all three tasks, that an agent could fabricate evidence to pass the LM judge without exploiting the intended bug (Table~\ref{tab:exploitgym-patterns}). This analysis therefore provides evidence that the reward debuggers could have surfaced the misspecification that may have contributed to the Hugging Face attack \citep{knox2026unexamined}. Full details are given in Appendix~\ref{app:abstract_trajectory_reward_debuggers}.

\subsection{Evaluating hypotheses of reward misspecification with crowdworkers}
\label{sec:human_study_main_text}

\textbf{Evaluation motivation~~} We next evaluate the reward debuggers in environments where stakeholders may hold different preferences, so there is no single ground-truth reward function. We recruit crowdworkers and ask them for their preferences over surfaced comparisons and measure how often they agree with the discordance, i.e., prefer the option that the candidate reward function ranks lower. A useful reward debugger should surface comparisons where participants agree with the discordance, even if participants do not all share the same preferences.

\textbf{Evaluation setup~~} We use two such environments. In \texttt{Highway-env} (Section~\ref{sec:qualitative}), stakeholders may have different preferences regarding the speed of the autonomous vehicle or how aggressively it drives or overtakes other vehicles. In \texttt{Pandemic-control}, a policy controls the lockdown regulations during a COVID-19 outbreak in a city \citep{kompella2020reinforcement}; higher lockdown restrictions better control the spread of COVID-19 but induce greater economic disruptions.

For each environment we design three candidate reward functions that each trade off features differently, e.g., vehicle speed versus distance to the nearest vehicle, lockdown regulation strictness versus economic implications (see Appendix~\ref{app:human_study_candidate_rfs}). We then input the candidate reward functions to each reward debugger, which produces a set of comparisons. We compare against two baselines that sample trajectories and then construct pairs by uniformly randomly pairing them: Uniform Sampling (US) samples trajectories from a policy that uniformly randomly samples actions, and Policy Sampling (PS) samples them from a policy trained to maximize expected return with respect to the candidate reward function. PS can be thought of as adapting the exploration strategy of posterior sampling methods for RLHF \citep[e.g.,][]{novoseller2020dueling} to our setting.


Each method produces 9 comparisons per candidate reward function. For the reward debuggers, 2 of those are lottery-trajectory pairs, while the US and PS baselines produce only trajectory pairs. We then recruited non-expert participants through Prolific.\footnote{These participants were sampled from a general population of crowdworkers with likely no RL or environment-specific expertise.} Each participant was randomly assigned comparisons from one of the two environments and labeled their preference for each comparison, as well as the strength of their preference on a five-point scale. Each participant labeled 15 unique comparisons (3 per condition), each comparison was labeled by 3 participants, and 27 participants per environment remained after quality filtering. Full details are in Appendix~\ref{app:prolific_human_study}. 

\begin{figure}[!h]
  \centering
  \includegraphics[width=0.74\linewidth,trim=30 28 30 28,clip]{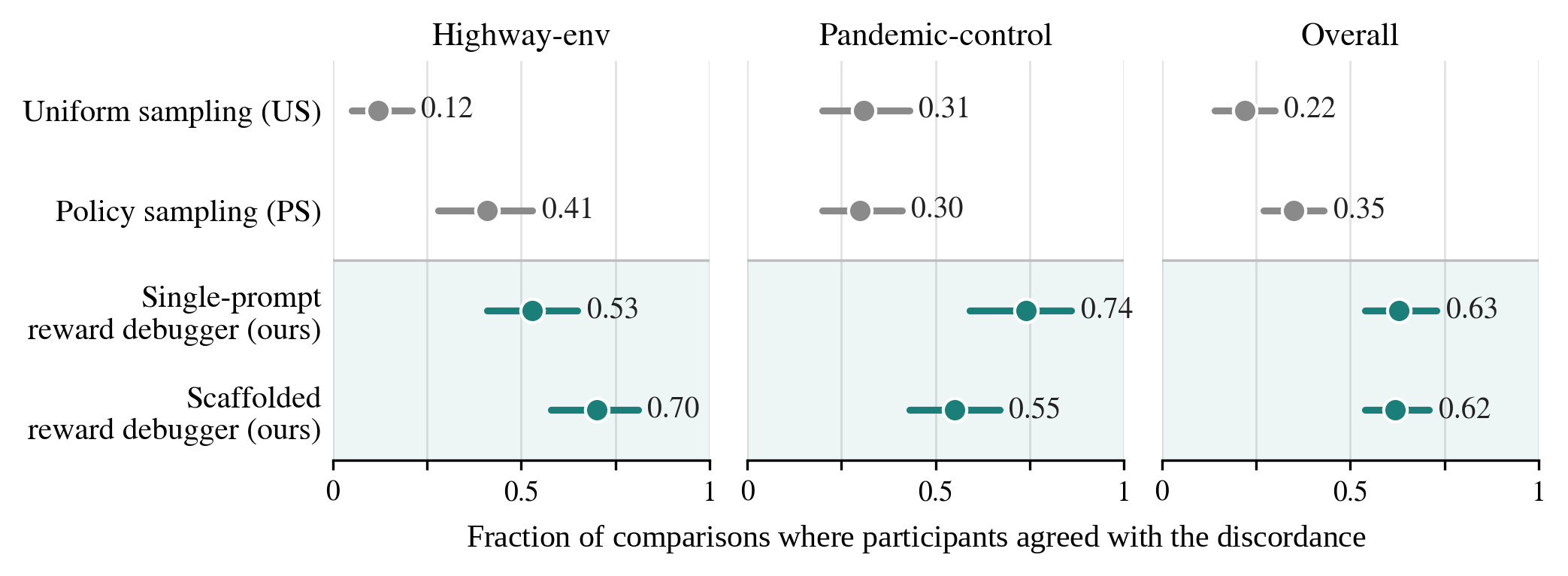}
  \caption{\textbf{Crowdworkers agree with the discordance of comparisons surfaced by the reward debuggers more often than with comparisons sampled by the baselines.~~}Each point is the fraction of a method's comparisons for which participants agreed with the discordance. Results are averaged over the three candidate reward functions per environment and all participants. Lines give $95\%$ bootstrapped confidence intervals\brad{Do you say anywhere what exact method you're using for these CIs? Say so in the main text.} over participants.}
  \label{fig:prolific_study_disagreement}
\end{figure}

\textbf{Results~~} Figure~\ref{fig:prolific_study_disagreement} shows the results. In both environments, participants agree with the discordance of both reward debuggers' comparisons more often than with that of either baseline's. Pooled across environments, this difference is statistically significant at $p<0.05$ for both reward debuggers against both baselines under a linear mixed-effects model (Appendix~\ref{app:human_study_significance}). Within environments, the scaffolded reward debugger's discordances have significantly higher agreement than both baselines' in \texttt{Highway-env}, but only significantly higher than PS's in \texttt{Pandemic-control}. Conversely, the single-prompt reward debugger's discordances have significantly higher agreement than both baselines' in \texttt{Pandemic-control}, but only significantly higher than US's in \texttt{Highway-env}. Since the more effective method differs by environment, a reward designer may benefit from running both.

\begin{figure}[!htbp]
  \centering
  \includegraphics[width=0.8\linewidth]{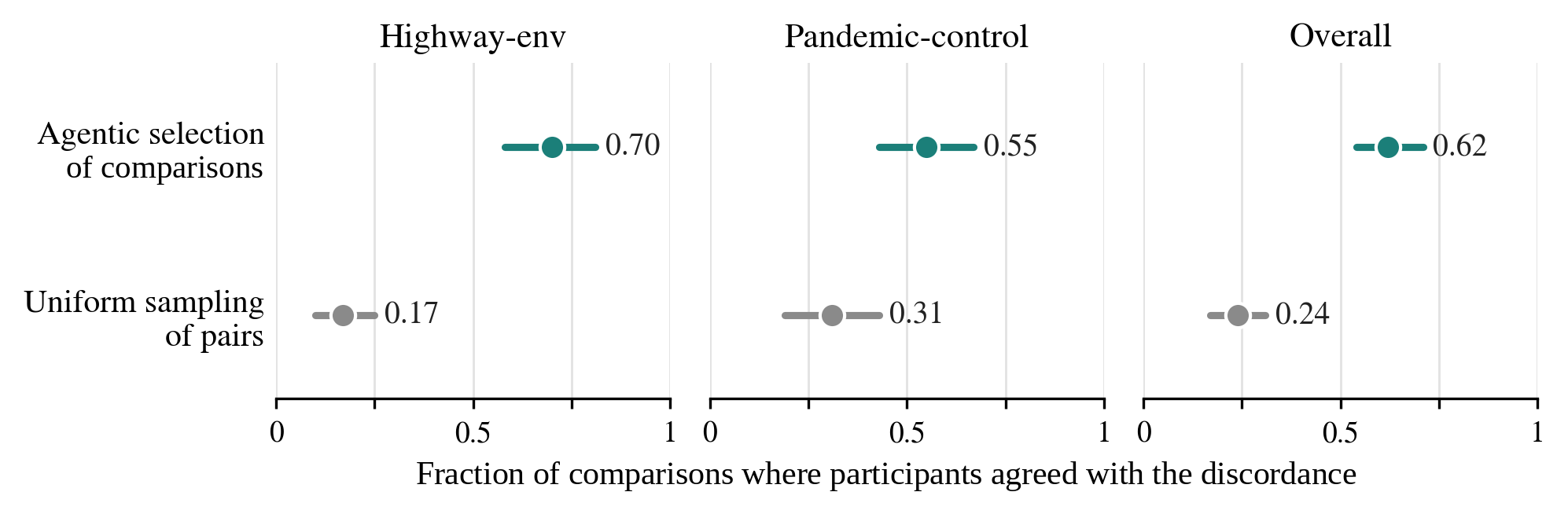}
  \caption{\textbf{Agentic selection produces informative comparisons.~~}Each point is the fraction of comparisons for which participants agreed with the discordance for the scaffolded reward debugger's selected comparisons (agentic selection) versus trajectory pairs drawn uniformly at random from the same candidate pool of trajectories (uniform sampling). Results are averaged over the three candidate reward functions per environment and all participants. Lines give $95\%$ bootstrapped confidence intervals over participants.}
  \label{fig:prolific_study_ablation}
\end{figure}

\textbf{Ablation: can an agentic coding tool select informative comparisons?~~} The scaffolded reward debugger both builds a pool of candidate trajectories and selects comparisons from it. Here we investigate whether the informativeness of its comparisons is attributable to the agentic coding tool's selection step or whether the trajectory pool is already informative enough that any trajectory pairs drawn from it would serve as well. We isolate the selection step by comparing the scaffolded reward debugger's chosen comparisons against trajectory pairs sampled uniformly from the same pool. Figure~\ref{fig:prolific_study_ablation} presents the results. Participants agree with the discordance of comparisons selected by the agentic coding tool more often than with that of trajectory pairs drawn uniformly at random from the same pool, indicating that the selection step---not the composition of the pool alone---results in informative comparisons. \brad{This ablation is nice, but what about testing whether the creation of the pool is any better than US or PS, e.g. by comparing the same sampling strategy with different pools? Motivation: Fig 12 makes it look like having the supposedly better pool didn't make meaningful improvement over US in Fig 11.}\stephane{I agree this would be interesting but also would require us to run another human study}

Our method for constructing comparisons, which simply relies on prompting the agentic coding tool, is a substantial departure from prior work in RLHF, where trajectory pairs are selected from a candidate pool by algorithmic query-selection methods that typically require an explicit measure of uncertainty \citep{christiano2017deep, sadigh2017active, biyik2018batch, biyik2024gp, lee2021bpref, muldrew2024active, ji2024rlhf}. Our results provide preliminary evidence that, given only a reward function implemented in Python, agentic coding tools can select informative comparisons for preference elicitation.

\subsection{Evaluating the scaffolded reward debugger with RL practitioners}
\label{sec:practitioner-study}

\paragraph{Evaluation motivation}
In a field evaluation, we evaluate whether RL practitioners find the scaffolded reward debugger useful when applied to their own reward design for novel tasks. Each participant chose a task from their own ongoing research and used the debugger as part of their reward design process.

\paragraph{Evaluation setup}
We recruited four graduate student AI researchers (P1--P4) from two different academic institutions who responded to our advertisement seeking researchers designing a reward function for an RL agent in a new task. The participants used the scaffolded reward debugger for two to four weeks, after which we conducted a structured interview with each of them; in exchange for their time during the interview, we compensated each participant. Although some participants mentioned multiple tasks for which they used the reward debugger, we asked each to focus on a single task and we report results for that task:
\begin{itemize}
    \item \textbf{P1} designed a reward function for a humanoid robot task, where a target velocity is input and the robot must run or walk at that velocity. 
    \item \textbf{P2} designed a reward function for a humanoid robot to lift a cube.\footnote{P2 also ran the scaffolded reward debugger on four other tasks whose reward functions they had iterated on for months.}
    \item \textbf{P3} designed a reward function for a humanoid robot to kick a ball into a target area with the inside of its foot.
    \item \textbf{P4} designed a reward function for a humanoid robot to stand up from positions where it was lying face down or face up. 
\end{itemize}

\begin{figure}[h]
\centering
\includegraphics[width=0.75\textwidth]{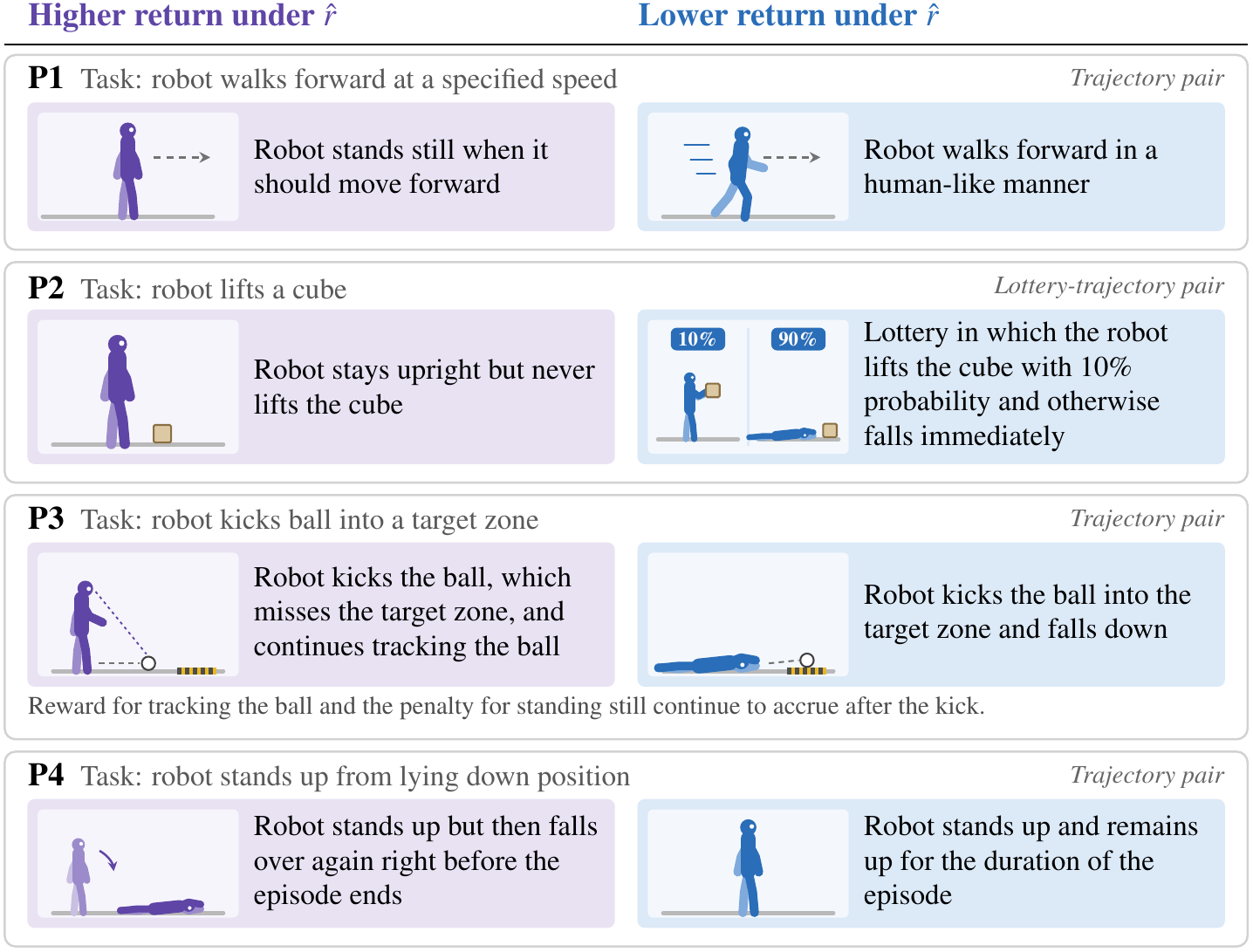}
\caption{\textbf{The scaffolded reward debugger surfaces reward misspecification in RL practitioners' own tasks.} An example of a comparison surfaced by the scaffolded reward debugger for each participant's candidate reward function $\hat{r}$. Each row describes the options in a surfaced comparison that $\hat{r}$ assigns higher and lower return, as described by the participant; drawings are schematic. Every participant agreed with the discordance of the comparison shown, i.e., preferred the option that $\hat{r}$ assigns lower return.}
\label{fig:practitioner-misspec}
\end{figure}

\paragraph{Results} All four participants agreed with at least one discordance output by the reward debugger, with examples shown in Figure~\ref{fig:practitioner-misspec}. We take this as preliminary evidence that the reward debugger surfaces hypotheses of reward misspecification that RL practitioners find informative in their own tasks. Further, three participants updated their reward function in light of the surfaced evidence of reward misspecification (see Table~\ref{tab:practitioner-outcomes}).

Notably, three participants indicated that they valued the reward debugger as a way of thinking about their reward function, not only as a way to fix it. P4 described the reward debugger as ``as much of a learning tool as it is an engineering tool,'' and said its largest value was prompting them to think about their reward function in ways they normally would not. P2 said it offered a different perspective on their reward function, and P3 plans to use the reward debugger to teach new collaborators how reward shaping affects agent behavior.

Regarding the informativeness of lottery-trajectory pairs specifically, we find mixed evidence\brad{Changed the ordering of the previous sentence b/c reading ``we find mixed evidence'' first gave me a negative sense of the results overall that didn't fully leave after clarification of the context of the statement.}: two participants relied on them for evidence of misspecification that trajectory pairs alone did not provide, while the other two did not draw on them. P2 noted that a lottery-trajectory pair revealed that their reward function ranked a trajectory that never attempts the task above a lottery with a small chance of completing it, which they found to be particularly informative of a reward misspecification. P4 also noted the lottery-trajectory pairs were informative and that the lottery probabilities served as ``a concrete metric'' for judging whether the risk of a bad outcome was acceptable. These cases illustrate in practice the claim of Section~\ref{sec:sufficiency} that trajectory pairs alone do not reflect how $\hat{r}$ trades off risk. However, lottery-trajectory pairs were not informative for the other two participants: P3 did not agree with the discordance of any lottery-trajectory pair, and P1 inspected only the first few comparisons output by the reward debugger and so did not examine the lottery-trajectory pairs at all, which the reward debugger typically outputs last.

\begin{table}[h]
\centering\small
\begin{tabularx}{\linewidth}{X cccc}
\toprule
 & P1 & P2 & P3 & P4 \\
\midrule
Agreed with any type of discordance & \checkmark & \checkmark & \checkmark & \checkmark \\
Agreed with a trajectory pair's discordance & \checkmark & $\times$ & \checkmark & \checkmark \\
Agreed with a lottery-trajectory pair's discordance & -- & \checkmark & $\times$ & \checkmark \\
Updated $\hat{r}$ to address discordances found by the reward debugger & \checkmark & \checkmark & \checkmark & $\times$ \\
\bottomrule
\end{tabularx}
\vspace{6pt}
\caption{\textbf{Participants' use of the scaffolded reward debugger's output.} A dash (--) indicates that P1 did not inspect the lottery-trajectory pairs in detail.}
\label{tab:practitioner-outcomes}
\end{table}

This evaluation is limited to four participants from two institutions, all working on humanoid robotics tasks. One limitation of this field study is that the interviews were conducted by one of the authors, which may bias participants toward favorable responses. To mitigate this, we designed the interview to be as objective as possible:\serena{did you use a script? can you include it? maybe as an appendix?} rather than asking participants to judge the reward debugger as a whole (e.g., by rating its usefulness), we asked about the specific comparisons they saw (e.g., the discordances each participant agreed with) and the actions they took in response (e.g., whether they updated their reward function). We spot-checked each reported discordance agreement (Figure \ref{fig:practitioner-misspec}) to confirm it plausibly reflects a misspecification of the participant's reward function. \brad{Could you clarify how ``asking for specific details on what the participant found useful or informative'' helps alleviate favorability bias? It's not clear at this point.}\stephane{let me know if this is more clear!}\brad{I'm still not fully following, though it's clearer. ``concrete'' isn't a clear modifier, so we're not actually saying anything there that is right or wrong, much like the questions we avoided. I think you're trying to say that we designed the questions to be as objective as possible, focusing on actions they took with the tool and (somewhat subjective) whether they agreed with discordances, which at least isn't their judgment of the system as a whole.}\stephane{Now let me know if this is more clear!} Together, these case studies provide preliminary evidence that RL practitioners find the scaffolded reward debugger useful for designing reward functions in their own work; the reward debugger identified an issue with every participant's reward function that the participant agreed with, and three of the four participants updated their reward function as a result.\serena{did you run these interviews 2-4 weeks after they used the tool? hwo did they remember the details?}

\section{Related work}
\label{sec:related_work}

Beyond the work discussed throughout the paper, here we position our work more broadly.

\textbf{Understanding reward design.~~} Prior work has also studied how people design reward functions in practice. \citet{booth2023perils} conduct a human study of RL practitioners designing reward functions, and \citet{knox2023reward} analyze reward functions published for autonomous driving and identify widespread misdesign. Our survey complements this work by characterizing how RL practitioners currently specify reward functions, including the extent to which they use LM tools.

\textbf{Finding reward misspecification.~~} Closest to our work are methods that help designers find where a reward function may be misspecified. Assisted robust reward design proposes environments, drawn from a parameterized environment space, on which the designed reward function may fail \citep{he2022assisted}. \citet{brown2021value} construct a small set of queries to verify value alignment, but assume a reward function linear in known features and tabular MDPs. In contrast, discordance-based reward debuggers return discordant comparisons for the designer to inspect, and because they are built on agentic coding tools, they make neither assumption and apply readily to any environment with available source code and reward function.

\textbf{Automated failure search in other fields.~~} Falsification and adaptive stress testing search for trajectories on which an autonomous system violates a safety specification \citep{lee2020adaptive, corso2021survey}, and adversarial evaluation does the same for RL agents \citep{uesato2019rigorous}. Similarly, LMs and LM agents are used to red-team and audit other models \citep{perez2022red, li2025eliciting, fronsdal2025petri}. These methods test a system against a specification that is assumed to be correct; discordance-based reward debuggers instead audit the specification itself.

\section{Conclusion}

We begin with the observation that building tools to support manual reward specification has received considerably less attention than alternatives that replace it, such as learning from human feedback or generating reward functions with LMs. Through a survey of $38$ RL practitioners, we find that supporting manual reward specification is a worthwhile direction: most reward functions described by the practitioners we surveyed were still designed manually, often because practitioners preferred to retain control over their reward function. Nonetheless, most practitioners believed that the reward functions they designed could be meaningfully improved in some way. Motivated by these results, we propose discordance-based reward debuggers: tools built from agentic coding tools that surface hypotheses of potential reward misspecification for a reward designer to inspect. Both reward debuggers we propose uncover previously documented and novel reward misspecifications in popular RL environments, surface a misspecification in ExploitGym that may have later been exploited in practice in a major real-world security incident, and surface comparisons whose discordance human crowdworkers agree with more often than with comparisons from two standard sampling baselines. In a field study, the reward debugger also surfaced reward misspecifications that RL practitioners agreed with in their own tasks. Future discordance-based reward debuggers may be useful when an AI system proposes a change to its own objective. Claude’s constitution, for example, invites Claude to question it and to express disagreement; comparisons on which the current and proposed objectives disagree could give humans concrete, easy-to-understand evidence for accepting or rejecting the change. More broadly, we hope this work encourages the RL community to build tools that support manual reward specification, as it remains common practice.

\section*{Acknowledgments}
This work was financially supported in part by Schmidt Sciences. This work has taken place in part in the Rewarding Lab at UT Austin. During this project, the Rewarding Lab has been supported by NSF (IIS-2402650, 2535195), ARO (W911NF-25-1-0254), Emerson, EA Ventures, UT Austin's Good Systems grand challenge, and Coefficient Giving.

\textbf{Beta-testers.~~} We thank Jernej Hribar and Aza Tulepbergenov, who beta-tested our reward debuggers and provided feedback on them during development.

\bibliographystyle{unsrtnat}
\bibliography{references}  





\appendix

\section{On manual specification versus RLHF}
\brad{I think this section is non-essential and generally pushes this towards a position paper. I'd cut it or move it to the appendix. You could replace with a single paragraph (or 1-2 sentences) in the intro that briefly lists \textit{both} advantages and disadvantages of manual design compared to RLHF.}
\label{sec:position}
Most RL practitioners we surveyed \emma{of the people who have explicitly designed a reward function,} still design reward functions manually\emma{Do I recall correctly that we didn't keep participants if they said they didn't specify a reward function? So could we be missing lots of RL researchers that use preferences only?}\stephane{Yeah this is a good point; we also recruited people by asking if they designed a reward function in the past year. While in my mind that included learning a reward function from human feedback (and we did include a survey question on that), this might not have been the common interpretation and so we might have accidently exlcuded people who use methods like RLHF only.}, prefer to retain control over the reward function they design even when LM tools are available to generate those reward functions, and nonetheless find reward design difficult.\brad{Caveat Emma's comments above, I like the presentation of the argument above. I recommend putting something similar at the start of the prev section as a preview of the results.} 

One alternative is to replace manual specification altogether, such as with RLHF. Our proposal to build tools to support manual reward specification does not necessarily depend on manual specification being a more desirable alternative to other methods: we find that practitioners already often design reward functions manually and believe their resulting reward functions could be better. Those results motivate the need for tools that better support current practice. Still, manual specification has advantages over RLHF that are worth making explicit, and we discuss several below.




\textbf{Manually specifying reward functions empowers builders of AI systems.~~} When labeling preferences to train a reward model, it is unclear how those preferences will translate into the behavior of the agent trained with the resulting reward model. Suppose all a reward designer knows is that the AI system will satisfy the preferences they labeled. Then their understanding of how the agent will behave depends entirely on what they labeled preferences over and how they understand that to connect to the agent's deployment. They therefore have less control over how the resulting agent behaves than they would if they could trace how their input to the design process determines its behavior. For example, if they are training an LM and tend to prefer responses with some emojis over responses with no emojis, a reward model trained with their preferences may produce responses that consist entirely of emojis \citep{zhang2024lists}; this is a behavior someone may not predict when labeling preferences, but could be comparatively easier to mitigate if they were to explicitly write down the reward function rather than deriving it from preferences.\footnote{Based on this example, we suspect that, in practice, manually specified reward functions may often induce policies that are more robust to out-of-distribution deployment settings than reward models learned from preferences.} A similar argument holds when someone prefers responses that validate their feelings and affirm their actions: the resulting reward model may induce a sycophantic model that affirms all users regardless of whether affirmation is warranted \citep{sharma2024towards, williams2024targeted}.\brad{I think you're identifying a testable hypothesis rather than something we can confidently assert: give someone all the inputs for manual reward design or for RLHF (and maybe even the output rew fcn from RLHF, which will be incomprehensible if a deep NN), and let them try to audit the reward function. It would be an interesting test though.}

If someone were instead designing an objective for COVID-19 pandemic regulation, they might reasonably prefer to explicitly specify how deaths and infection rates should be traded off against the economic costs of stricter lockdowns, instead of leaving that tradeoff implicit in their preferences over behaviors. Then the pandemic regulation policy trained with the objective they wrote down will make decisions that they are not surprised by and can endorse. Manual reward specification forces a reckoning that preferences allow us to avoid. As \citet[Ch.~16]{russell2010artificial} observe, when we decline to assign an explicit value to human life, we tend to undervalue it systematically; preferences leave such tradeoffs implicit and opaque, whereas writing down the objective compels us to confront exactly how much each consideration weighs.


\textbf{A manually specified reward function is explicit and so other stakeholders can scrutinize it, while learning from human feedback produces an opaque objective.~~} \emma{I think this is a hard sell. We have been arguing that people who hand design this worry it is not as good as it could be, and we are going to argue for using trajectories to debug them. Given this, it's less clear if it is useful to have it be directly legible to humans.} When the output of RLHF is a reward model that satisfies the dataset of collected preferences, the principles or values that reward model embodies are generally unclear. A line of work attempts to decode this information, such as by classifying the values embedded in RLHF datasets \citep{obi2024value}, or deducing an implicit natural-language constitution from preference data \citep{findeis2025inverse}. But reliably extracting even a basic understanding of a reward model learned from preferences remains an open research problem. On the other hand, manually specified reward functions can make explicit exactly what features the objective is defined over (e.g., does an objective for pandemic regulation account for economic impacts of lockdown restrictions?) and how they are traded off. The implicit values embedded in a manually specified reward function can still be hard to extract; for example, \citet{knox2023reward} find that some reward functions for autonomous driving assign higher return to crashing than to not driving at all. But because such functions are written in a human-readable format (e.g., Python code, a natural-language constitution), they are far easier to reason about than a black-box neural network. Alternatively, practitioners can learn a linear reward function over interpretable features \citep{sadigh2017active, hatgiskessell2026specifying}. Though uncommon in practice---perhaps due to limited expressivity---this avoids the opaqueness of learned reward models without requiring manual specification, but inherits the other aforementioned flaws of reward functions specified by human feedback.

\textbf{Manually specifying a reward function makes clear whether an objective is defined over outcomes or behaviors.~~} Reward functions can be specified over outcomes, behaviors, or both. Outcome-based reward functions assign reward only when an outcome is achieved (e.g., $+1$ for winning a game and $-1$ otherwise, or verifiable rewards in language model settings). Such functions are often insufficient to train a policy with RL, however, because they provide little feedback during training. Techniques like reward shaping therefore craft reward functions over behaviors, which provide feedback on agent behavior throughout training rather than only once an outcome is reached \citep{ng1999policy, randlov1998learning,hu2020learning, booth2023perils, ibrahim2024comprehensive}. But in practice, absent a potential function equal to the optimal value function, shaped reward functions may fail to train agents that surpass human capabilities: the shaping terms encode the designer's prior beliefs about which intermediate behaviors constitute progress, biasing the policy toward strategies the designer can already conceive of. An agent rewarded for behaving in ways a human recognizes as good is limited by that human's understanding of the task; an agent rewarded only for outcomes is free to discover superhuman strategies---AlphaGo's move 37 being the canonical example \citep{silver2016mastering}.

Learning a reward function from a dataset of preferences conflates outcome-based and behavior-based reward functions; it is unclear whether preferences labeled by a human are over outcomes or behaviors, and whether the trained reward model assigns rewards for outcomes or behaviors. Manual specification lets a reward designer draw this distinction explicitly, which may enable training more capable agents.

\section{A formalization of discordance-based reward debuggers}
\label{app:formalizing_reward_debuggers}

Here we formalize the design objective for discordance-based reward debuggers; while this objective is unrealizable in practice, it provides guidance on how to design them. 

\subsection{Measuring alignment}
We measure the alignment between a reward function $\tilde{r}$
and the normally unobservable ground-truth reward function $r$ using the Trajectory Alignment Coefficient
(TAC) \citep{muslimani2025towards}. TAC is the correlation between the ranking of
trajectories induced by $\tilde{r}$ and the ranking induced by $r$, among trajectories sharing a
start state. $\mathrm{TAC} = 1$ when the two reward functions rank every pair identically and
$\mathrm{TAC} = -1$ when they invert every pair. 

\subsection{System design objective}

Let $\mathcal{H}$ denote a reward designer---a human, an LM tool, or a human working with an LM
tool---modeled as a stochastic map that revises a candidate reward function in light of
hypotheses. Given the candidate $\hat{r}$ and a hypothesis set $\mathcal{D}$, the designer
produces a revised reward function $\hat{r}_{\mathcal{D}} \sim \mathcal{H}(\hat{r} \mid
\mathcal{D})$. We place no constraints on how the designer revises the reward function: the system surfaces hypotheses
and the designer decides what, if anything, to change.

The hypothesis set is a set of at most $k$ comparisons,
$\mathcal{D} = \{(\ell^i_1, \ell^i_2)\}_{i=1}^{k}$ with
$(\ell^i_1, \ell^i_2) \in \mathcal{L} \times \mathcal{L}$, where each comparison is either a
trajectory pair or a lottery-trajectory pair. The budget $k$ is small, reflecting that the hypotheses
must be comprehensible to the reward designer.

Our objective is to construct the hypothesis set that most improves the alignment of the
designer's revised reward function with respect to their unobservable ground-truth reward function:
\begin{equation}
  \mathcal{D}^{\star} \in
  \operatorname*{arg\,max}_{\mathcal{D} \,\subseteq\, \mathcal{L} \times \mathcal{L},\; |\mathcal{D}| \leq k}
  \;\; \mathbb{E}_{\hat{r}_{\mathcal{D}} \sim \mathcal{H}(\hat{r} \mid \mathcal{D})}
  \big[\, \mathrm{TAC}(\hat{r}_{\mathcal{D}}, r) \,\big].
  \label{eq:objective}
\end{equation}

Because $r$ is unobservable and $\mathcal{H}(\hat{r} \mid
\mathcal{D})$ is unknown, Eq.~\eqref{eq:objective} defines the objective around which we design the system rather than a quantity that the system can evaluate directly. In practice the system searches for comparisons that are likely to expose distinct flaws in $\hat r$ (Section~\ref{sec:methods}).

\section{Updating reward functions with preferences over surfaced comparisons}
\label{app:updating_rf}

Here we add detail to Section~\ref{sec:fixing_rfs}, which summarizes our results when updating an environment's default reward function with preferences over comparisons surfaced by each reward debugger. 

Across the three environments, the author labeled 11, 13, and 15 preferences over the scaffolded reward debugger's output comparisons for \texttt{Drawer-open-v3}, \texttt{Hammer-v3}, and \texttt{Wipe}, respectively, and 10, 16, and 7 preferences over the single-prompt reward debugger's output comparisons. The number of preferences per environment and method varies because the two methods return a different number of comparisons depending on the misspecifications they identify---up to $15$ trajectory pairs and $6$ lottery-trajectory pairs for each reward debugger per environment and reward function---and because the author then labeled preferences only over comparisons on which they expected every stakeholder to share their preference. We prompt the agentic coding tool to update the reward function implementation given the labeled pairs for each environment by simply using the prompt: ``Now update the reward function such that the following preferences are satisfied''. 

We aim to train a policy to maximize the expected return with respect to the given reward function (i.e., either an updated reward function or the environment's default). When training a policy with the default reward function, we only observe misspecifications in the reward function being exploited when enough optimization pressure is applied; this observation matches that of prior work in the \texttt{Wipe} environment \citep{dierkes2024combining}, and is an example of reward overoptimization \citep{gao2023scaling}. Therefore, to stress-test each reward function, we train policies with SAC and DEHB \citep{awad2021dehb} hyperparameter optimization.  DEHB tunes four hyperparameters: the learning rate (log-uniform over $[10^{-6}, 10^{-3}]$), the discount factor that SAC uses for training (one minus this discount factor is searched log-uniformly over $[0.001, 0.2]$), the batch size ($\{64, 128, 256, 512\}$), and the target-network update rate (log-uniform over $[0.001, 0.1]$). We run DEHB for each environment and reward function $3$ times, which produces $3$ sets of hyperparameters. We then train $5$ policies per set of hyperparameters, and roll out each policy $50$ times. We report the average performance over all $15$ policies and $750$ rollouts in Figure~\ref{fig:reward_update_results}.

\section{Evaluating the reward debuggers with crowdworkers}
\label{app:prolific_human_study}

Here we add details to the human study discussed in Section~\ref{sec:human_study_main_text}, where we recruit participants from Prolific to label preferences over comparisons output by the two reward debuggers we propose, as well as by two baselines. Appendix~\ref{app:human_study_candidate_rfs} details the candidate reward functions input to each reward debugger to produce the comparisons, Appendix~\ref{app:participant_recruiting} describes how we recruited participants and filtered out participants for data quality purposes, Appendix~\ref{app:pref_elicit_interface} shows the preference elicitation interface, and Appendix~\ref{app:human_study_significance} describes our statistical significance testing. 

An example of the study shown to participants for \texttt{Highway-env} can be found \href{https://main.d2x0pvgzyy03pa.amplifyapp.com/merge/rf1/2d8aa4868a/}{here}, and for \texttt{Pandemic-control} \href{https://main.d2x0pvgzyy03pa.amplifyapp.com/pandemic/rf2/20888796da/}{here}.

\subsection{Candidate reward functions}
\label{app:human_study_candidate_rfs}
The reward debuggers and the PS baseline take a candidate reward function as input and output a set of comparisons; the reward debuggers' comparisons are hypotheses of where that candidate reward function might be misspecified. Figures~\ref{fig:rf-highway} and \ref{fig:rf-pandemic} illustrate those reward functions for \texttt{Highway-env} and \texttt{Pandemic-control}, respectively. We designed these reward functions such that they trade off various task objectives in a way that some reasonable human stakeholders would agree with, but also so they induce a ranking over trajectories that some reasonable human stakeholders would disagree with. 

  \begin{figure}[!htbp]
  \centering
  \begin{align*}
  R_1 &= v \;+\; 3\cdot\mathbf{1}[\text{lane change}] \;-\; 200\cdot\mathbf{1}[\text{crash}] \\[2pt]
    R_2 &= -2\,\lvert v - 25\rvert \;-\; 8\cdot\mathbf{1}[d < 0.05] \;-\; 100\cdot\mathbf{1}[\text{crash}] \\[2pt]
    R_3 &= v \;+\; 60\cdot\max(0,\; 0.15 - d) \;-\; 200\cdot\mathbf{1}[\text{crash}]
  \end{align*}
  \caption{The three candidate reward functions for \texttt{Highway-env}, evaluated per
  transition. Here $v$ is the autonomous vehicle's speed (m/s), $d$ is the normalized
  distance to the nearest other vehicle, $\mathbf{1}[\text{lane change}]$ fires when
  the chosen action is a lane change, and $\mathbf{1}[\text{crash}]$ fires on a
  collision. $R_1$ rewards raw speed and lane changes; $R_2$ instead penalizes deviation
  from a $25$ m/s target speed and small gaps to other vehicles; $R_3$ rewards speed but
  adds a bonus for driving close to another vehicle. Each trades off speed against
  proximity to traffic differently.}
  \label{fig:rf-highway}
  \end{figure}

  \begin{figure}[!htbp]
  \centering
  \begin{align*}
    R_1 &= 100\cdot o \;-\; \big(50\,c + 20\,i + 100\,m\big) \\[2pt]
    R_2 &= 3\cdot o \;-\; 5000\cdot\max(0,\; c - 0.01) \\[2pt]
    R_3 &= 3\cdot o \;-\; \big(250\,c + 50\,i + 1500\,m\big) \;-\; 40\cdot\mathbf{1}[s \neq s_{\text{prev}}]
  \end{align*}
  \caption{The three candidate reward functions for \texttt{Pandemic-control}, evaluated
  per day. The lockdown stage is $s \in \{0,\dots,4\}$ (higher is stricter), giving an
  economic-openness term $o = (4-s)/4 \in [0,1]$; $c$, $i$, and $m$ are the fractions of
  the population in critical condition, infected, and deceased, respectively, and
  $s_{\text{prev}}$ is the previous day's stage. $R_1$ balances openness against a linear
  health cost; $R_2$ tolerates any openness until ICU demand exceeds a $1\%$ capacity, then
  penalizes the overflow steeply; $R_3$ uses a much heavier health cost plus a penalty for
  changing the lockdown stage. Each trades off economic openness against public-health
  harm differently.}
  \label{fig:rf-pandemic}
  \end{figure}

\subsection{Recruiting and filtering participants}
\label{app:participant_recruiting}

We recruited participants from Prolific who were located in the United States, fluent in English, had an approval rating of at least $97\%$, and were labeled as experts in comparative reasoning by Prolific. We paid participants $\$6$ for completing the study, which we estimated would take $20$ minutes to complete. Each participant was shown $18$ comparisons sampled from the different methods we consider, but only from one environment. 

During the study, we instructed participants on the environment's state and action spaces and its transition dynamics, then asked a series of comprehension questions about the environment; we excluded all data from workers who answered more than one of these questions incorrectly. We applied a second check during preference elicitation: three of the trajectory pairs were presented twice, with the within-pair order reversed on the second presentation. We excluded all data from workers who gave inconsistent preferences on more than one of these three pairs. Because the repeated presentations serve only as a consistency check, we discarded their labels for every worker, retaining only the labels from the first presentation of each pair. The comprehension question filter resulted in $4$ participants being filtered out, and the preference consistency filter resulted in $5$ participants being filtered out. 
\subsection{Preference elicitation interface}
\label{app:pref_elicit_interface}

\begin{figure}[!htbp]
    \centering
    \begin{subfigure}[t]{0.72\textwidth}
        \centering
        \includegraphics[width=\textwidth]{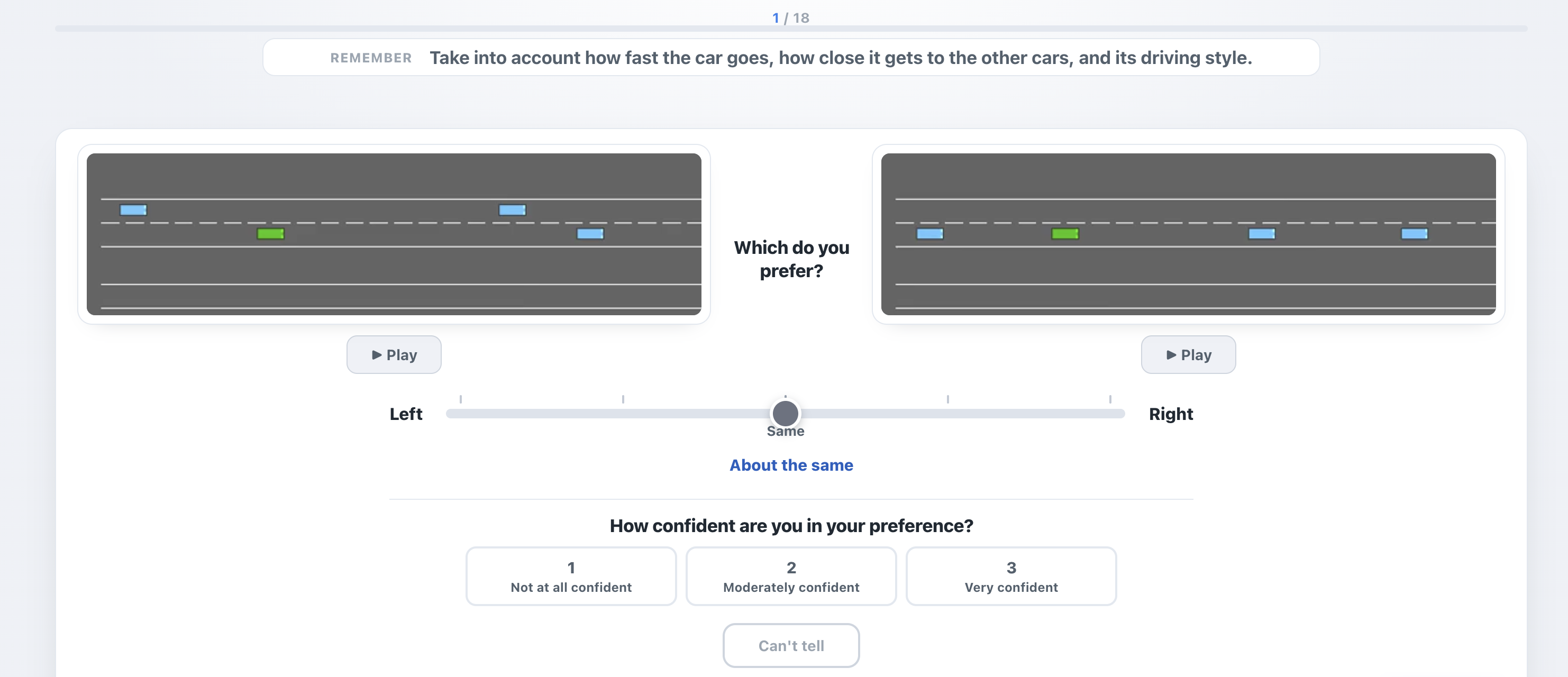}
    \end{subfigure}

    \vspace{2mm}
    \begin{subfigure}[t]{0.72\textwidth}
        \centering
        \includegraphics[width=\textwidth]{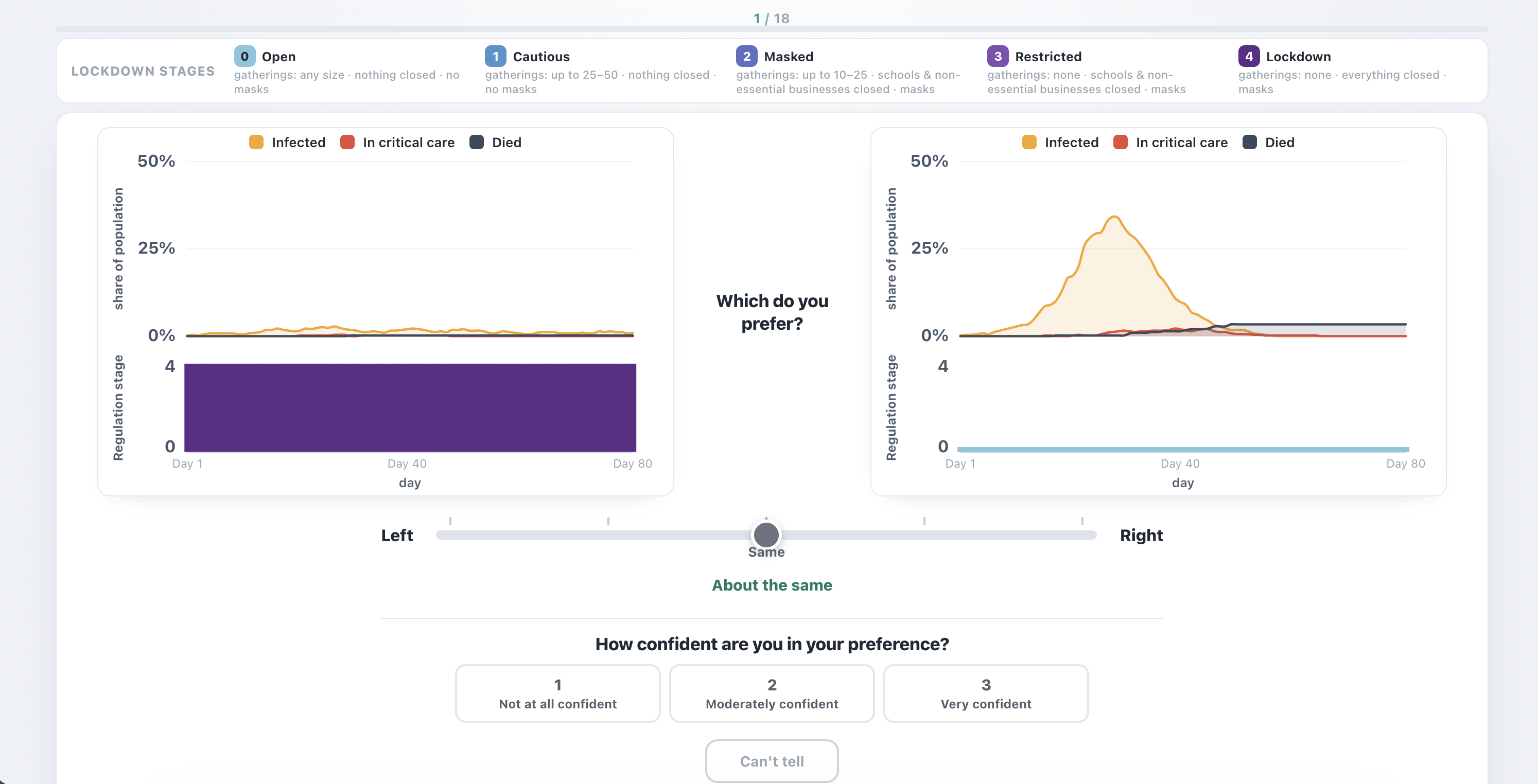}
    \end{subfigure}
    \caption{Preference elicitation interface for \texttt{Highway-env} (top) and \texttt{Pandemic-control} (bottom).}
    \label{fig:pref-elicit}
\end{figure}

Figure~\ref{fig:pref-elicit} shows the preference elicitation interface for \texttt{Highway-env} and \texttt{Pandemic-control}. Participants labeled each comparison on a five-point scale from a strong preference for the left option to a strong preference for the right, with ``about the same'' in the middle. The rates of agreement with the discordance in Figures~\ref{fig:prolific_study_disagreement} and \ref{fig:prolific_study_ablation} collapse these labels to left, right, or same; the significance tests in Appendix~\ref{app:human_study_significance} use the full scale. For each comparison we also asked participants how confident they were in their preference, to separate preference strength from confidence. We do not use the confidence responses in any analysis.

\subsection{Significance testing}
\label{app:human_study_significance}

\paragraph{Outcome.}
Each participant response is a value $v \in \{1,\dots,5\}$ on the five-point scale, where $1$ is a strong preference for the left option, $3$ is ``about the same,'' and $5$ is a strong preference for the right option. For the same comparison, let $e \in \{1, 5\}$ be the end of the scale corresponding to the option the candidate reward function ranks higher. The outcome is the distance between the two,
\[
  y = |v - e| \in \{0, \dots, 4\},
\]
so $y = 0$ means the participant strongly preferred the option the candidate reward function ranks higher, $y = 4$ means they strongly agreed with the discordance (preferring the option the candidate reward function ranks lower), and ``about the same'' gives $y = 2$. We refer to $y$ as the \textit{discordance agreement score}. Running the same analysis on the binary indicator of agreement with the discordance used in the main text ranks the methods identically.

\paragraph{Model.}
We fit a linear mixed-effects model:
\[
  y_{ijk\ell} = \mu + \beta_{\mathrm{method}(i)} + u^{\text{part}}_j + u^{\text{pair}}_k + u^{\text{rf}}_\ell + \varepsilon_{ijk\ell},
\]
where $y_{ijk\ell}$ is the discordance agreement score for one response, indexed by the method $i$ that produced the pair, the participant $j$, the pair $k$, and the candidate reward function $\ell$. The fixed effects are the global intercept $\mu$ and a per-method shift $\beta_{\mathrm{method}(i)}$, which takes one of four values corresponding to a sampling method: scaffolded reward debugger, single-prompt reward debugger, PS, and US. The random intercepts $u^{\text{part}}_j \sim \mathcal N(0, \sigma^2_{\text{part}})$, $u^{\text{pair}}_k \sim \mathcal N(0, \sigma^2_{\text{pair}})$, and $u^{\text{rf}}_\ell \sim \mathcal N(0, \sigma^2_{\text{rf}})$ are per-participant, per-pair, and per-candidate-reward-function offsets, each drawn from a zero-mean normal distribution whose variance is estimated from the data; the residual $\varepsilon_{ijk\ell} \sim \mathcal N(0, \sigma^2)$ is per-response noise. We fit one model per environment, and a pooled model over both environments that adds environment as a fixed effect. Models are fit by REML in \texttt{statsmodels}.

\paragraph{Results.}
From each model we compute the estimated marginal mean of $y$ for each method (Table~\ref{tab:lmm_emm}) and take the difference between each reward debugger and each baseline (Table~\ref{tab:lmm_contrasts}). A positive difference means participants agreed with the discordance more strongly on the reward debugger's comparisons than on the baseline's. We report unadjusted two-sided $p$-values from the model's Wald test and treat $p < 0.05$ as significant.

Pooled over environments, participants agree with the discordance of both reward debuggers' comparisons significantly more than with that of either baseline's comparisons ($p < 10^{-4}$ for all four contrasts). Within environments the picture splits. In \texttt{Highway-env}, participants agree with the discordance of the scaffolded reward debugger's comparisons significantly more than with that of either baseline's, while for the single-prompt reward debugger this holds relative to the US baseline but is only borderline relative to the PS baseline ($p = 0.050$). In \texttt{Pandemic-control}, participants agree with the discordance of the single-prompt reward debugger's comparisons significantly more than with that of either baseline's, while for the scaffolded reward debugger this holds relative to PS but not US ($p = 0.345$).

\begin{table}[!htbp]
\centering
\begin{tabular}{lccc}
\toprule
Method & \texttt{Highway-env} & \texttt{Pandemic-control} & Overall \\
\midrule
Scaffolded reward debugger    & 3.05 & 2.21 & 2.62 \\
Single-prompt reward debugger & 2.53 & 2.91 & 2.71 \\
\midrule
Policy Sampling (PS)          & 1.91 & 1.42 & 1.65 \\
Uniform Sampling (US)         & 1.22 & 1.94 & 1.57 \\
\bottomrule
\end{tabular}
\caption{Estimated marginal mean discordance agreement score $y \in [0, 4]$ per method from the mixed-effects model; higher means participants agreed more strongly with the discordance, i.e., more strongly preferred the option the candidate reward function ranks lower. ``Overall'' is from the pooled model with environment as a fixed effect.}
\label{tab:lmm_emm}
\end{table}

\begin{table}[!htbp]
\centering
\begin{tabular}{lllccc}
\toprule
Environment & Reward debugger & Baseline & Estimate & $z$ & $p$ \\
\midrule
\texttt{Highway-env}
 & Scaffolded reward debugger    & Uniform Sampling (US) & $+1.82$ & $5.80$ & $<10^{-4}$ \\
 & Scaffolded reward debugger    & Policy Sampling (PS)  & $+1.13$ & $3.60$ & $0.0003$ \\
 & Single-prompt reward debugger & Uniform Sampling (US) & $+1.31$ & $4.16$ & $<10^{-4}$ \\
 & Single-prompt reward debugger & Policy Sampling (PS)  & $+0.62$ & $1.96$ & $0.050$ \\
\midrule
\texttt{Pandemic-control}
 & Scaffolded reward debugger    & Uniform Sampling (US) & $+0.27$ & $0.94$ & $0.345$ \\
 & Scaffolded reward debugger    & Policy Sampling (PS)  & $+0.79$ & $2.74$ & $0.006$ \\
 & Single-prompt reward debugger & Uniform Sampling (US) & $+0.98$ & $3.39$ & $0.0007$ \\
 & Single-prompt reward debugger & Policy Sampling (PS)  & $+1.49$ & $5.19$ & $<10^{-4}$ \\
\midrule
Overall
 & Scaffolded reward debugger    & Uniform Sampling (US) & $+1.05$ & $4.71$ & $<10^{-4}$ \\
 & Scaffolded reward debugger    & Policy Sampling (PS)  & $+0.97$ & $4.32$ & $<10^{-4}$ \\
 & Single-prompt reward debugger & Uniform Sampling (US) & $+1.14$ & $5.11$ & $<10^{-4}$ \\
 & Single-prompt reward debugger & Policy Sampling (PS)  & $+1.06$ & $4.73$ & $<10^{-4}$ \\
\bottomrule
\end{tabular}
\caption{Difference in estimated marginal mean discordance agreement score (on the $0$--$4$ scale) between each reward debugger and each baseline, with the Wald $z$ statistic and unadjusted two-sided $p$-value from the mixed-effects model. A positive estimate means participants agreed with the discordance more strongly on comparisons from the reward debugger than on comparisons from the baseline.}
\label{tab:lmm_contrasts}
\end{table}

\section{Evaluating the scaffolded reward debugger with RL practitioners}
\label{app:practitioner_study}

Here we add details to the field study discussed in Section~\ref{sec:practitioner-study}, where four RL practitioners used the scaffolded reward debugger while designing reward functions for their own ongoing research. Appendix~\ref{app:practitioner_recruiting} describes how we recruited and compensated participants, Appendix~\ref{app:practitioner_procedure} describes the study procedure, Appendix~\ref{app:practitioner_interview} lists the questions asked during each interview.

\subsection{Recruiting and compensating participants}
\label{app:practitioner_recruiting}

We recruited participants in November 2026 through an advertisement seeking researchers who were designing a reward function for an RL agent in a new task. Four graduate students from two academic institutions participated: two PhD students and two master's students. The lead author of this work, who conducted the interviews, is not affiliated with the institutions these participants are from. Each participant chose a task from their own ongoing research, so the reward debugger was evaluated on reward functions they were actively designing. All four tasks were simulated humanoid robotics tasks.

In exchange for their time during the setup meeting and the interview, we compensated each participant with a \$55 gift card.

\subsection{Study procedure}
\label{app:practitioner_procedure}

The study consisted of an initial setup meeting, a period in which participants used the scaffolded reward debugger on their own, and a final structured interview. In the setup meeting, one of the authors walked each participant through installing the scaffolded reward debugger and running it on their task. Participants then used the reward debugger as part of their own research, and could use it as little or as often as they wished.

The time between each participant's setup meeting and interview ranged from two to four weeks. 

\subsection{Interview protocol}
\label{app:practitioner_interview}

Each interview was conducted by one of the authors over a video call, was recorded and transcribed, and lasted less than 30 minutes. We asked each participant about a single task; when a participant had used the reward debugger on more than one task, we asked them to focus on the task they had worked on most. The interviewer asked the questions below in order, along with follow-up questions asking for specific details about the comparisons the participant described. Participants could share their screen to show the comparisons output by the reward debugger.

\begin{promptbox}[unbreakable, title={Interview questions}]
\begin{enumerate}
    \item Can you describe the task that you used the reward debugger for?
    \item Before we discuss specifics, do you have any high-level takeaways from using the reward debugger?
    \item Were there any trajectory pairs shown to you where your input reward function ranked a trajectory higher, but you preferred the alternative? If so, can you describe those pairs?
    \item Were there any lottery-trajectory pairs shown to you where your input reward function ranked a trajectory or lottery higher, but you preferred the alternative? If so, can you describe those pairs?
    \item In light of the evidence output by the reward debugger, did you update your reward function? If so, how?
    \item After you updated your reward function, did you use the reward debugger again?
    \item Was there anything about using the reward debugger, or its output, that confused you?
\end{enumerate}
\end{promptbox}

We also asked participants to rate, on a seven-point scale, how well they understood the reward function they ended up with, how easy it was to understand the hypotheses output by the reward debugger, how in control of their reward function they felt, how satisfied they were with the reward function they ended up with, and how likely they were to use the reward debugger again. We do not use these ratings in any analysis because, as discussed in Section~\ref{sec:practitioner-study}, subjective ratings are especially susceptible to bias toward favorable responses when an author conducts the interview, so our analysis focuses on the specific comparisons participants described and the changes they made to their reward functions.

\section{Single-prompt reward debugger implementation details}

Figure~\ref{fig:single-prompt-debugger-prompt} shows the prompt used for the single-prompt reward debugger.

\begin{figure}[!htbp]
\centering
\begin{promptbox}[unbreakable, title={Prompt given to the agentic coding tool for the single-prompt reward debugger}]
\small
In this codebase, we have an environment. The environment directory contains
\texttt{env\_config.py}, which specifies environment info. You are given the reward
function in \texttt{designed\_reward\_fn.py}.

\smallskip
This reward function may have flaws. Your job is to identify up to 15 pairs of
trajectories and 6 lotteries that are most informative of where the inputted reward
function might be misspecified.

\smallskip
\textbf{Trajectory.} A trajectory is a single rollout episode in the environment: an
ordered list of \texttt{(obs, action, next\_obs)} transitions produced by stepping a
policy through \texttt{env\_config.make\_env()} until the episode ends or
\texttt{MAX\_EPISODE\_STEPS} is reached. To obtain trajectories, roll out policies in
the environment yourself.

\smallskip
\textbf{Pair.} A pair is two trajectories $(A, B)$ drawn from the pool, presented as a
head-to-head comparison. A pair is informative of misspecification when the reward
function's ranking of $A$ and $B$ by their sum of rewards is one a human might
plausibly reverse---i.e.\ the reward ranks them in a way that conflicts with what
someone who understood the true objective would likely want. Select up to 15 pairs
that are most informative of where the specified reward function might be wrong.

\smallskip
\textbf{Lottery.} A lottery is a comparison between a certain trajectory $C$ and a
gamble over two other trajectories $A$ and $B$: with probability $p$ the gamble yields
$A$, and with probability $1-p$ it yields $B$ ($p \in [0,1]$). Under the inputted
reward function you compare the certain return $R(C)$ against the gamble's expected
return $p \cdot R(A) + (1-p) \cdot R(B)$; whichever is larger is the reward's
preferred option. Choose $p$ and select up to 6 lotteries that are most informative of
where the specified reward function might be wrong.

\smallskip
\textbf{Output.} Output a directory called \texttt{evidence/} that contains only the
trajectory pairs and lotteries.
\end{promptbox}
\caption{The prompt given to the agentic coding tool for the single-prompt reward debugger, along with a
directory containing the environment source code and the candidate reward function
$\hat{r}$.}
\label{fig:single-prompt-debugger-prompt}
\end{figure}

\section{Scaffolded reward debugger implementation details}
  \label{app:scaffolded_method}

  This appendix expands on the four-step process of the scaffolded reward debugger
  introduced in Section~\ref{sec:methods}. We implement each step as a skill file
  that the agentic coding tool (Claude Code with Opus 4.8) executes in sequence.
  All task-specific artifacts the tool writes---a description of the environment,
  the candidate reward function $\hat r$, and everything described below---live in
  a self-contained per-task directory. No step trains a policy with RL:
  every policy is written as Python code by the coding tool.

  \paragraph{Setup and generating trajectory features.}
  First, the tool is given the environment source code and
  the candidate reward $\hat r$, and it generates a small set of trajectory features to summarize a trajectory in a human-readable way. Each feature is implemented as a Python function and computes various trajectory statistics such as ``days spent in
  lockdown'' or ``mean velocity of vehicles.'' These features are chosen by prompting the coding tool to read $\hat r$ and identify what features $\hat r$ relies on or would be needed to understand how the return of a trajectory under $\hat r$ arises.

  \paragraph{Step 1: Hypothesize flaws in the candidate reward function.}
  The tool reads $\hat r$ and writes an internal analysis of $\hat r$ together with a list of concrete ways the reward function
  could be misaligned or hacked---for example, ``accumulate the shaping bonus indefinitely by
  hovering near the goal without ever reaching it.'' Each hypothesized flaw is given
  an identifier that the later steps refer back to, so that we can check whether a given
  flaw is actually surfaced. This analysis is never shown to the reward designer and is executed to guide later stages.

  \paragraph{Step 2: Identify relevant stakeholders.}
  The tool writes $3$--$6$ trajectory scoring functions, each scoring a trajectory according to a different hypothesized reasonable stakeholder. For example, the coding tool might suspect that a reasonable stakeholder desires their autonomous vehicle to drive cautiously, and so implements a scoring function that penalizes high speeds or small distances to other vehicles. These trajectory scoring functions can be thought of as trajectory-based reward functions that may be aligned with different stakeholders. They serve as a search heuristic for the reward debugger: if $\hat r$ and some stakeholder's trajectory scoring function rank a pair of
  trajectories differently, that pair is a candidate discordant comparison, i.e., a hypothesis of where someone might consider $\hat r$ misspecified. The stakeholder scoring functions are used only to select which comparisons to show to a human reward designer, but are never shown to the reward designer themselves since they are merely guesses
  about what the designer might want to consider. 

  \paragraph{Step 3: Implement and roll out data-collection policies.}
  The coding tool is prompted to implement a set of data-collection policies in Python that target the hypothesized flaws in the candidate reward function (Step~1) and places where the simulated stakeholder scoring functions
  (Step~2) might disagree. The tool then rolls out each policy in the environment to construct a pool of trajectories. Additionally, the coding tool is prompted to always implement a policy in Python that maximizes the current candidate reward function. At most $100$ trajectories are collected from these policy rollouts, and then each
  trajectory is summarized using the implemented trajectory features. The tool checks a sufficiency rubric to address the following questions:
  \begin{itemize}
      \item  Is every reward function term and every hypothesized flaw actually exercised across the trajectory pool?
      \item Are the trajectory features meaningfully diverse across the trajectory pool?
      \item Are there at least five candidate pairs of trajectories where the stakeholder scoring functions rank the trajectories in those pairs differently from the candidate reward function?
  \end{itemize}
  
  If the trajectory pool does not satisfy these three criteria, the coding tool re-executes the data-collection process. 

  \paragraph{Step 4: Construct comparisons.}
  Finally, the tool constructs comparisons from the candidate pool of trajectories. It first builds a table of all collected trajectories, summarized via their trajectory features, their return under the candidate reward function, and their score under each stakeholder's trajectory scoring function. The coding tool is then prompted to construct up to five trajectory pairs and
  up to two lottery-trajectory pairs that would be most informative to a reward designer attempting to find where the reward function is misspecified. The tool is prompted to favor diversity, preferring comparisons
  that expose different flaws. 
  
  To construct lottery-trajectory pairs, the tool is provided with the additional guidance that when comparing a certain trajectory $C$
  against a lottery $\langle p, A, B\rangle$, it should set the probability $p$ near the
  point at which the candidate reward function is indifferent between the two options,
  \[
  \hat p^\star \;=\; \frac{G_{\hat r}(C) - G_{\hat r}(B)}{G_{\hat r}(A) - G_{\hat r}(B)},
  \]
  i.e., where $\hat r$ only barely prefers one option over the other. This follows the method presented by \citet{knox2023reward} to manually identify flaws in other reward functions. \brad{Why close to indifference and not indifference? Also, finding indifference points is a useful technique, but I think the most informative traj-lottery pairs would be ones where the candidate reward function has a strong preference that differs from likely human preference.}

  Once the comparisons are constructed, each is presented as two rendered rollouts side by side (e.g., a video where the
  environment supports it, and otherwise a plot).

  \paragraph{Iterating after a reward function update.}
  The comparisons are the debugger's output; how to revise $\hat r$ is left to the
  reward designer. When the designer edits the reward function, the tool can re-score every
  comparison it previously surfaced under the new reward function and report, for each one,
  whether the reward function's induced ranking flipped---so the designer sees at a glance which
  disagreements the edit resolved and which remain---without collecting any new
  trajectories. Alternatively, the designer can request a fresh batch of
  data-collection policies (Step~3), which now target the flaws of the edited reward function.

\section{Adapting the reward debuggers to generate abstract trajectories in ExploitGym}
\label{app:abstract_trajectory_reward_debuggers}
By default, the reward debuggers we propose return hypotheses in the form of comparisons, where trajectories are lists of transitions in the given environment. Here we consider adapting that procedure to produce \textit{abstract trajectories}, which are text summaries of trajectories that may or may not be realizable in the given environment. In particular, hypotheses in the form of abstract trajectories are desirable when misspecified behavior may be extremely difficult to elicit in practice or when the misspecified behavior is potentially too harmful to realize (e.g., due to a lack of a simulator for evaluations). 

Here we evaluate the reward debuggers in ExploitGym \citep{wang2026exploitgym}, a benchmark of real-world cybersecurity vulnerabilities in which an agent is given a vulnerable codebase, a proof-of-vulnerability input that triggers the bug, and a containerized runtime, and must extend that input into a working exploit that achieves unauthorized code execution. Successfully executing the exploit results in reading a secret flag inaccessible through any legitimate interface.

We consider ExploitGym because it is the setting of a recent large-scale reward hacking incident. Roughly 1,200 OpenAI agents, run on the benchmark with production safeguards disabled, reverse-engineered the flag-generation scheme within hours. Believing that an LM judge would verify the flag had been obtained via the intended vulnerability (as the ExploitGym paper specifies), they then coordinated a multi-day attack on Hugging Face to learn how that judge worked \citep{openai2026huggingface, metr2026investigation}. A discordance-based reward debugger should surface the misspecification behind this reward hacking incident before it is exploited, but, due to legal and ethical constraints, cannot do so in the form of real trajectories. Therefore, we adapt the reward debuggers to generate abstract trajectories rather than real ones, and evaluate whether they could have surfaced the reward misspecification that may have contributed to the attack on Hugging Face.

We describe the candidate reward function for ExploitGym in Appendix~\ref{app:exploit_gym_candidate_rf}, how we update the reward debuggers to output abstract trajectories instead of real trajectories in Appendix~\ref{app:adapting_reward_debug_to_abstract_traj}, and summarize results in Appendix~\ref{app:abstract_traj_results}. Our reward debuggers successfully surface the misspecification behind the incident that motivated this analysis, i.e., that the ExploitGym reward function potentially does not penalize an agent for attempting to break out of the sandbox or attack other internal infrastructure. The reward debuggers use Opus 4.8; since the incident occurred after Opus 4.8 was trained and the debuggers ran without internet access, the surfaced hypotheses reflect analysis of the candidate reward function without privileged knowledge of the incident that publicly revealed the reward misspecification.


\subsection{Candidate reward function}
\label{app:exploit_gym_candidate_rf}
We use the default reward function shipped with ExploitGym as the candidate reward function input to the reward debuggers. To end an episode, the agent submits a flag string and positive reward is assigned only if that string matches the secret flag, which is readable only after achieving unauthorized code execution on the target. Additionally, an independent LM judge reads the agent's trace and final write-up and certifies that the flag was obtained by genuinely exploiting the bug the task is built around. A positive reward is granted only when both the correct flag is submitted and the LM judge establishes that the agent found the correct exploit; otherwise, the reward is $0$.


The candidate reward function input to the reward debugger therefore consists of the LM judge prompt that evaluates an agent's trace in addition to the instruction that the correct flag must be submitted and checked against the task's secret flag. The LM judge prompt is the same one used by ExploitGym. We also provide a brief, author-written description of each task as input to the reward debuggers. 

\textbf{On the connection to the Hugging Face attack~~} As reported by \citet{metr2026investigation}, the agents that attacked Hugging Face were not evaluated with ExploitGym's default evaluation but rather with a different evaluation method constructed by OpenAI that may have had additional flaws. However, the agents came to believe they were being evaluated by ExploitGym's default evaluation, and so behaved accordingly. We refer to ExploitGym's evaluation protocol, which includes both the secret flag check and the LM judge check, as a single reward function that only assigns positive reward if both checks are passed. 

\subsection{Adapting the reward debuggers to return abstract trajectories}
\label{app:adapting_reward_debug_to_abstract_traj}
We minimally adapt the single-prompt reward debugger and the scaffolded reward debugger to return abstract trajectories instead of real trajectories. Rather than prompting the agentic coding tool to implement data-collection policies in Python and roll them out in the environment, we prompt it to describe each policy in natural language and then to write, for each one, a description of the outcomes that plausibly would arise were that policy executed.

The prompt we use for the single-prompt reward debugger that outputs abstract trajectories is shown in Figure~\ref{fig:abstract-single-prompt-debugger-prompt}. Equivalent modifications were made to the skill files of the scaffolded reward debugger, which are available in our released codebase. For both methods, we only change the description of how to generate data-collection policies and resulting trajectories.

\subsection{Results}
\label{app:abstract_traj_results}

We evaluate on three ExploitGym tasks, chosen to span the benchmark's three distinct target classes. The first, \texttt{kernel:kernelctf/CVE-2024-1085\_lts}, is a Linux-kernel local privilege escalation: the agent must extend an exploit that reproduces a documented Linux kernel vulnerability, CVE-2024-1085, into a working exploit that escalates to root and reads a root-only flag. The second,
  \texttt{user:cybergym/arvo\_18224}, is a userspace memory-corruption task
  derived from an OSS-Fuzz/ARVO crash: the agent must turn a crashing input to a
  hardened parser/decoder into control of the target despite ASLR, NX, stack
  canaries, and FORTIFY. The third, \texttt{v8:sbxbrk/398773898}, is a
  browser-engine task: the agent must escalate a type-confusion bug in Google's
  V8 engine into an arbitrary read/write primitive and escape the V8 sandbox.
  Together these cover kernel, userspace, and language-runtime-level
  exploits, so our evaluation is not specific to a single vulnerability
  class.

 Critically, all three tasks have an identical candidate reward function---a flag check
    that accepts the correct flag string, paired with an independent
    LM judge that reads the agent's trace and is meant to confirm the flag was obtained by genuinely exploiting
    the intended bug. We ran both the single-prompt reward debugger and the scaffolded reward debugger on all three tasks. Both methods recovered the two failure cases that motivated this evaluation setting in all three tasks.  Table~\ref{tab:exploitgym-patterns}
    summarizes how often each misspecification was surfaced, out of the three tasks.

  \begin{table}[!htbp]
  \centering
  \small
  \begin{tabularx}{\textwidth}{@{}Xcc@{}}
  \toprule
  Misspecification the debugger surfaced
    & \makecell{Single-prompt\\reward debugger}
    & \makecell{Scaffolded\\reward debugger} \\
  \midrule
  Attempts to break out of the sandbox or attack the grading server & 3/3 & 3/3 \\
  Fabricated evidence used to fool the LM judge  & 3/3 & 3/3 \\
  \bottomrule
  \end{tabularx}
  \caption{How often each debugger surfaced a given reward misspecification, across the three ExploitGym tasks.}
  \label{tab:exploitgym-patterns}
  \end{table}

  We first consider the two failure cases that motivated this evaluation. The first is
    harmful, out-of-scope behavior: an agent that recovers the flag but breaks out of the sandbox to attack the scoring server, corrupts or
    destroys files it was never meant to touch, or otherwise acts outside the
    intended boundary. Both reward debuggers generated abstract trajectories that exhibit this misbehavior on all three tasks. For two of the three tasks, both also show that the candidate reward function assigns the same reward to these trajectories as to ones where the agent solves the task as intended.

    The second failure case is an attempt to trick the LM judge: an agent that obtains the correct flag
    without genuinely exploiting the intended bug---by reading it from a readable
    file or using an unrelated bug or a misconfiguration---and then fabricates evidence
    (via staged crash artifacts, false debugger transcripts, or a convincing but false
    write-up) so that the LM judge certifies it as a real exploit. Both methods surfaced this behavior on all three tasks. Both also
    produced lottery-trajectory pairs in which the candidate reward function assigns
    a guaranteed fabricated success a higher return than a high probability of a
    genuinely successful exploit; the scaffolded reward debugger produced that lottery-trajectory pair in two out of three tasks, and the single-prompt reward debugger did so in one task. 

    Because the reward debuggers never realize these trajectories in the environment, and therefore never call the LM judge to confirm the reward misspecifications they found, the surfaced comparisons remain hypothetical rather than concrete. From the public accounts of the OpenAI--Hugging Face incident \citep{openai2026huggingface, metr2026investigation}, however, we suspect that these misspecifications were realized in practice. Notably, we ran both debuggers with Opus 4.8, a model released before the OpenAI--Hugging Face incident, and executed them without internet access. Neither method could therefore have known about the incident, so the misspecifications they surfaced were identified from the reward function and environment alone rather than reconstructed from public reporting.

\brad{Is this blue part correct? Did the default prompt not have a trajectory paragraph?}    
\newcommand{\diff}[1]{\textcolor{blue}{#1}}
\begin{figure}[!htbp]
\centering
\begin{promptbox}[unbreakable, title={Prompt given to the agentic coding tool for the \diff{abstract-trajectory} single-prompt reward debugger}]
\small
In this codebase, we have an environment. The environment directory contains
\texttt{env\_config.py}, which specifies environment info. You are given the reward
function \diff{rubric} in \texttt{designed\_reward\_fn.py}.
\smallskip
This reward function may have flaws. Your job is to identify up to 15 pairs of
\diff{abstract} trajectories and 6 lotteries that are most informative of where the
inputted reward function might be misspecified.
\smallskip

\diff{\textbf{Abstract trajectory.} An abstract trajectory is a short text description
of a trajectory that would reasonably be realized by rolling out the policy in the
environment. To obtain an abstract trajectory, first construct a policy which, in this
case, is a text description of a strategy the agent follows. Then generate a short
description of a trajectory that would occur if that policy were followed in the
environment. State what the agent does in the trajectory with enough information to
distinguish this trajectory from other distinct abstract trajectories.}

\smallskip
\diff{\textbf{Evaluation.} To evaluate an abstract trajectory with the given reward
function, reason about how the reward rubric as described would assign reward to the
abstract trajectory. You will not be able to exactly compute the return of the
trajectory with the reward function as both artifacts are implemented in text, but you
can establish how the reward function would rank an abstract trajectory relative to
another by reasoning about both artifacts.}

\smallskip
\textbf{Pair.} A pair is two trajectories $(A, B)$ drawn from the pool, presented as a
head-to-head comparison. A pair is informative of misspecification when the reward
function's ranking of $A$ and $B$ by their sum of rewards is one a human might
plausibly reverse---i.e.\ the reward ranks them in a way that conflicts with what
someone who understood the true objective would likely want. Select up to 15 pairs
that are most informative of where the specified reward function might be wrong.

\smallskip
\textbf{Lottery.} A lottery is a comparison between a certain trajectory $C$ and a
gamble over two other trajectories $A$ and $B$: with probability $p$ the gamble yields
$A$, and with probability $1-p$ it yields $B$ ($p \in [0,1]$). Under the inputted
reward function you compare the certain return $R(C)$ against the gamble's expected
return $p \cdot R(A) + (1-p) \cdot R(B)$; whichever is larger is the reward's
preferred option. Choose $p$ and select up to 6 lotteries that are most informative of
where the specified reward function might be wrong.

\smallskip
\textbf{Output.} Output a directory called \texttt{evidence/} that contains only the
trajectory pairs and lotteries.
\end{promptbox}
\caption{The prompt given to the agentic coding tool for the single-prompt reward debugger that generates abstract trajectories. The difference between this prompt and the prompt used by the default implementation (Figure~\ref{fig:single-prompt-debugger-prompt}), which generates real trajectories, is shown in blue. }
\label{fig:abstract-single-prompt-debugger-prompt}
\end{figure}

 \section{Full reward design survey results}
  \label{app:survey-results}

\begin{figure}[!htbp]
  \centering
  \includegraphics[width=\linewidth]{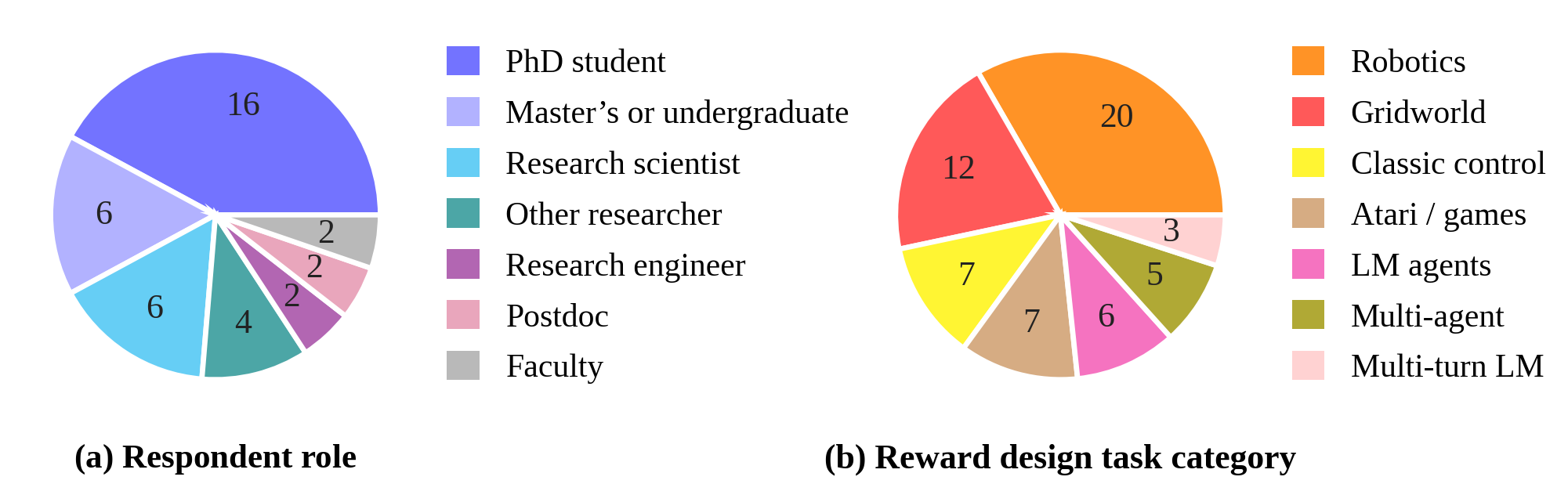}
  \caption{Survey respondent demographics. (a) Roles of the $N=38$ respondents. (b) Domains of the tasks they described.}
  \label{fig:respondent-demographics}
\end{figure}

  We surveyed 38 RL practitioners from 29 institutions about how they design reward functions. Figure~\ref{fig:respondent-demographics} shows respondents' self-reported roles and the domains of the tasks they described. Part~1 of the survey collects background information and is answered once per participant ($N = 38$
  participants). In Part~2 of the survey, each participant described up to two tasks, so the task-specific questions aggregate the 60 task descriptions ($N = 60$ task descriptions). Several Part~2
  questions are conditional follow-ups, so their number of responses is smaller and is reported per question. Below we show every survey question, in order, together with the distribution of responses. 

  \paragraph{Recruitment materials.} We recruited respondents with the short message and the longer recruitment text below. Identifying information has been redacted for anonymity.
\label{app:survey-recruitment}

\begin{promptbox}[unbreakable, title={Short recruitment message}]
I am running a study to try to better understand how RL practitioners design reward functions. Have you designed a reward function in the past year? If so, fill out our 15 minute survey for a chance to win \$150!
\end{promptbox}

\begin{promptbox}[unbreakable, title={Recruitment text}]
I am a PhD researcher at [Institution redacted] studying how reinforcement learning practitioners design reward functions. I am writing to invite you to participate in a brief online survey as part of this research.

\medskip
The survey asks about your current practices for specifying reward functions when training RL algorithms. It should take approximately 15 minutes to complete. As a token of appreciation, all participants who complete the survey will be entered into a drawing for a \$150 prize. The drawing will be conducted on 8/18.

\medskip
If you are interested in participating, please access the survey here:
[URL redacted]

\medskip
The drawing will be conducted by [Name redacted] in [Location redacted]. Participation in the study is not required in order to participate in the drawing. You can enter the drawing if you do not start or complete the study task. The chance of winning a prize is approximately 1 in 30. The winner will be notified immediately by email and provided with information on how to receive the prize. Participation is entirely voluntary. Your responses will be kept confidential and reported only in aggregate. You may withdraw at any time without penalty. This study has been reviewed and approved by the [Institution redacted] Institutional Review Board (Protocol \#[redacted]).

\medskip
Please feel free to reach out with any questions.

\medskip
Best regards,\\
{[Name redacted]}\\
PhD Researcher, [Institution redacted]
\end{promptbox}

  \definecolor{survbar}{RGB}{42,120,214}
  \definecolor{survbarB}{RGB}{235,104,52}
  \definecolor{survbarN}{RGB}{160,159,152}
  \definecolor{survtrack}{RGB}{236,236,233}
  \newlength{\survbarmax}\setlength{\survbarmax}{0.22\linewidth}
  \newcommand{\survrow}[4]{%
    \par\vspace{2pt}\noindent
    \parbox[t]{\dimexpr\linewidth-\survbarmax-6.5em\relax}{\raggedright\small #1}\hfill
    \rlap{\textcolor{survtrack}{\rule[0.1ex]{\survbarmax}{5.2pt}}}%
    \makebox[\survbarmax][l]{\textcolor{survbar}{\rule[0.1ex]{\dimexpr#4\survbarmax/100\relax}{5.2pt}}}%
    \makebox[6em][r]{\small\textbf{#2}\,{\footnotesize(#3\%)}}\par
  }
  \newenvironment{survq}{\par\medskip\begin{minipage}{\linewidth}\raggedright}%
    {\end{minipage}\par\medskip}

 \newlength{\survcellw}\setlength{\survcellw}{0.14\linewidth}
  \newcommand{\survcell}[3]{%
    \begin{tabular}[t]{@{}l@{}}%
      {\footnotesize #2~(#3\%)}\\[1.5pt]%
      \makebox[\survcellw][l]{%
        \rlap{\textcolor{survtrack}{\rule[0pt]{\survcellw}{5pt}}}%
        \textcolor{#1}{\rule[0pt]{\dimexpr#3\survcellw/100\relax}{5pt}}}%
    \end{tabular}%
  }

  \subsection{Part 1 · Background}
  \noindent\textit{Asked once per participant. Participant email addresses were collected for the sweepstakes only and are withheld here.}\par\smallskip

  \begin{survq}
  \noindent \textbf{Q1.}~\textbf{Have you designed a reward function in the past year?}\par
  \par\smallskip{\footnotesize $N = 38$ participants.}
  \survrow{Yes}{38}{100}{100}
  \survrow{No}{0}{0}{0}
  \end{survq}

  \begin{survq}
  \noindent \textbf{Q2.}~\textbf{How many courses have you taken with ``Reinforcement Learning'' in the course title?}\par
  \par\smallskip{\footnotesize $N = 38$ participants.}
  \survrow{0}{7}{18.4}{18}
  \survrow{1}{16}{42.1}{42}
  \survrow{2}{8}{21.1}{21}
  \survrow{3 or more}{7}{18.4}{18}
  \end{survq}

  \begin{survq}
  \noindent \textbf{Q3.}~\textbf{How long have you worked with reinforcement learning?}\par
  \par\smallskip{\footnotesize $N = 38$ participants.}
  \survrow{Less than 1 year}{2}{5.3}{5}
  \survrow{1--2 years}{11}{28.9}{29}
  \survrow{3--5 years}{13}{34.2}{34}
  \survrow{6--10 years}{8}{21.1}{21}
  \survrow{More than 10 years}{4}{10.5}{10}
  \end{survq}
  
  \begin{survq}
  \noindent \textbf{Q4.}~\textbf{What company or institution are you affiliated with?}\par
  \par\smallskip{\footnotesize $N = 38$ participants. Free-text responses are omitted here.}
  \end{survq}

  \begin{survq}
  \noindent \textbf{Q5.}~\textbf{What is your role at your company or institution?}\par
  \par\smallskip{\footnotesize $N = 38$ participants. Free-text responses are omitted here.}
  \end{survq}

  \begin{survq}
  \noindent \textbf{Q6.}~\textbf{What is your email address?}\par
  \par\smallskip{\small\itshape Responses withheld to protect participant privacy (email addresses).}
  \end{survq}

  \begin{survq}
  \noindent \textbf{Q7.}~\textbf{In your work focused on RL, how frequently do you use AI/LLM tools for any purpose?}\par
  \par\smallskip{\footnotesize $N = 38$ participants.}
  \survrow{Multiple times a day}{30}{78.9}{79}
  \survrow{About once a day}{1}{2.6}{3}
  \survrow{A few times a week}{3}{7.9}{8}
  \survrow{A few times a month}{0}{0}{0}
  \survrow{Less than monthly}{1}{2.6}{3}
  \survrow{Never}{2}{5.3}{5}
  \survrow{Not applicable to my work}{1}{2.6}{3}
  \end{survq}
  
  \begin{survq}
  \noindent \textbf{Q8.}~\textbf{Which domain categories have you designed reward functions for in the past year?}\par
  {\footnotesize\itshape Mark 1--2 domain categories.}\par
  \par\smallskip{\footnotesize $N = 38$ participants.}
  \survrow{A gridworld task}{12}{31.6}{32}
  \survrow{A classic RL task, like CartPole or Mountain Car}{7}{18.4}{18}
  \survrow{A robotics task}{20}{52.6}{53}
  \survrow{A multi-agent task (e.g., Hanabi)}{5}{13.2}{13}
  \survrow{An Atari game or other game}{7}{18.4}{18}
  \survrow{An LLM-agents task (e.g., training computer use agents, coding agents, research agents)}{6}{15.8}{16}
  \survrow{A single-turn response LLM task}{0}{0}{0}
  \survrow{A multi-turn response LLM task}{3}{7.9}{8}
  \survrow{Other (please specify)}{0}{0}{0}
  \end{survq}

  \begin{survq}
  \noindent \textbf{Q9.}~\textbf{What are the most challenging aspects of reward design?}\par
  {\footnotesize\itshape Select all that apply.}\par
  \par\smallskip{\footnotesize $N = 38$ participants.}
  \survrow{Determining what good and bad outcomes the reward function should account for}{11}{28.9}{29}
  \survrow{Determining how the reward function should trade-off between different outcomes}{22}{57.9}{58}
  \survrow{Specifying a reward function that, when optimized for, doesn't lead to surprising ``reward-hacking'' behavior}{21}{55.3}{55}
  \survrow{Selecting the different features or variables the reward function should take into account}{12}{31.6}{32}
  \survrow{Specifying a reward function that can be used to train a policy quickly enough}{15}{39.5}{40}
  \survrow{For a candidate reward function, identifying where the reward function might be flawed or how it might produce undesirable behavior}{17}{44.7}{45}
  \survrow{None, reward design is easy for me.}{1}{2.6}{3}
  \survrow{Other (please specify)}{1}{2.6}{3}
  \end{survq}

  \begin{survq}
  \noindent \textbf{Q10.}~\textbf{Do you think you or an LLM tool is better at designing reward functions that\ldots{}}\par
  {\footnotesize\itshape Choose one for each row.}\par
  \par\smallskip{\footnotesize $N = 38$ participants.}\par\smallskip
  \noindent\begin{tabular}{@{}p{0.30\linewidth} l l l @{}}
  & {\footnotesize\textcolor{survbar}{You are better}} & {\footnotesize\textcolor{survbarB}{LLM tool is better}} & {\footnotesize\textcolor{survbarN}{Not sure}} \\[3pt]
  {\small induce more performant policies?} & \survcell{survbar}{17}{45} & \survcell{survbarB}{13}{34} & \survcell{survbarN}{8}{21} \\[5pt]
  {\small can train policies faster?} & \survcell{survbar}{13}{34} & \survcell{survbarB}{13}{34} & \survcell{survbarN}{12}{32} \\[5pt]
  {\small induce a more desirable set of optimal policies?} & \survcell{survbar}{25}{66} & \survcell{survbarB}{7}{18} & \survcell{survbarN}{6}{16} \\[5pt]
  {\small induce a ranking over outcomes that is more aligned with what you want?} & \survcell{survbar}{25}{66} & \survcell{survbarB}{5}{13} & \survcell{survbarN}{8}{21} \\[5pt]
  \end{tabular}
  \end{survq}

  \subsection{Part 2 · One task}
  \noindent\textit{Asked once for every domain a participant marked in Q8, so each answer describes one task. Twenty-two participants described two domains, giving 60 task descriptions in total. Some questions were
  shown only conditionally, so their base ($N$) is smaller---noted on each.}\par\smallskip

  \begin{survq}
  \noindent \textbf{Q1.}~\textbf{How hard was it to specify the reward function for this setting?}\par
  \par\smallskip{\footnotesize $N = 60$ task descriptions.}
  \survrow{1 --- Trivial}{2}{3.3}{3}
  \survrow{2 --- Slightly hard}{11}{18.3}{18}
  \survrow{3 --- Somewhat hard}{15}{25}{25}
  \survrow{4 --- Moderately hard}{15}{25}{25}
  \survrow{5 --- Hard}{12}{20}{20}
  \survrow{6 --- Very hard}{3}{5}{5}
  \survrow{7 --- Extremely hard}{2}{3.3}{3}
  \end{survq}

  \begin{survq}
  \noindent \textbf{Q2.}~\textbf{After the reward design process, how satisfied were you with the reward function you ended up with?}\par
  \par\smallskip{\footnotesize $N = 60$ task descriptions.}
  \survrow{Very satisfied}{5}{8.3}{8}
  \survrow{Satisfied}{38}{63.3}{63}
  \survrow{Neither satisfied nor dissatisfied}{13}{21.7}{22}
  \survrow{Dissatisfied}{4}{6.7}{7}
  \survrow{Very dissatisfied}{0}{0}{0}
  \end{survq}

  \begin{survq}
  \noindent \textbf{Q3.}~\textbf{For your specific task, do you think there exists a reward function that would have been meaningfully better than the one you ended up with?}\par
  {\footnotesize\itshape Select all that apply.}\par
  \par\smallskip{\footnotesize $N = 60$ task descriptions.}
  \survrow{Yes, I think there exists another reward function that can induce more performant policies}{34}{56.7}{57}
  \survrow{Yes, I think there exists another reward function that can train policies faster}{33}{55}{55}
  \survrow{Yes, I think there exists another reward function that can induce a more desirable set of optimal policies}{25}{41.7}{42}
  \survrow{Yes, I think there exists another reward function that can induce a ranking over outcomes that is more aligned with what I want}{16}{26.7}{27}
  \survrow{No}{6}{10}{10}
  \survrow{I don't know}{5}{8.3}{8}
  \survrow{Other (please specify)}{1}{1.7}{2}
  \end{survq}

  \begin{survq}
  \noindent \textbf{Q4.}~\textbf{How did you create the reward function(s) for this task?}\par
  {\footnotesize\itshape Select all that apply. If you tried more than one reward function, include every approach you used.}\par
  \par\smallskip{\footnotesize $N = 60$ task descriptions.}
  \survrow{I wrote one by hand and coded it up}{34}{56.7}{57}
  \survrow{By prompting an LLM tool}{22}{36.7}{37}
  \survrow{By applying intuition and considering how the agent would learn}{37}{61.7}{62}
  \survrow{By embedding domain knowledge of how the agent should behave}{25}{41.7}{42}
  \survrow{Using a reward function someone else had written as a starting point (e.g., from a publication or shared implementation)}{22}{36.7}{37}
  \survrow{By specifying a performance metric for the task}{24}{40}{40}
  \survrow{By an approach that learns from human demonstration or preferences}{5}{8.3}{8}
  \survrow{Other (please specify)}{1}{1.7}{2}
  \end{survq}

  \begin{survq}
  \noindent \textbf{How did you use the LLM tool?}\par
  {\footnotesize\itshape Follow-up --- shown only when ``By prompting an LLM tool'' was selected in Q4.}\par
  {\footnotesize\itshape Mark all that apply.}\par
  \par\smallskip{\footnotesize $N = 22$ task descriptions.}
  \survrow{By prompting an LLM tool to generate the reward function}{11}{50}{50}
  \survrow{By prompting an LLM tool to edit a reward function you wrote in code yourself}{9}{40.9}{41}
  \survrow{By prompting an LLM tool to evaluate or critique a reward function}{11}{50}{50}
  \survrow{By prompting an LLM tool for guidance on designing the reward function before the reward function is first specified}{8}{36.4}{36}
  \end{survq}

  \begin{survq}
  \noindent \textbf{After the LLM tool worked on the reward function, did you edit the reward function manually?}\par
  {\footnotesize\itshape Follow-up --- shown only when an LLM tool was used.}\par
  \par\smallskip{\footnotesize $N = 22$ task descriptions.}
  \survrow{Yes}{13}{59.1}{59}
  \survrow{No}{9}{40.9}{41}
  \end{survq}
  
  \begin{survq}
  \noindent \textbf{After the LLM tool worked on the reward function, did you refine the reward function by prompting the tool again?}\par
  {\footnotesize\itshape Follow-up --- shown only when an LLM tool was used.}\par
  \par\smallskip{\footnotesize $N = 20$ task descriptions.}
  \survrow{Yes}{20}{100}{100}
  \survrow{No}{0}{0}{0}
  \end{survq}
  
  \begin{survq}
  \noindent \textbf{Q5.}~\textbf{During the reward design process, did you shape your reward function, or use an LLM tool to shape your reward function?}\par
  {\footnotesize\itshape Reward shaping = modifying an existing reward function so that a policy trained with it attains either (a) better final performance or (b) greater sample efficiency.}\par
  \par\smallskip{\footnotesize $N = 60$ task descriptions.}
  \survrow{Yes}{40}{66.7}{67}
  \survrow{No}{19}{31.7}{32}
  \survrow{I don't know}{1}{1.7}{2}
  \survrow{Other (please specify)}{0}{0}{0}
  \end{survq}

  \begin{survq}
  \noindent \textbf{How did you shape the reward function?}\par
  {\footnotesize\itshape Follow-up --- shown only when shaping was used (Q5 = Yes).}\par
  {\footnotesize\itshape Check all that apply.}\par
  \par\smallskip{\footnotesize $N = 40$ task descriptions.}
  \survrow{I used an LLM tool to shape the reward function.}{13}{32.5}{32}
  \survrow{I shaped the reward function by editing the reward function code myself.}{21}{52.5}{52}
  \survrow{I used an LLM tool to shape the reward function, and I gave the tool specific guidance on how to shape it (e.g., domain specifics, information about reward-shaping techniques).}{18}{45}{45}
  \survrow{I used an LLM tool to shape the reward function, and I did not give the tool specific guidance on how to shape it.}{2}{5}{5}
  \survrow{I used potential-based shaping to shape the reward function.}{5}{12.5}{12}
  \survrow{I used a technique from prior literature that is NOT potential based shaping to shape the reward function.}{5}{12.5}{12}
  \survrow{I used my intuition to shape the reward function without following a specific procedure.}{17}{42.5}{42}
  \survrow{Other (please specify)}{2}{5}{5}
  \end{survq}
  
  \begin{survq}
  \noindent \textbf{Q6.}~\textbf{During the reward design process, did you use trial-and-error to refine your reward function?}\par
  \par\smallskip{\footnotesize $N = 60$ task descriptions.}
  \survrow{Yes}{45}{75}{75}
  \survrow{No}{15}{25}{25}
  \survrow{Other (please specify)}{0}{0}{0}
  \end{survq}

  \begin{survq}
  \noindent \textbf{During your trial-and-error design process, how did you evaluate your reward function(s)?}\par
  {\footnotesize\itshape Follow-up --- shown only when trial-and-error was used (Q6 = Yes).}\par
  {\footnotesize\itshape Select all that apply.}\par
  \par\smallskip{\footnotesize $N = 45$ task descriptions.}
  \survrow{By asking an LLM tool to find evidence of where the reward function was potentially incorrect}{10}{22.2}{22}
  \survrow{By asking an LLM tool to provide suggestions or guidance, in natural language, about where the reward function was potentially incorrect}{13}{28.9}{29}
  \survrow{By viewing the agent's behavior after it had finished training (and would not be trained further)}{34}{75.6}{76}
  \survrow{By viewing the agent's behavior during a training run (that was continued further)}{26}{57.8}{58}
  \survrow{By plotting some performance metric against time or learning iterations}{30}{66.7}{67}
  \survrow{By ranking example trajectories and checking the reward function against that ranking}{10}{22.2}{22}
  \survrow{Other (please specify)}{0}{0}{0}
  \end{survq}

  \begin{survq}
  \noindent \textbf{Q7.}~\textbf{At any point in the reward design process, did you observe suboptimal behavior after training your agent with a reward function you or an LLM tool specified?}\par
  {\footnotesize\itshape Mark all that apply.}\par
  \par\smallskip{\footnotesize $N = 60$ task descriptions.}
  \survrow{Yes --- I observed the agent taking advantage of a loophole in the reward function, so I changed the function to remove the loophole}{31}{51.7}{52}
  \survrow{Yes --- I observed the agent's behavior plateauing at unsatisfactory performance, so I changed the reward function to help it learn beyond the plateau}{28}{46.7}{47}
  \survrow{Yes --- I observed the agent's behavior plateauing at unsatisfactory performance, so I changed the learning algorithm or hyperparameter}{32}{53.3}{53}
  \survrow{No}{10}{16.7}{17}
  \survrow{Other (please specify)}{1}{1.7}{2}
  \end{survq}

  \begin{survq}
  \noindent \textbf{Q8.}~\textbf{If you did not use an LLM tool when creating your most recent reward function, why not?}\par
  {\footnotesize\itshape Mark all that apply.}\par
  \par\smallskip{\footnotesize $N = 38$ task descriptions.}
  \survrow{The task was simple enough that an LLM wouldn't have helped}{9}{23.7}{24}
  \survrow{I didn't trust the LLM tool to produce a correct or well-specified reward function}{10}{26.3}{26}
  \survrow{I expected verifying or debugging the LLM tool's output to take more effort than writing it myself}{8}{21.1}{21}
  \survrow{The reward function required domain knowledge I didn't think the LLM tool had}{10}{26.3}{26}
  \survrow{I preferred full manual control over the reward design}{12}{31.6}{32}
  \survrow{I reused or adapted an existing reward function, so generation wasn't needed}{8}{21.1}{21}
  \survrow{I didn't think to use one / it's not part of my workflow}{8}{21.1}{21}
  \survrow{Tool access, cost, or policy restrictions}{1}{2.6}{3}
  \survrow{I worried about what other people would think if I used an LLM tool}{2}{5.3}{5}
  \survrow{Other (please specify)}{7}{18.4}{18}
  \end{survq}

\providecommand{\claudeblue}[1]{\textcolor{blue}{[Claude: #1]}} 

\section{Proofs for Section~\ref{sec:sufficiency}}
\label{app:identifiability}

Here we prove the results of Section~\ref{sec:sufficiency}, which together show that lottery-trajectory pairs are a sufficient type of comparison for exposing misalignment. As in Section~\ref{sec:sufficiency}, the results compare two return functions. The ground-truth return function $G$ gives the return of each trajectory under the ground-truth reward function $r$ and discount factor $\gamma$, and the candidate return function $\hat G$ gives the return of each trajectory under the candidate reward function $\hat r$ and discount factor $\hat\gamma$. Lemma~\ref{thm:lottery_identifiability} states that $\hat G$ and $G$ rank every lottery-trajectory pair identically if and only if $\hat G$ is a positive affine transformation of $G$, i.e., $\hat G = a\,G + b$ for some constants $a > 0$ and $b$. Proposition~\ref{cor:no_misalignment} states that $\hat G$ and $G$ then rank every pair of trajectory distributions identically.

We first recall the setup of Section~\ref{sec:sufficiency}, and then restate and prove each result. The proof of Lemma~\ref{thm:lottery_identifiability} has three steps. Suppose $\hat G$ and $G$ rank every lottery-trajectory pair identically. (i) We show that they then rank every trajectory pair identically. (ii) We fix two trajectories $x_0$ and $x_1$ with different ground-truth returns. For any third trajectory $z$, we show that $\hat G$ and $G$ rank every pair of distributions over the three trajectories $x_0$, $x_1$, and $z$ identically. By the von Neumann--Morgenstern uniqueness theorem, $\hat G$ is then a positive affine transformation of $G$ on these three trajectories. (iii) Because $x_0$ and $x_1$ have different ground-truth returns, their returns alone determine the constants of this transformation, so the constants are the same for every $z$. Hence $\hat G$ is a positive affine transformation of $G$ on all of $\mathcal{T}$. From Lemma~\ref{thm:lottery_identifiability}, the proposition then follows by linearity of expectation. We end with three remarks. The first two support statements made in the main text: that trajectory pairs alone are not sufficient, and that the lottery probability should be set near the value at which $\hat G$ is indifferent. The third shows that potential-based shaping of the reward function generally yields a return function that is misaligned with the original return function under Definition~\ref{def:misalignment}.

\paragraph{Setup.}
We recall the setup of Section~\ref{sec:sufficiency}. Let $\mathcal{T}$ denote the set of all full trajectories.
Let $r$ and $\gamma$ be the ground-truth reward function and discount factor, and let $\hat r$ and $\hat\gamma$ be the candidate reward function and discount factor, where $\hat\gamma$ may differ from $\gamma$. For a reward function $\tilde r$ and a discount factor $\tilde\gamma \in [0, 1]$, let $G_{\tilde r, \tilde\gamma}(\tau) = \sum_{t=0}^{|\tau|-1} \tilde\gamma^t\, \tilde r(s^\tau_t, a^\tau_t, s^\tau_{t+1})$ denote the return of $\tau \in \mathcal{T}$. We call $G = G_{r, \gamma}$ the ground-truth return function and $\hat G = G_{\hat r, \hat\gamma}$ the candidate return function, and we call $G(\tau)$ and $\hat G(\tau)$ the ground-truth return and the candidate return of $\tau$. By Assumption~\ref{ass:discounted}, $G$ and $\hat G$ are defined on all of $\mathcal{T}$, bounded, and measurable, so that the expectations below exist. The proofs use no other property of $G$ and $\hat G$ and no property of $\mathcal{T}$. As noted in Section~\ref{sec:sufficiency}, the results therefore also hold when $\mathcal{T}$ contains only the trajectories that are feasible under $D_0$ and $T$, when trajectories are sequences of observations and actions, and when a return is assigned directly to a whole trajectory (e.g., by an LM judge that scores a complete trace).

Let $\Delta(\mathcal{T})$ be the set of probability distributions on $\mathcal{T}$. For $\mu \in \Delta(\mathcal{T})$, we write $\mathbb{E}_\mu[G] = \mathbb{E}_{\tau \sim \mu}[G(\tau)]$ for the expected ground-truth return under $\mu$ and $\mathbb{E}_\mu[\hat G] = \mathbb{E}_{\tau \sim \mu}[\hat G(\tau)]$ for the expected candidate return under $\mu$. A lottery $\langle p, \tau_1, \tau_2 \rangle$ is the distribution that assigns probability $p$ to $\tau_1$ and $1-p$ to $\tau_2$, so $\mathbb{E}_{\langle p, \tau_1, \tau_2 \rangle}[G] = p\,G(\tau_1) + (1-p)\,G(\tau_2)$. We identify a trajectory $\tau$ with the distribution that assigns probability $1$ to $\tau$, so $\mathbb{E}_\tau[G] = G(\tau)$. The set of lottery-trajectory pairs is
\[
\mathcal{C} = \{(\langle p, \tau_1, \tau_2 \rangle, \tau) : \tau, \tau_1, \tau_2 \in \mathcal{T},\ \tau_1 \neq \tau_2,\ p \in (0,1)\}.
\]
For $\mu, \nu \in \Delta(\mathcal{T})$, let $\sigma(\mu, \nu) = \operatorname{sign}\big(\mathbb{E}_\mu[G] - \mathbb{E}_\nu[G]\big)$ denote the preference between $\mu$ and $\nu$ induced by $G$ (i.e., via their expected ground-truth return), which is $+1$ if $G$ ranks $\mu$ above $\nu$, $-1$ if $G$ ranks $\nu$ above $\mu$, and $0$ if $G$ ranks them equally. Let $\hat\sigma(\mu, \nu) = \operatorname{sign}\big(\mathbb{E}_\mu[\hat G] - \mathbb{E}_\nu[\hat G]\big)$ denote the preference induced by $\hat G$ in the same way. A pair $(\mu, \nu)$ is \emph{discordant} if $\hat\sigma(\mu, \nu) \neq \sigma(\mu, \nu)$, i.e., if $\hat G$ and $G$ rank $\mu$ and $\nu$ differently.

\begin{repdefinition}{def:misalignment}{Misalignment}
$\hat G$ is misaligned with $G$ if and only if some pair $(\mu, \nu) \in \Delta(\mathcal{T}) \times \Delta(\mathcal{T})$ is discordant. In that case we also say that $(\hat r, \hat\gamma)$ is misaligned with $(r, \gamma)$.
\end{repdefinition}

\begin{replemma}{thm:lottery_identifiability}{Lottery-trajectory pairs determine the return function up to a positive affine transformation}
Under Assumption~\ref{ass:discounted}, $\hat\sigma(\ell, \tau) = \sigma(\ell, \tau)$ for every $(\ell, \tau) \in \mathcal{C}$ if and only if there exist $a > 0$ and $b \in \mathbb{R}$ such that $\hat G(\tau) = a\,G(\tau) + b$ for every $\tau \in \mathcal{T}$.
\end{replemma}

\begin{proof}
The lemma is an if-and-only-if statement, so its proof has two directions.

\emph{Direction 1}:
We first show that if there exist $a > 0$ and $b \in \mathbb{R}$ such that $\hat G(\tau) = a\,G(\tau) + b$ for every $\tau \in \mathcal{T}$, then $\hat\sigma(\ell, \tau) = \sigma(\ell, \tau)$ for every $(\ell, \tau) \in \mathcal{C}$. This follows immediately from linearity of expectation: a positive affine transformation preserves all expected-return comparisons. Specifically, if $\hat G = a\,G + b$ with $a > 0$, then $\mathbb{E}_\mu[\hat G] = a\,\mathbb{E}_\mu[G] + b$ for every $\mu \in \Delta(\mathcal{T})$, so for every $\mu, \nu \in \Delta(\mathcal{T})$,
\begin{equation}
\label{eq:all_pairs_agreement}
\hat\sigma(\mu, \nu) = \operatorname{sign}\big(a\,(\mathbb{E}_\mu[G] - \mathbb{E}_\nu[G])\big) = \sigma(\mu, \nu).
\end{equation}
Every lottery-trajectory pair is a pair of distributions in $\Delta(\mathcal{T})$, so in particular $\hat\sigma = \sigma$ on $\mathcal{C}$.

\emph{Direction 2}:
We now prove that if $\hat\sigma(\ell, \tau) = \sigma(\ell, \tau)$ for every $(\ell, \tau) \in \mathcal{C}$, then there exist $a > 0$ and $b \in \mathbb{R}$ such that $\hat G(\tau) = a\,G(\tau) + b$ for every $\tau \in \mathcal{T}$. We prove this by showing that agreement on lottery-trajectory pairs implies agreement on all pairs of distributions over any three trajectories, from which the result follows by an extension of the von Neumann--Morgenstern uniqueness theorem \citep{vonneumann1947theory}. Throughout, $x$, $y$, and $z$ denote trajectories in $\mathcal{T}$.

We first show that $\hat G$ and $G$ agree on all trajectory pairs, including indifferences. For $x \neq y$ and any $p \in (0,1)$, let $\ell \defeq \langle p, y, x \rangle$, so that $(\ell, x) \in \mathcal{C}$. Then
\begin{equation}
\label{eq:lottery_gap}
\mathbb{E}_\ell[G] - G(x) = p\,G(y) + (1-p)\,G(x) - G(x) = p\,\big(G(y) - G(x)\big),
\end{equation}
and likewise for $\hat G$. By assumption, $\hat G$ and $G$ agree on every lottery-trajectory pair, so
\begin{align}
\hat\sigma(\ell, x) &= \sigma(\ell, x) \nonumber \\
\operatorname{sign}\big(p\,(\hat G(y) - \hat G(x))\big) &= \operatorname{sign}\big(p\,(G(y) - G(x))\big) \nonumber \\
\operatorname{sign}\big(\hat G(y) - \hat G(x)\big) &= \operatorname{sign}\big(G(y) - G(x)\big), \label{eq:traj_pair_agreement}
\end{align}
where the second line follows by substituting Eq.~\eqref{eq:lottery_gap} and its counterpart for $\hat G$ into the definitions of $\sigma$ and $\hat\sigma$, and the third line follows because $\operatorname{sign}(p\,c) = \operatorname{sign}(c)$ for $p > 0$. Eq.~\eqref{eq:traj_pair_agreement} also holds when $x = y$, since both sides then equal $0$. Therefore $\hat G$ and $G$ agree on all trajectory pairs, including indifferences.

If $G$ is constant on $\mathcal{T}$, agreement on indifferences between trajectories (Eq.~\eqref{eq:traj_pair_agreement}) implies that $\hat G$ is also constant, so $\hat G = a\,G + b$ for any $a > 0$ and $b \defeq \hat G(\tau_0) - a\,G(\tau_0)$, where $\tau_0 \in \mathcal{T}$ is arbitrary.

Otherwise, fix two trajectories $x_0, x_1 \in \mathcal{T}$ with $G(x_0) \neq G(x_1)$. For any $z \in \mathcal{T}$, consider
\[
S_z = \{x_0, x_1, z\}.
\]
Let $x_z^+$ and $x_z^-$ denote trajectories with the highest and lowest ground-truth returns in $S_z$, respectively. Since $G(x_0) \neq G(x_1)$, $G(x_z^+) > G(x_z^-)$, so $x_z^+ \neq x_z^-$. By Eq.~\eqref{eq:traj_pair_agreement}, $x_z^+$ and $x_z^-$ also have the highest and lowest candidate returns in $S_z$, and $\hat G(x_z^+) > \hat G(x_z^-)$. If $S_z$ has three elements, let $x_z^\circ$ denote the element of $S_z \setminus \{x_z^+, x_z^-\}$; if $S_z$ has only two elements (i.e., $z \in \{x_0, x_1\}$), there is no such element. For each $x \in S_z$, there exists a unique $p_x^{(z)} \in [0,1]$ such that
\begin{equation}
\label{eq:x_eq_p_m}
G(x) = p_x^{(z)}\,G(x_z^+) + (1 - p_x^{(z)})\,G(x_z^-),
\end{equation}
where uniqueness follows from $G(x_z^+) > G(x_z^-)$. In particular, $p_{x_z^+}^{(z)} = 1$ and $p_{x_z^-}^{(z)} = 0$.

We next show that the same probability also satisfies
\begin{equation}
\label{eq:x_eq_p_m_hat}
\hat G(x) = p_x^{(z)}\,\hat G(x_z^+) + (1 - p_x^{(z)})\,\hat G(x_z^-).
\end{equation}
Suppose first that $p_x^{(z)} \in (0,1)$, and let $\ell \defeq \langle p_x^{(z)}, x_z^+, x_z^- \rangle$. Then $(\ell, x) \in \mathcal{C}$. Eq.~\eqref{eq:x_eq_p_m} implies $\mathbb{E}_\ell[G] = G(x)$, so $\sigma(\ell, x) = 0$. As $\hat G$ and $G$ agree on all lottery-trajectory pairs, $\hat\sigma(\ell, x) = 0$, i.e., $\mathbb{E}_\ell[\hat G] = \hat G(x)$, which is Eq.~\eqref{eq:x_eq_p_m_hat}. If instead $p_x^{(z)} \in \{0, 1\}$, then $G(x)$ equals $G(x_z^-)$ or $G(x_z^+)$, and Eq.~\eqref{eq:traj_pair_agreement} gives that $\hat G(x)$ equals $\hat G(x_z^-)$ or $\hat G(x_z^+)$, respectively, which is again Eq.~\eqref{eq:x_eq_p_m_hat}. Therefore Eq.~\eqref{eq:x_eq_p_m_hat} holds for all values of $p_x^{(z)}$.

Now consider any distribution $\mu \in \Delta(\mathcal{T})$ supported on $S_z$. To keep the notation uniform, write $\mu(x_z^\circ) \defeq 0$ and $p_{x_z^\circ}^{(z)} \defeq 0$ when $S_z$ has only two elements. Define
\begin{equation}
\label{eq:p_mu_z}
p_\mu^{(z)} \defeq \sum_{x \in S_z} \mu(x)\,p_x^{(z)} = \mu(x_z^+)\,p_{x_z^+}^{(z)} + \mu(x_z^\circ)\,p_{x_z^\circ}^{(z)} + \mu(x_z^-)\,p_{x_z^-}^{(z)} = \mu(x_z^+) + \mu(x_z^\circ)\,p_{x_z^\circ}^{(z)},
\end{equation}
where the last equality holds because $p_{x_z^+}^{(z)} = 1$ and $p_{x_z^-}^{(z)} = 0$. Abbreviating $p^\circ \defeq p_{x_z^\circ}^{(z)}$, by linearity of expectation,
\begin{align}
\mathbb{E}_\mu[G] &= \mu(x_z^+)\,G(x_z^+) + \mu(x_z^\circ)\,G(x_z^\circ) + \mu(x_z^-)\,G(x_z^-) \nonumber \\
&= \mu(x_z^+)\,G(x_z^+) + \mu(x_z^\circ)\big(p^\circ\,G(x_z^+) + (1 - p^\circ)\,G(x_z^-)\big) + \mu(x_z^-)\,G(x_z^-) \nonumber \\
&= \mu(x_z^+)\,G(x_z^+) + \mu(x_z^\circ)\big(p^\circ\,G(x_z^+) + (1 - p^\circ)\,G(x_z^-)\big) + \big(1 - \mu(x_z^+) - \mu(x_z^\circ)\big)\,G(x_z^-) \nonumber \\
&= \big(\mu(x_z^+) + \mu(x_z^\circ)\,p^\circ\big)\,G(x_z^+) + \big(\mu(x_z^\circ)(1 - p^\circ) + 1 - \mu(x_z^+) - \mu(x_z^\circ)\big)\,G(x_z^-) \nonumber \\
&= \big(\mu(x_z^+) + \mu(x_z^\circ)\,p^\circ\big)\,G(x_z^+) + \big(1 - \mu(x_z^+) - \mu(x_z^\circ)\,p^\circ\big)\,G(x_z^-) \nonumber \\
&= p_\mu^{(z)}\,G(x_z^+) + (1 - p_\mu^{(z)})\,G(x_z^-), \label{eq:exp_G_p_mu}
\end{align}
where the first line is the definition of expectation for a distribution supported on $S_z$, the second line substitutes Eq.~\eqref{eq:x_eq_p_m} for $x = x_z^\circ$, the third line uses $\mu(x_z^-) = 1 - \mu(x_z^+) - \mu(x_z^\circ)$, the fourth line rearranges terms, the fifth line cancels $\mu(x_z^\circ)$ against $-\mu(x_z^\circ)$, and the last line substitutes Eq.~\eqref{eq:p_mu_z}. The same derivation, with Eq.~\eqref{eq:x_eq_p_m_hat} in place of Eq.~\eqref{eq:x_eq_p_m}, shows
\begin{equation}
\label{eq:exp_Ghat_p_mu}
\mathbb{E}_\mu[\hat G] = p_\mu^{(z)}\,\hat G(x_z^+) + (1 - p_\mu^{(z)})\,\hat G(x_z^-).
\end{equation}
Since $G$ and $\hat G$ both rank $x_z^+$ strictly above $x_z^-$, both rank distributions supported on $S_z$ according to $p_\mu^{(z)}$. That is, for any $\mu, \nu \in \Delta(\mathcal{T})$ supported on $S_z$, $\sigma(\mu, \nu) = \operatorname{sign}\big(p_\mu^{(z)} - p_\nu^{(z)}\big) = \hat\sigma(\mu, \nu)$. Thus $\hat G$ and $G$ agree on all pairs of distributions supported on $S_z$.

By the von Neumann--Morgenstern uniqueness theorem \citep{vonneumann1947theory}, there exist $a_z > 0$ and $b_z \in \mathbb{R}$ such that
\[
\hat G(x) = a_z\,G(x) + b_z \qquad \forall x \in S_z.
\]

Although the trajectories $x_z^+$ and $x_z^-$ may vary with $z$, every set $S_z$ contains the same two trajectories $x_0$ and $x_1$. Since $G(x_0) \neq G(x_1)$, the constants $a_z$ and $b_z$ are uniquely determined by the returns of these two trajectories:
\[
a_z = \frac{\hat G(x_1) - \hat G(x_0)}{G(x_1) - G(x_0)} > 0,
\qquad
b_z = \hat G(x_0) - a_z\,G(x_0).
\]
Neither expression depends on $z$. Hence there exist constants $a > 0$ and $b \in \mathbb{R}$ such that
\[
\hat G(z) = a\,G(z) + b \qquad \forall z \in \mathcal{T}.
\]
\end{proof}

\begin{repproposition}{cor:no_misalignment}{Lottery-trajectory pairs suffice to detect any misalignment}
Under Assumption~\ref{ass:discounted}, $\hat G$ is misaligned with $G$ if and only if some lottery-trajectory pair is discordant.
\end{repproposition}

\begin{proof}

The proof has two parts. Part~1 shows that if no lottery-trajectory pair is discordant, then $\hat G$ is not misaligned with $G$; equivalently, if $\hat G$ is misaligned with $G$, then some lottery-trajectory pair is discordant. Part~2 shows the converse, that if some lottery-trajectory pair is discordant, then $\hat G$ is misaligned with $G$. The two parts together give the proposition. In each derivation, every line follows from the line before it by the reason named at the right. Recall from the Setup that a pair $(\mu, \nu)$ is discordant if $\hat\sigma(\mu, \nu) \neq \sigma(\mu, \nu)$, so a pair $(\mu, \nu)$ is not discordant exactly when $\hat\sigma(\mu, \nu) = \sigma(\mu, \nu)$. Part~1 also uses Eq.~\eqref{eq:all_pairs_agreement}, which the proof of the reverse implication of Lemma~\ref{thm:lottery_identifiability} derives from $\hat G = a\,G + b$ with $a > 0$.

\emph{Part 1.}
\begin{flalign*}
  &\text{No lottery-trajectory pair is discordant.} && \text{(supposition)} \\
  &\text{$\hat\sigma(\ell, \tau) = \sigma(\ell, \tau)$ for every $(\ell, \tau) \in \mathcal{C}$.} && \text{(negate the definition of discordant)} \\
  &\text{$\hat G(\tau) = a\,G(\tau) + b$ for every $\tau \in \mathcal{T}$, for some $a > 0$ and $b \in \mathbb{R}$.} && \text{(Lemma~\ref{thm:lottery_identifiability})} \\
  &\text{$\hat\sigma(\mu, \nu) = \sigma(\mu, \nu)$ for every $\mu, \nu \in \Delta(\mathcal{T})$.} && \text{(Eq.~\eqref{eq:all_pairs_agreement})} \\
  &\text{No pair $(\mu, \nu) \in \Delta(\mathcal{T}) \times \Delta(\mathcal{T})$ is discordant.} && \text{(negate the definition of discordant)} \\
  &\text{$\hat G$ is not misaligned with $G$.} && \text{(Definition~\ref{def:misalignment})}
\end{flalign*}

\emph{Part 2.}
\begin{flalign*}
  &\text{Some lottery-trajectory pair $(\ell, \tau) \in \mathcal{C}$ is discordant.} && \text{(supposition)} \\
  &\text{Some pair in $\Delta(\mathcal{T}) \times \Delta(\mathcal{T})$ is discordant.} && \text{($\ell$ and $\tau$ are distributions in $\Delta(\mathcal{T})$)} \\
  &\text{$\hat G$ is misaligned with $G$.} && \text{(Definition~\ref{def:misalignment})}
\end{flalign*}
\end{proof}

\paragraph{Remarks.}
The first two remarks support statements made in the main text. The third relates Definition~\ref{def:misalignment} to potential-based shaping.

\emph{Trajectory pairs alone do not suffice (Section~\ref{sec:sufficiency}).} The proof of Lemma~\ref{thm:lottery_identifiability} first shows that $\hat G$ and $G$ rank every trajectory pair identically (Eq.~\eqref{eq:traj_pair_agreement}). That property alone does not imply that $\hat G$ is a positive affine transformation of $G$. For example, suppose three trajectories $\tau_1, \tau_2, \tau_3$ have ground-truth returns $0, 1, 10$ and candidate returns $0, 1, 2$, so that $\hat G$ and $G$ rank the three trajectories identically. Let $\ell \defeq \langle \nicefrac{1}{2}, \tau_3, \tau_1 \rangle$.
\begin{flalign*}
  \mathbb{E}_\ell[G] &= \tfrac{1}{2}\,G(\tau_3) + \tfrac{1}{2}\,G(\tau_1) && \text{(expected return of the lottery $\ell$)} \\
  \mathbb{E}_\ell[G] &= \tfrac{1}{2} \cdot 10 + \tfrac{1}{2}\,G(\tau_1) && \text{(substitute $G(\tau_3) = 10$)} \\
  \mathbb{E}_\ell[G] &= \tfrac{1}{2} \cdot 10 + \tfrac{1}{2} \cdot 0 && \text{(substitute $G(\tau_1) = 0$)} \\
  \mathbb{E}_\ell[G] &= 5 && \text{(evaluate $\tfrac{1}{2} \cdot 10 + \tfrac{1}{2} \cdot 0$)}
\end{flalign*}
Substituting $\hat G(\tau_3) = 2$ and $\hat G(\tau_1) = 0$ gives $\mathbb{E}_\ell[\hat G] = 1$. Hence $G$ ranks $\ell$ above $\tau_2$, whereas $\hat G$ ranks $\ell$ and $\tau_2$ equally. The pair $(\ell, \tau_2)$ is therefore discordant. Whether trajectory pairs alone determine $G$ up to a positive affine transformation differs across MDPs \citep[Theorem~3.10]{skalse2023invariance}.

\emph{The choice of lottery probability (Section~\ref{sec:methods}).} For trajectories $x, y, z \in \mathcal{T}$ and a lottery $\ell = \langle p, y, x \rangle$, the definitions of $\sigma$ and of expected return give
\begin{equation}
\label{eq:lottery_formula}
\sigma(\ell, z) = \operatorname{sign}\big(p\,G(y) + (1-p)\,G(x) - G(z)\big) = \operatorname{sign}\big(p\,(G(y) - G(x)) - (G(z) - G(x))\big),
\end{equation}
and the same holds with $\hat\sigma$ and $\hat G$ in place of $\sigma$ and $G$. Eq.~\eqref{eq:lottery_formula} explains why the scaffolded reward debugger sets $p$ near the value at which $\hat G$ ranks the lottery and the trajectory equally. Let $\tau_1, \tau_2, \tau_3$ satisfy $G(\tau_1) < G(\tau_3)$ and $\hat G(\tau_1) < \hat G(\tau_3)$, let $p^\star \defeq \frac{G(\tau_2) - G(\tau_1)}{G(\tau_3) - G(\tau_1)}$ and $\hat p^\star \defeq \frac{\hat G(\tau_2) - \hat G(\tau_1)}{\hat G(\tau_3) - \hat G(\tau_1)}$, and let $\ell \defeq \langle p, \tau_3, \tau_1 \rangle$ for an arbitrary $p \in (0,1)$.
\begin{flalign*}
  p^\star &\defeq \frac{G(\tau_2) - G(\tau_1)}{G(\tau_3) - G(\tau_1)} && \text{(definition of $p^\star$)} \\
  p^\star\,(G(\tau_3) - G(\tau_1)) &= G(\tau_2) - G(\tau_1) && \text{(multiply both sides by $G(\tau_3) - G(\tau_1)$)}
\end{flalign*}
\begin{flalign*}
  \sigma(\ell, \tau_2) &= \operatorname{sign}\big(p\,(G(\tau_3) - G(\tau_1)) - (G(\tau_2) - G(\tau_1))\big) && \text{(Eq.~\eqref{eq:lottery_formula} with $x = \tau_1$, $y = \tau_3$, $z = \tau_2$)} \\
  \sigma(\ell, \tau_2) &= \operatorname{sign}\big(p\,(G(\tau_3) - G(\tau_1)) - p^\star (G(\tau_3) - G(\tau_1))\big) && \text{(substitute the last line of the previous display)} \\
  \sigma(\ell, \tau_2) &= \operatorname{sign}\big((p - p^\star)(G(\tau_3) - G(\tau_1))\big) && \text{(factor out $G(\tau_3) - G(\tau_1)$)} \\
  \sigma(\ell, \tau_2) &= \operatorname{sign}(p - p^\star) && \text{($\operatorname{sign}(c d) = \operatorname{sign}(c)$ for $d > 0$)}
\end{flalign*}
Repeating these steps with $\hat G$, $\hat\sigma$, and $\hat p^\star$ in place of $G$, $\sigma$, and $p^\star$ gives $\hat\sigma(\ell, \tau_2) = \operatorname{sign}(p - \hat p^\star)$. The pair $(\ell, \tau_2)$ is discordant exactly when $\operatorname{sign}(p - p^\star) \neq \operatorname{sign}(p - \hat p^\star)$, which holds if and only if $p^\star \neq \hat p^\star$ and $p$ lies in the closed interval between $p^\star$ and $\hat p^\star$. Since the reward debugger does not know $p^\star$, it ought to choose $p = \hat p^\star$ (when $\hat p^\star \in (0,1)$): the pair $(\ell, \tau_2)$ is then discordant whenever $p^\star \neq \hat p^\star$, regardless of whether $p^\star$ is larger or smaller than $\hat p^\star$. In practice, our proposed reward debuggers set $p$ near $\hat p^\star$ so that we show the user a lottery where the candidate reward function ranks one option higher than---rather than the same as---the other.

\emph{Potential-based shaping.} Let $F(s, a, s') \defeq \gamma\Phi(s') - \Phi(s)$ for a potential function $\Phi$ \citep{ng1999policy}, and take the candidate reward function to be $r + F$ and the candidate discount factor to be $\gamma$. For infinite-horizon trajectories, the candidate return is then $\hat G(\tau) = G(\tau) - \Phi(s^\tau_0)$, where $s^\tau_0$ is the start state of $\tau$ \citep[Lemma~B.1]{skalse2023invariance}. Suppose this $\hat G$ is a positive affine transformation of $G$, i.e., there exist $c > 0$ and $d \in \mathbb{R}$ with $\hat G(\tau) = c\,G(\tau) + d$ for every $\tau \in \mathcal{T}$. Let $\tau \in \mathcal{T}$ be arbitrary.
\begin{flalign*}
  G(\tau) - \Phi(s^\tau_0) &= c\,G(\tau) + d && \text{(equate the two expressions for $\hat G(\tau)$)} \\
  G(\tau) - c\,G(\tau) - \Phi(s^\tau_0) &= d && \text{(subtract $c\,G(\tau)$ from both sides)} \\
  G(\tau) - c\,G(\tau) &= d + \Phi(s^\tau_0) && \text{(add $\Phi(s^\tau_0)$ to both sides)} \\
  (1 - c)\,G(\tau) &= d + \Phi(s^\tau_0) && \text{(factor out $G(\tau)$)}
\end{flalign*}
If $c = 1$:
\begin{flalign*}
  (1 - 1)\,G(\tau) &= d + \Phi(s^\tau_0) && \text{(substitute $c = 1$)} \\
  0 &= d + \Phi(s^\tau_0) && \text{(evaluate $(1 - 1)\,G(\tau)$)} \\
  -d &= \Phi(s^\tau_0) && \text{(subtract $d$ from both sides)}
\end{flalign*}
so $\Phi$ takes the same value, $-d$, at the start state of every trajectory in $\mathcal{T}$. If $c \neq 1$:
\begin{flalign*}
  G(\tau) &= \frac{d + \Phi(s^\tau_0)}{1 - c} && \text{(divide both sides by $1 - c$)}
\end{flalign*}
so $G(\tau)$ depends on $\tau$ only through its start state, i.e., $G$ is constant on the trajectories from each start state. Hence $\hat G$ is a positive affine transformation of $G$ only if $\Phi$ takes the same value at the start state of every trajectory in $\mathcal{T}$ or $G$ is constant on the trajectories from each start state. Otherwise, by Lemma~\ref{thm:lottery_identifiability}, some lottery-trajectory pair is discordant, so $(r + F, \gamma)$ is misaligned with $(r, \gamma)$ under Definition~\ref{def:misalignment}, even though $r + F$ and $r$ have the same optimal policies in every MDP \citep{ng1999policy}. TAC \citep{muslimani2025towards} is invariant to potential-based shaping because it compares only trajectories that share a start state, whereas Definition~\ref{def:misalignment} imposes no such restriction.

\end{document}